\pdfoutput=1
\documentclass[acmtog,nonacm]{acmart}

\usepackage{multirow}
\begin{document}
\title{Improving Neural Rendering in Distractor-Corrupted Scenes via Uncertainty-Guided Diffusion}

\author{Zhan Li}
\authornote{Equal contribution.}
\affiliation{%
  \institution{Tongji University}
  \city{Shanghai}
  \country{China}
}
\email{lizhan\_2004@tongji.edu.cn}

\author{Wenjie Mu}
\authornotemark[1]
\affiliation{%
  \institution{Tongji University}
  \city{Shanghai}
  \country{China}
}
\email{wenjie\_mu@tongji.edu.cn}

\author{Jingxiao Han}
\affiliation{%
  \institution{Tongji University}
  \city{Shanghai}
  \country{China}
}

\author{Tong Wu}
\affiliation{%
  \institution{Tongji University}
  \city{Shanghai}
  \country{China}
}

\author{Ziniu Liu}
\affiliation{%
  \institution{Tongji University}
  \city{Shanghai}
  \country{China}
}

\author{Chuanzhou Su}
\affiliation{%
  \institution{The University of Hong Kong}
  \city{Hong Kong}
  \country{China}
}

\author{Xuanyi Shen}
\affiliation{%
  \institution{Columbia University}
  \city{New York}
  \country{USA}
}

\author{Fan Lu}
\affiliation{%
  \institution{Tongji University}
  \city{Shanghai}
  \country{China}
}

\author{Junqiao Zhao}
\authornote{Corresponding author.}
\affiliation{%
  \institution{Tongji University}
  \city{Shanghai}
  \country{China}
}
\email{zhaojunqiao@tongji.edu.cn}

\author{Tiantian Feng}
\affiliation{%
  \institution{Tongji University}
  \city{Shanghai}
  \country{China}
}

\author{Chen Ye}
\affiliation{%
  \institution{Tongji University}
  \city{Shanghai}
  \country{China}
}

\author{Guang Chen}
\affiliation{%
  \institution{Tongji University}
  \city{Shanghai}
  \country{China}
}
\affiliation{%
  \institution{Shanghai Innovation Institute}
 \city{Shanghai}
  \country{China}
}

\renewcommand\shortauthors{Li, Z. et al.}

\begin{abstract}
Neural rendering in real-world scenes is often compromised by transient distractors, and noticeable artifacts may remain even after distractor suppression by existing distractor-free methods.
Diffusion-based generative restoration can further improve rendering quality, but typically requires clean, distractor-free supervision, which is unavailable in distractor-corrupted scenes;
directly applying frozen generative priors avoids this requirement but limits adaptation to scene-specific degradations.
We propose UG-Diff, an uncertainty-guided diffusion restoration framework that learns static structure restoration directly from observations containing transient distractors, without requiring clean supervision or additional annotations.
Our key insight is to use uncertainty as a conditioning signal to modulate the diffusion input, enabling the model to jointly learn static structure restoration and transient distractor fitting within a unified framework to match the training targets, thereby preventing distractors in the supervision from contaminating the generative prior.
Specifically, we design an Uncertainty Mixing Strategy that adaptively modulates the diffusion input with uncertainty characterizing distractors, allowing the model to learn an uncertainty-conditioned mapping directly from distractor-corrupted supervision:
in low-uncertainty regions, it draws more on the original rendering to restore static structures; as uncertainty increases, the perturbation progressively intensifies, shifting reliance toward generative priors to fit distractors;
at inference, setting the uncertainty to zero reduces the learned behavior to static structure restoration.
We further introduce Multi-view Condition Injection, which aggregates complementary cues from multiple reference views to compensate for insufficient single-view information, effectively supporting both static structure restoration and distractor fitting.
Experiments on diverse distractor-corrupted datasets demonstrate that UG-Diff is applicable to multiple diffusion-based restoration methods and consistently outperforms existing baselines.
\end{abstract}



\maketitle

\section{Introduction}
Recently, neural rendering techniques represented by Neural Radiance Fields (NeRF) \cite{mildenhall2021nerf} and 3D Gaussian Splatting (3DGS) \cite{kerbl20233d} have achieved remarkable performance in novel view synthesis and 3D reconstruction.
However, their performance relies heavily on multi-view geometric consistency \cite{xiao2026neural,he2026survey}; in real-world scenes, transient distractors (e.g. pedestrians and vehicles) violate this assumption, making the geometric constraints ill-posed and causing rendering failures.

Several distractor-free neural rendering methods attempt to suppress transient distractors using uncertainty estimation or mask prediction \cite{shaw2026wildanysplat, bao2026distractorfree}.
GenWildSplat \cite{gupta2026genwildsplat} employs a pre-trained semantic segmentation network to generate binary masks for identifying dynamic objects, thereby focusing reconstruction supervision on static scene content;
MU-GeNeRF \cite{Mu2026GeNeRF} models distractor-aware uncertainty to characterize the intensity of distractor corruption across different regions, enabling adaptive modulation of supervision.
However, since distractor-occluded regions are unobservable, these methods still suffer from noticeable artifacts and missing textures.

Recently, diffusion-based generative restoration has emerged as an effective approach for improving neural rendering quality \cite{zhu2026gaussfusion,li2026syncfix,vuong2026fixanything}.
Difix3D \cite{wu2025difix3d+} utilizes a single-step diffusion model to restore 3DGS rendering artifacts in under-constrained regions, and GeoQuery \cite{cao2026geoquery} introduces a geometry-aware cross-attention mechanism to improve sparse-view reconstruction by integrating 3D geometric priors.
However, these methods rely on clean, distractor-free supervision, which is rarely available in real-world scenes.
RogSplat \cite{kong2025rogsplat} targets restoration in distractor-corrupted scenes, but it relies on frozen generative priors that cannot sufficiently adapt to scene-specific corruptions;
moreover, its conditional guidance is derived from feature similarity between rendered and ground-truth images, which makes it difficult to accurately distinguish structural errors from transient distractors.

\begin{figure}[!htbp]
    \centering
    \includegraphics[width=1.00\linewidth]{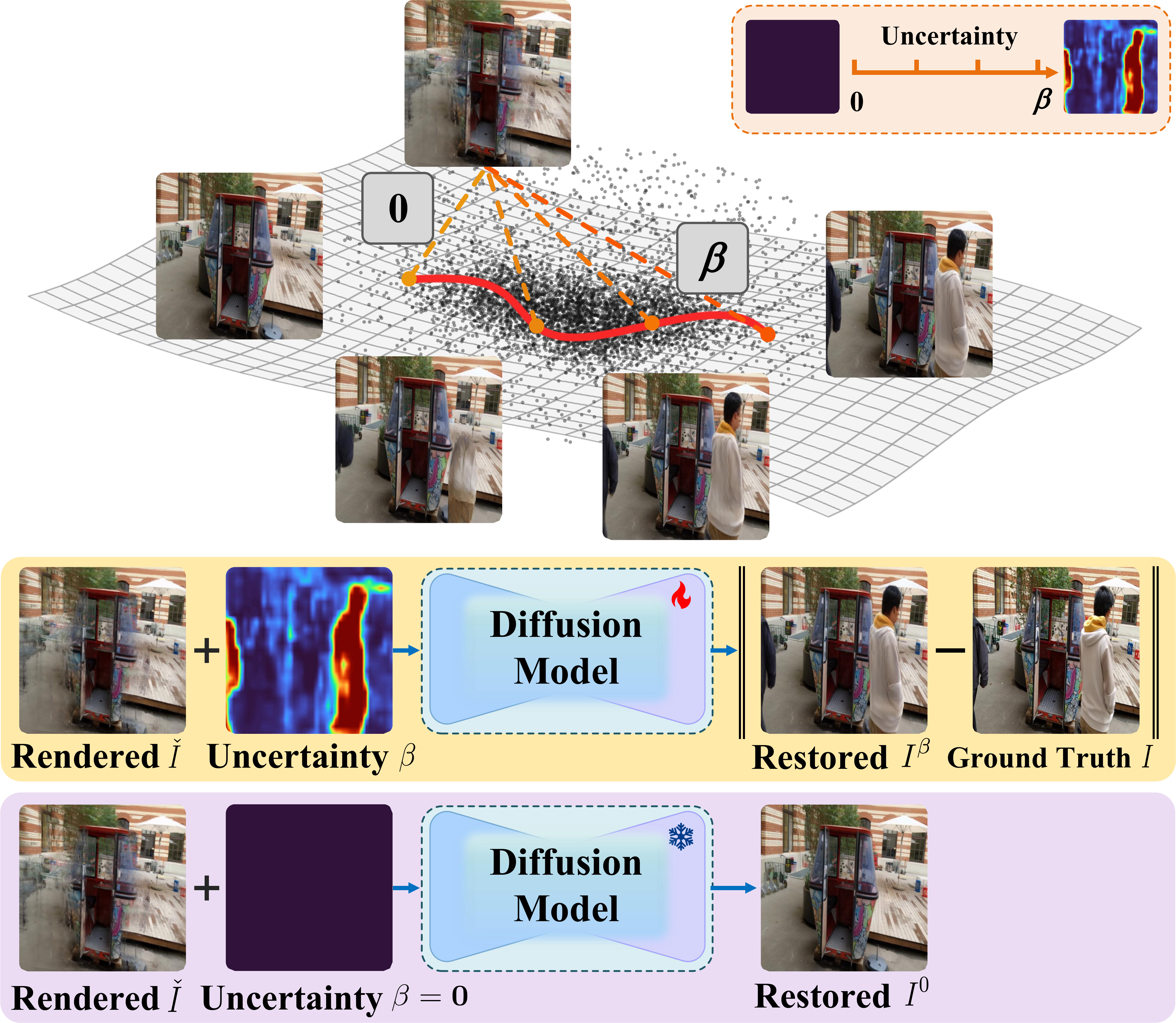}
    \vspace{-1.4em}
    \caption{\textbf{Unified conditional paradigm of UG-Diff.}
    UG-Diff conditions on uncertainty $\beta$ to guide the denoising process, enabling the model to learn a continuum of behaviors within the latent space, ranging from static structure restoration to transient distractor fitting; at inference, setting $\beta=\mathbf{0}$ reduces the model to a static-structure restorer.}
    \label{Fig:1}
\end{figure}
In this paper, we propose UG-Diff, an uncertainty-guided diffusion restoration framework that learns static structure restoration directly from observations containing transient distractors, without requiring clean supervision or additional annotations.
Its core idea is to use uncertainty as a conditioning signal to modulate the diffusion input, enabling the model to jointly learn static structure restoration and transient distractor fitting within a unified framework to match the training targets, thereby preventing distractors in the supervision from contaminating the generative prior.
Specifically, we design an Uncertainty Mixing Strategy that adaptively modulates the diffusion input with uncertainty characterizing distractors, allowing the model to learn an uncertainty-conditioned mapping directly from distractor-corrupted supervision:
in low-uncertainty regions, it draws more on the original rendering to restore static structures; as uncertainty increases, the perturbation progressively intensifies, shifting reliance toward generative priors to fit distractors.
As shown in Fig.~\ref{Fig:1}, benefiting from this conditioning paradigm, the model learns continuous behaviors under varying degrees of uncertainty during training; at inference, with the uncertainty set to zero, it naturally performs static structure restoration.
To compensate for insufficient single-view information, we introduce Multi-view Condition Injection, which aggregates complementary cues from multiple reference views through cross-view feature interaction, effectively supporting both static structure restoration and distractor fitting.
Experiments show that UG-Diff is compatible with multiple diffusion-based restoration methods, effectively enhancing rendering quality in distractor-corrupted scenes and significantly outperforming existing baselines.

Our main contributions are as follows:
\textbf{1)} We propose UG-Diff, an uncertainty-guided diffusion framework that eliminates the reliance on clean supervision, providing a reliable conditional training paradigm for neural rendering restoration in distractor-corrupted scenes.
\textbf{2)} We introduce Uncertainty Mixing Strategy and Multi-view Condition Injection.
The former modulates the diffusion input with uncertainty, enabling the model to learn continuous behaviors under varying degrees of uncertainty;
the latter aggregates complementary cues from multiple reference views to provide cross-view support for both behaviors.
Together, they enhance rendering quality in scenes with complex degradations.
\textbf{3)} We validate the effectiveness and applicability of UG-Diff, which not only supports both NeRF- and 3DGS-based neural rendering pipelines but can also be adapted to multiple diffusion-based restoration methods.

\section{Related Work}
\subsection{Distractor-Free neural rendering}
Existing distractor-free neural rendering methods mainly focus on suppressing and filtering transient distractors \cite{xu2024wild,zhang2024gaussian,dahmani2024swag,li2025wild3a,li2026robust}.
In one line of work, RobustNeRF \cite{sabour2023robustnerf} and SpotLessSplats \cite{sabour2025spotlesssplats} suppress distractors as statistical outliers using robust losses, but may fail under persistent occlusions where this assumption breaks down.
Another line explicitly models distractors: Ha-NeRF \cite{chen2022hallucinated} and CR-NeRF \cite{yang2023cross} instead introduce learnable embeddings to capture transient variations, while DeGauss \cite{wang2025degauss} and HybridGS \cite{lin2025hybridgs} separate foreground and background Gaussians to decouple dynamic and static components, at the cost of increased complexity and computation.
Uncertainty-based methods detect distractors from a probabilistic perspective: NeRF on-the-go \cite{ren2024nerf} predicts pixel-wise uncertainty to down-weight unreliable observations, while WildGaussians \cite{kulhanek2024wildgaussians} and MU-GeNeRF extend this idea to 3DGS and feed-forward rendering, respectively.
Nevertheless, occlusion-induced information loss still degrades their performance to varying degrees \cite{fu2025robustsplat,tang2025dronesplat}.

\begin{figure*}[t]
  \centering
  \includegraphics[width=1.00\textwidth]{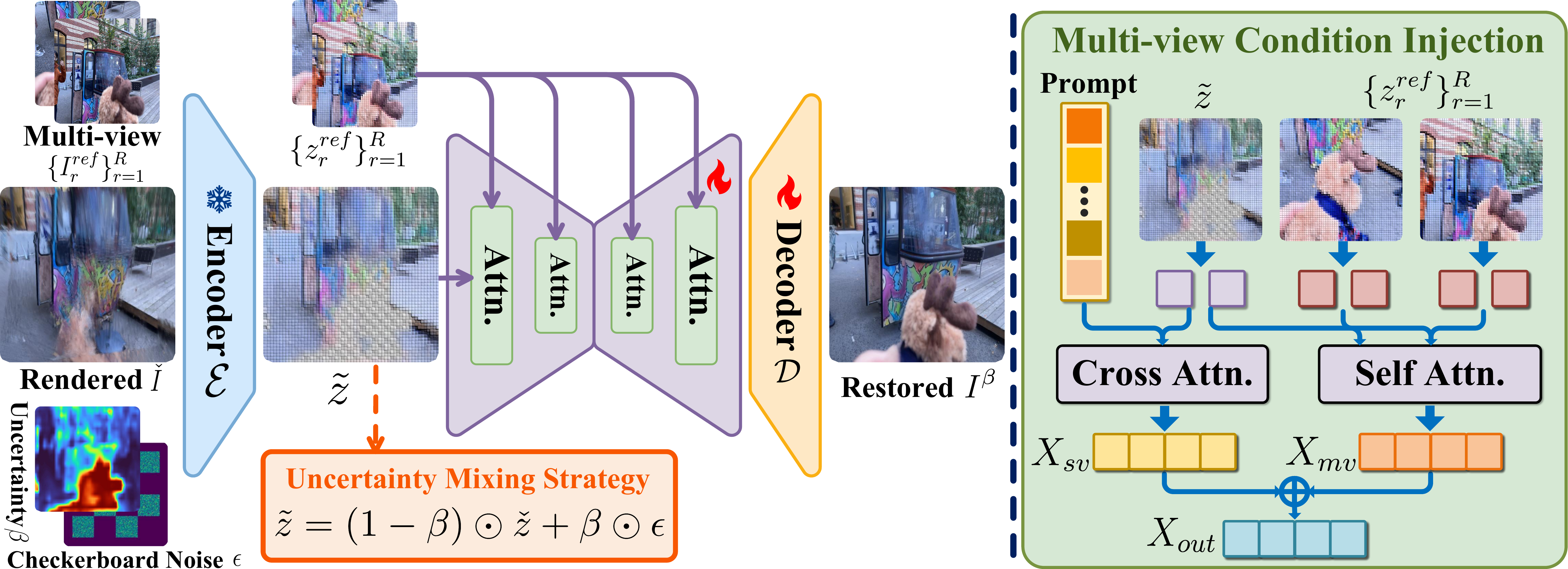}
  \caption{\textbf{Overview of UG-Diff.}
  Given a rendered image $\check{I}$ and $R$ reference views $\{I_{r}^{ref}\}_{r=1}^R$, they are first mapped by the encoder $\mathcal{E}$ into latent features $\check{z}$ and $\{z_{r}^{ref}\}_{r=1}^R$.
  Then, the Uncertainty Mixing Strategy utilizes uncertainty $\beta$ to modulate $\check{z}$ and perturbation $\epsilon$ to construct the degraded condition $\tilde{z}$, enabling the model to leverage generative priors to adapt to distractor-corrupted supervision.
  Next, the Multi-view Condition Injection integrates text prompts for conditional interaction and aggregates complementary cues from $\tilde{z}$ and $\{z_{r}^{ref}\}_{r=1}^R$ via cross-view attention, supporting both static structure restoration and distractor fitting.
  Finally, the decoder $\mathcal{D}$ maps the denoised features back to the image space, yielding the restored image $I^\beta$.}
  \label{Fig:2}
\end{figure*}
\subsection{Generative priors for scene reconstruction}
Generative priors have been widely adopted in scene reconstruction \cite{yu2024viewcrafter,yang2024dreamcomposer,lin2025diffsplat,dong2026one,ji2026lidarpainter}.
Early works use diffusion models as geometric and appearance regularizers:
NerfDiff \cite{gu2023nerfdiff} generates novel views via diffusion and distills them into NeRF; SyncDreamer \cite{liu2024syncdreamer} models cross-view spatial correlations to produce consistent observations.
Later methods integrate generative priors into sparse-view reconstruction:
SpatialCrafter \cite{zhang2025spatialcrafter} uses diffusion models to complete continuous scene observations along camera trajectories; ReconX \cite{liu2026reconx} generates missing views conditioned on scene geometry, alleviating under-constrained issues under sparse inputs.
Recent works focus on efficient scene refinement and restoration:
Difix3D uses a one-step diffusion model to restore neural rendering artifacts;
AnyRecon \cite{chen2026anyrecon} improves scene reconstruction quality through geometry-aware condition injection and global scene memory;
ArtiFixer \cite{de2026artifixer} distills a bidirectional video diffusion model into a causal autoregressive model to enhance 3D reconstruction results;
GSFixer \cite{yin2025gsfixer} leverages 2D semantic and 3D geometric features from reference views to guide a video diffusion model for novel view restoration.
However, these methods rely on clean, distractor-free supervision and are primarily designed for static scenes.
CoherentGS \cite{feng2026breaking} and RogSplat address motion blur and distractor-corrupted observations, respectively, but their frozen generic priors struggle to adapt to scene-specific corruptions.
In contrast, UG-Diff eliminates both clean-supervision dependency and frozen-prior limitations, achieving more robust rendering restoration via a dedicated conditional framework.

\subsection{Adaptive control of generative priors}
Several recent works have begun to explore using reliability measures to guide or constrain diffusion priors.
FaithFusion \cite{wang2026faithfusion} utilizes Expected Information Gain to guide diffusion models to focus on refining high information gain regions;
FreeFix \cite{zhou2026freefix} leverages pixel-level confidence to guide diffusion models in restoring rendering artifacts in extrapolated views;
HAD \cite{liu2026had} predicts pixel-wise hallucination scores to suppress hallucinations introduced by diffusion priors.
These methods assess the reliability of rendered or generated content to guide restoration or mitigate the impact of hallucinations on reconstruction.
By comparison, UG-Diff leverages uncertainty characterizing the degree of distractor corruption to adaptively modulate the diffusion input, enabling the model to learn a continuum of behaviors ranging from static structure restoration to distractor fitting directly from distractor-corrupted supervision.

\section{Preliminaries}
\subsection{Distractor-aware Uncertainty Modeling}
\label{Sec:1}
Transient distractors violate multi-view consistency, resulting in misaligned rendering residuals. These residuals can be modeled as heteroscedastic noise and optimized by minimizing the negative log-likelihood \cite{martin2021nerf,kim2023up}:
\begin{equation}
\arg\min_{\beta} \left( \frac{\Vert{}I - \check{I}\Vert{}^2}{2\beta^2} + \log \beta \right), \quad \beta \in [0, 1]
\label{eq:1}
\end{equation}
where $I$ and $\check{I}$ denote the ground-truth and rendered images, respectively, and $\beta $ is the predicted uncertainty.
As $\beta$ is close to $\mathbf{0}$, it corresponds to stable scene structure; otherwise, it indicates more pronounced transient distractors, requiring reduced supervision weight in that region during gradient backpropagation.
Essentially, $\beta$ fits the residual distribution unexplained by geometric consistency, and thus serves as an indicator for distractor localization and an interpretable condition for subsequent degradation modeling.

\begin{figure*}[t]
  \centering
  \includegraphics[width=0.98\textwidth]{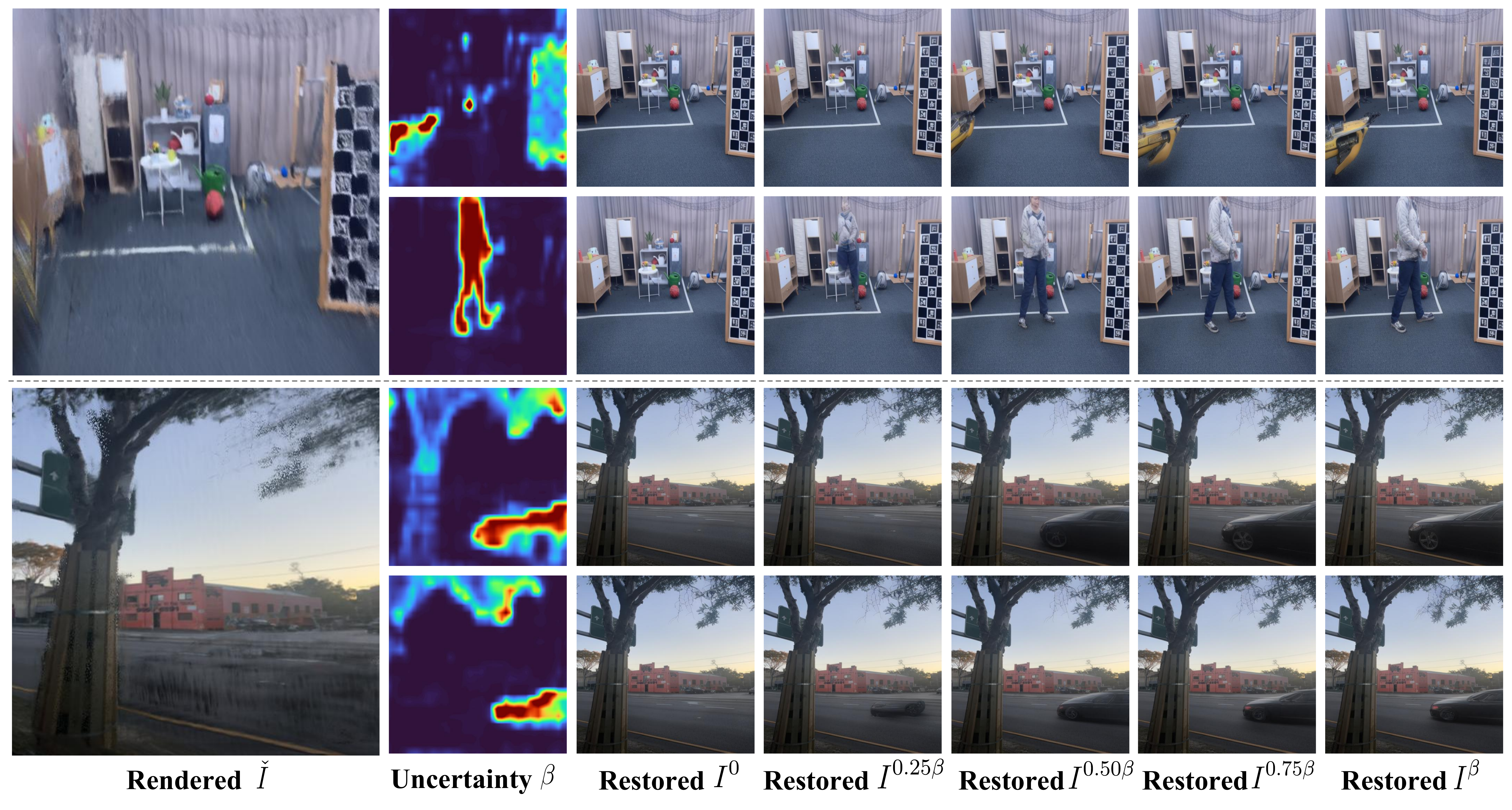}
  \vspace{-1.2em}
  \caption{\textbf{Uncertainty-conditioned graded restoration behavior of UG-Diff.}
  As uncertainty $\beta$ increases, the model progressively transitions from prioritizing static structure restoration to stronger distractor fitting.}

  \label{Fig:3}
\end{figure*}
\subsection{Conditional Diffusion Models}
\label{Sec:2}
Conditional diffusion models enable efficient image generation and restoration by performing the noising and denoising processes in latent space.
Given an input image $I$, an encoder $\mathcal{E}$ first maps it to latent $z_0=\mathcal{E}(I)$, and noise $\epsilon$ is injected at diffusion timestep $t$:
\begin{equation}
z_t=\sqrt{\bar{\alpha}_t}z_0+\sqrt{1-\bar{\alpha}_t}\epsilon,\qquad \epsilon\sim\mathcal{N}(0,\mathbf{I})
\label{eq:2}
\end{equation}
where $\bar{\alpha}_t$ controls the relative weights of signal and noise.
Conditioned on $c$ and timestep $t$, the denoising network $\epsilon_\theta$ predicts the injected noise, with the training objective defined as:
\begin{equation}
\mathbb{E}_{z_0,\epsilon,t}
\left[\left\|\epsilon-\epsilon_\theta(z_t,t,c)\right\|_2^2\right]
\label{eq:3}
\end{equation}
where $c$ can consist of geometric information or other structured signals. During inference, the model progressively denoises the latent representation under the guidance of $c$ and reconstructs the output image through the decoder $\mathcal{D}$.

\section{Method}
Fig.~\ref{Fig:2} presents the architecture of UG-Diff.
We introduce Uncertainty Mixing Strategy (Sec.~\ref{Sec:3}) and Multi-view Condition Injection (Sec.~\ref{Sec:4}):
the former modulates the diffusion input with uncertainty, enabling the model to learn a continuum of behaviors ranging from static structure restoration to distractor fitting;
the latter aggregates complementary cues from multiple reference views to provide cross-view support for these behaviors.
Driven by the unified training objective (Sec.~\ref{Sec:5}), UG-Diff achieves robust rendering restoration without requiring clean supervision or additional annotations.

\begin{table*}[t]
    \centering
    \caption{\textbf{Quantitative comparison on in-domain and cross-domain test sets.}
    \textsuperscript{$\dagger$} denotes inference using frozen pre-trained weights; ``w/ uncer'' denotes that the Uncertainty Mixing Strategy is introduced during training.}
    \label{tab:quantitative_comparison}
    \vspace{-4pt}
    \resizebox{0.94\textwidth}{!}{\begingroup
    \setlength{\tabcolsep}{4pt}
    \setlength{\arrayrulewidth}{0.65pt}
    \renewcommand{\arraystretch}{0.95}
    \setlength{\aboverulesep}{1.2pt}
    \setlength{\belowrulesep}{1.2pt}
    \begin{tabular}{@{}l*{12}{c}@{}}
        \toprule
        \multicolumn{1}{c}{\multirow{2}{*}{\textbf{Method}}}
        & \multicolumn{4}{c}{\textbf{DF3DV-41}}
        & \multicolumn{4}{c}{\textbf{On-the-go}}
        & \multicolumn{4}{c}{\textbf{RobustNeRF}} \\
        \cmidrule(lr){2-5} \cmidrule(lr){6-9} \cmidrule(lr){10-13}
        & \textbf{PSNR}$\uparrow$ & \textbf{SSIM}$\uparrow$ & \textbf{LPIPS}$\downarrow$ & \textbf{FID}$\downarrow$
        & \textbf{PSNR}$\uparrow$ & \textbf{SSIM}$\uparrow$ & \textbf{LPIPS}$\downarrow$ & \textbf{FID}$\downarrow$
        & \textbf{PSNR}$\uparrow$ & \textbf{SSIM}$\uparrow$ & \textbf{LPIPS}$\downarrow$ & \textbf{FID}$\downarrow$ \\
        \midrule

        MU-GeNeRF (CVPR 2026)
        & 20.49 & 0.675 & 0.399 & 72.03
        & 19.78 & 0.609 & 0.422 & 127.43
        & 22.78 & 0.781 & 0.395 & 121.91 \\

        \midrule
        Difix3D (CVPR 2025)
        & 20.08 & 0.646 & 0.289 & 28.50
        & 19.03 & 0.569 & 0.303 & 48.98
        & 22.39 & 0.762 & 0.272 & 47.87 \\

        Difix3D\textsuperscript{$\dagger$} (frozen)
        & 20.38 & 0.654 & 0.293 & 25.86
        & 19.44 & 0.586 & 0.297 & 45.77
        & 22.77 & 0.771 & 0.272 & 44.53 \\

        Difix3D (w/ uncer)
        & 20.49 & 0.664 & 0.286 & 26.42
        & 19.59 & 0.597 & 0.296 & 47.03
        & 22.91 & 0.783 & 0.269 & 46.11 \\

        \midrule
        GenFusion (CVPR 2025)
        & 16.81 & 0.492 & 0.559 & 215.84
        & 16.48 & 0.445 & 0.556 & 275.09
        & 19.59 & 0.691 & 0.491 & 247.06 \\

        GenFusion\textsuperscript{$\dagger$} (frozen)
        & 17.11 & 0.552 & 0.450 & 55.14
        & 15.98 & 0.468 & 0.464 & 115.54
        & 18.73 & 0.676 & 0.455 & 92.04 \\

        GenFusion (w/ uncer)
        & 19.39 & 0.590 & 0.367 & 34.39
        & 18.37 & 0.506 & 0.378 & 67.80
        & 21.34 & 0.746 & 0.364 & 71.02 \\

        \midrule
        GeoQuery (SIGGRAPH 2026)
        & 20.64 & 0.666 & 0.278 & 25.75
        & 19.56 & 0.589 & 0.289 & 47.17
        & 23.10 & 0.783 & \underline{0.260} & \underline{44.05} \\

        GeoQuery\textsuperscript{$\dagger$} (frozen)
        & 17.82 & 0.591 & 0.428 & 52.17
        & 16.73 & 0.503 & 0.448 & 87.98
        & 21.91 & 0.770 & 0.363 & 86.84 \\

        GeoQuery (w/ uncer)
        & 20.76 & 0.672 & \underline{0.275} & \underline{24.96}
        & 19.81 & 0.600 & \underline{0.285} & \textbf{44.97}
        & \underline{23.15} & 0.787 & 0.261 & 44.30 \\

        \midrule
         ArtiFixer (SIGGRAPH 2026)
        & 20.01 & 0.659 & 0.337 & 38.85
        & 19.69 & 0.600 & 0.348 & 78.45
        & 19.75 & 0.741 & 0.367 & 76.47 \\

        ArtiFixer\textsuperscript{$\dagger$} (frozen)
        & 19.02 & 0.609 & 0.456 & 79.66
        & 18.73 & 0.549 & 0.470 & 133.75
        & 20.86 & 0.746 & 0.432 & 120.62 \\

        ArtiFixer (w/ uncer)
        & \underline{20.96} & \underline{0.680} & 0.326 & 35.38
        & \underline{20.46} & \underline{0.618} & 0.341 & 67.24
        & 22.79 & \underline{0.791} & 0.323 & 64.03 \\

        \midrule
        \textbf{UG-Diff (Ours)}
        & \textbf{21.60} & \textbf{0.694} & \textbf{0.246} & \textbf{24.77}
        & \textbf{20.70} & \textbf{0.634} & \textbf{0.250} & \underline{45.40}
        & \textbf{23.62} & \textbf{0.800} & \textbf{0.236} & \textbf{43.69} \\

        \bottomrule
    \end{tabular}
    \endgroup
    }
    \vspace{-6pt}
\end{table*}
\begin{figure*}[t]
\centering
\begin{minipage}{0.93\textwidth}
\centering
\begingroup
\setlength{\tabcolsep}{0pt}
\definecolor{qualred}{RGB}{230,27,27}
\definecolor{qualblue}{RGB}{0,77,230}
\setlength{\unitlength}{0.140\linewidth}
\divide\unitlength by 512

\newcommand{\restoreBoxA}{\put(24,170){\color{qualred}\framebox(169,292){}}\put(4,3){\color{qualblue}\framebox(144,70){}}}
\newcommand{\restoreBoxB}{\put(190,82){\color{qualred}\framebox(210,170){}}\put(4,182){\color{qualblue}\framebox(180,180){}}}
\newcommand{\restoreBoxC}{\put(175,342){\color{qualred}\framebox(170,170){}}\put(325,342){\color{qualblue}\framebox(170,170){}}}
\newcommand{\restoreBoxD}{\put(100,217){\color{qualred}\framebox(170,170){}}\put(250,192){\color{qualblue}\framebox(170,170){}}}

\begin{tabular}{@{}c@{\hspace{0.003\linewidth}}c@{\hspace{0.003\linewidth}}c@{\hspace{0.003\linewidth}}c@{\hspace{0.003\linewidth}}c@{\hspace{0.003\linewidth}}c@{\hspace{0.003\linewidth}}c@{}}
\makebox[512\unitlength][c]{\fontsize{9}{10.5}\selectfont MU-GeNeRF} & \makebox[512\unitlength][c]{\fontsize{9}{10.5}\selectfont Difix3D} & \makebox[512\unitlength][c]{\fontsize{9}{10.5}\selectfont GenFusion} & \makebox[512\unitlength][c]{\fontsize{9}{10.5}\selectfont GeoQuery} & \makebox[512\unitlength][c]{\fontsize{9}{10.5}\selectfont ArtiFixer} & \makebox[512\unitlength][c]{\fontsize{9}{10.5}\selectfont \textbf{Ours}} & \makebox[512\unitlength][c]{\fontsize{9}{10.5}\selectfont GT} \\[-1pt]
\begin{picture}(512,512)\put(0,0){\includegraphics[width=512\unitlength]{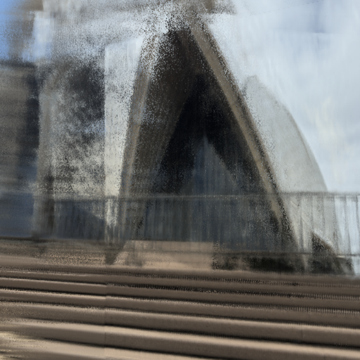}}\linethickness{0.9pt}\restoreBoxA\end{picture}
& \begin{picture}(512,512)\put(0,0){\includegraphics[width=512\unitlength]{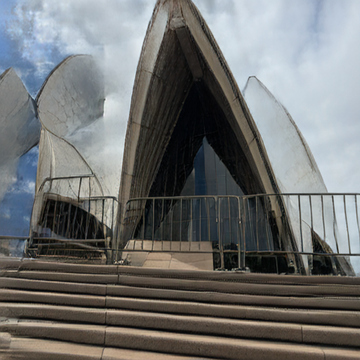}}\linethickness{0.9pt}\restoreBoxA\end{picture}
& \begin{picture}(512,512)\put(0,0){\includegraphics[width=512\unitlength]{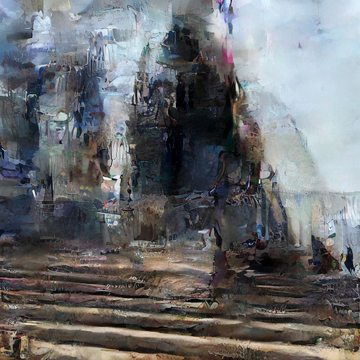}}\linethickness{0.9pt}\restoreBoxA\end{picture}
& \begin{picture}(512,512)\put(0,0){\includegraphics[width=512\unitlength]{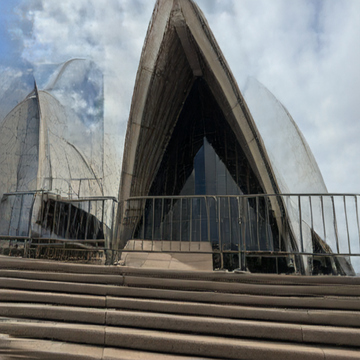}}\linethickness{0.9pt}\restoreBoxA\end{picture}
& \begin{picture}(512,512)\put(0,0){\includegraphics[width=512\unitlength]{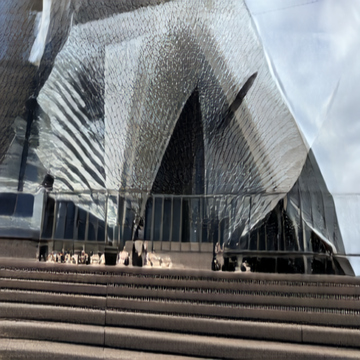}}\linethickness{0.9pt}\restoreBoxA\end{picture}
& \begin{picture}(512,512)\put(0,0){\includegraphics[width=512\unitlength]{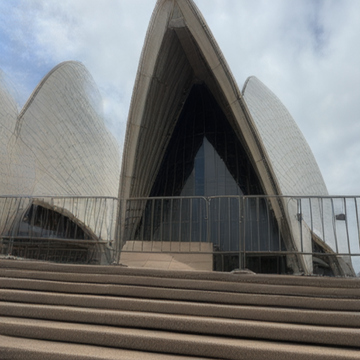}}\linethickness{0.9pt}\restoreBoxA\end{picture}
& \begin{picture}(512,512)\put(0,0){\includegraphics[width=512\unitlength]{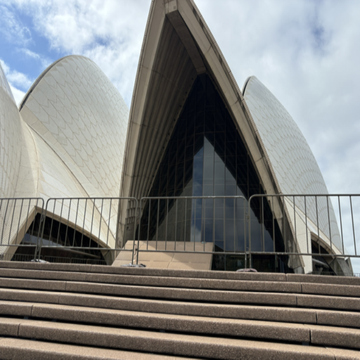}}\linethickness{0.9pt}\restoreBoxA\end{picture} \\[-1.5pt]
\begin{picture}(512,512)\put(0,0){\includegraphics[width=512\unitlength]{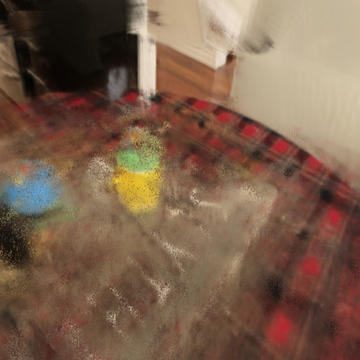}}\linethickness{0.9pt}\restoreBoxB\end{picture}
& \begin{picture}(512,512)\put(0,0){\includegraphics[width=512\unitlength]{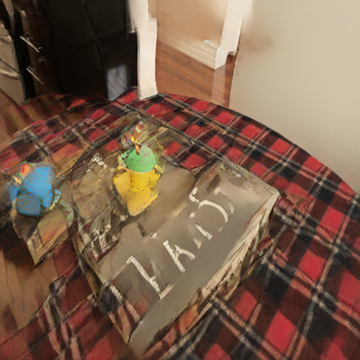}}\linethickness{0.9pt}\restoreBoxB\end{picture}
& \begin{picture}(512,512)\put(0,0){\includegraphics[width=512\unitlength]{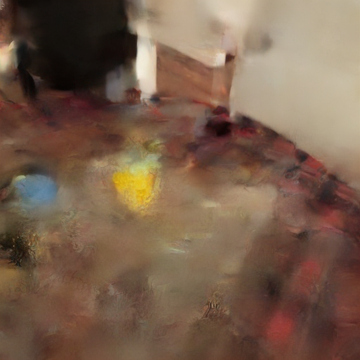}}\linethickness{0.9pt}\restoreBoxB\end{picture}
& \begin{picture}(512,512)\put(0,0){\includegraphics[width=512\unitlength]{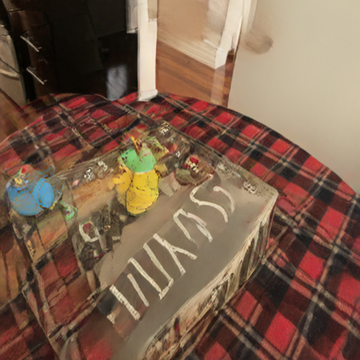}}\linethickness{0.9pt}\restoreBoxB\end{picture}
& \begin{picture}(512,512)\put(0,0){\includegraphics[width=512\unitlength]{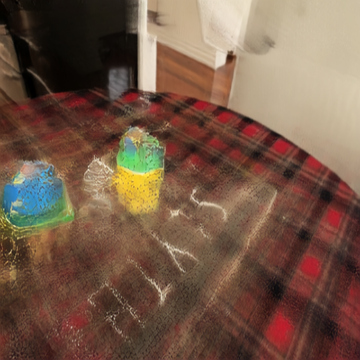}}\linethickness{0.9pt}\restoreBoxB\end{picture}
& \begin{picture}(512,512)\put(0,0){\includegraphics[width=512\unitlength]{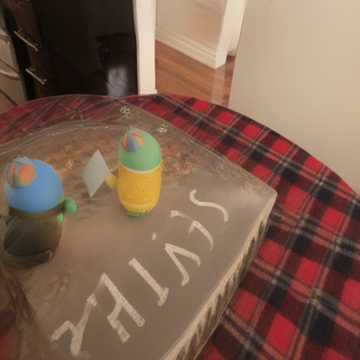}}\linethickness{0.9pt}\restoreBoxB\end{picture}
& \begin{picture}(512,512)\put(0,0){\includegraphics[width=512\unitlength]{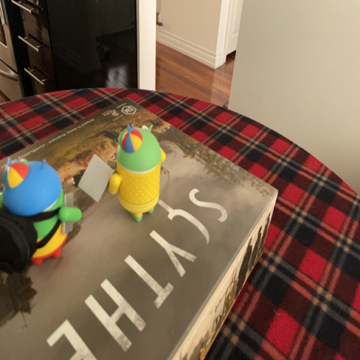}}\linethickness{0.9pt}\restoreBoxB\end{picture} \\[2pt]
\makebox[512\unitlength][c]{\fontsize{9}{10.5}\selectfont MU-GeNeRF}
& \makebox[512\unitlength][c]{\fontsize{9}{10.5}\selectfont Difix3D\textsuperscript{$\dagger$}}
& \makebox[512\unitlength][c]{\fontsize{9}{10.5}\selectfont GenFusion\textsuperscript{$\dagger$}}
& \makebox[512\unitlength][c]{\fontsize{9}{10.5}\selectfont GeoQuery\textsuperscript{$\dagger$}}
& \makebox[512\unitlength][c]{\fontsize{9}{10.5}\selectfont ArtiFixer\textsuperscript{$\dagger$}}
& \makebox[512\unitlength][c]{\fontsize{9}{10.5}\selectfont \textbf{Ours}}
& \makebox[512\unitlength][c]{\fontsize{9}{10.5}\selectfont GT} \\[-1pt]
\begin{picture}(512,512)\put(0,0){\includegraphics[width=512\unitlength]{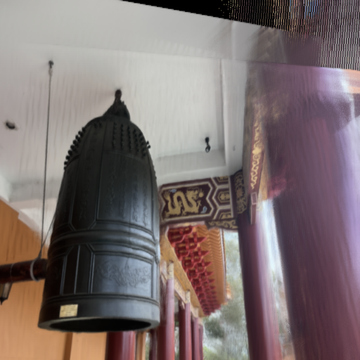}}\linethickness{0.9pt}\restoreBoxC\end{picture}
& \begin{picture}(512,512)\put(0,0){\includegraphics[width=512\unitlength]{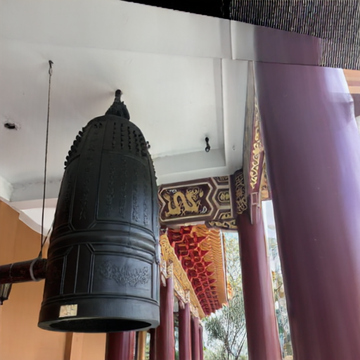}}\linethickness{0.9pt}\restoreBoxC\end{picture}
& \begin{picture}(512,512)\put(0,0){\includegraphics[width=512\unitlength]{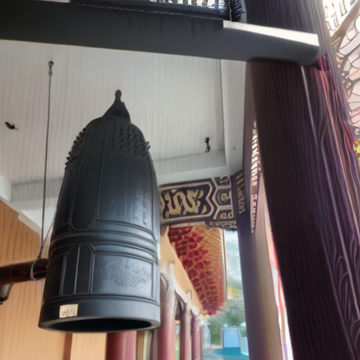}}\linethickness{0.9pt}\restoreBoxC\end{picture}
& \begin{picture}(512,512)\put(0,0){\includegraphics[width=512\unitlength]{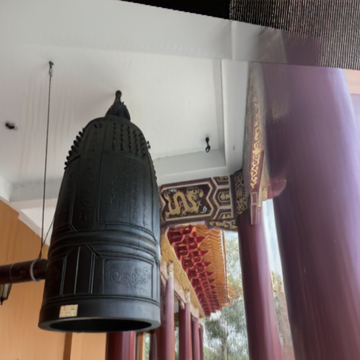}}\linethickness{0.9pt}\restoreBoxC\end{picture}
& \begin{picture}(512,512)\put(0,0){\includegraphics[width=512\unitlength]{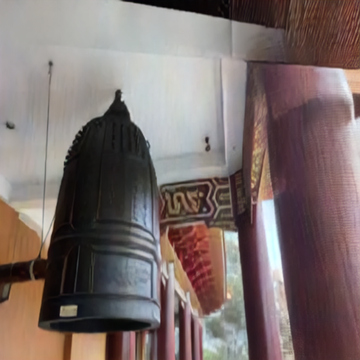}}\linethickness{0.9pt}\restoreBoxC\end{picture}
& \begin{picture}(512,512)\put(0,0){\includegraphics[width=512\unitlength]{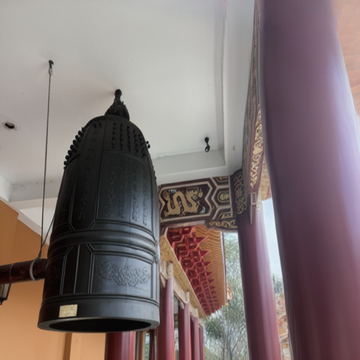}}\linethickness{0.9pt}\restoreBoxC\end{picture}
& \begin{picture}(512,512)\put(0,0){\includegraphics[width=512\unitlength]{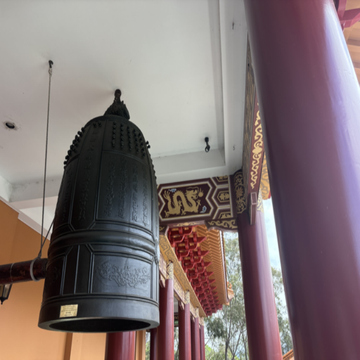}}\linethickness{0.9pt}\restoreBoxC\end{picture} \\[-0.5pt]
\begin{picture}(512,512)\put(0,0){\includegraphics[width=512\unitlength]{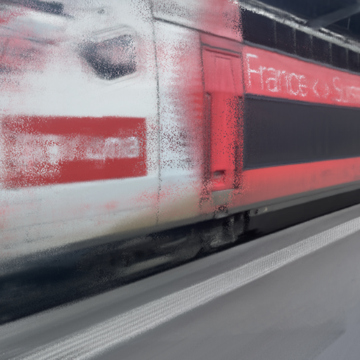}}\linethickness{0.9pt}\restoreBoxD\end{picture}
& \begin{picture}(512,512)\put(0,0){\includegraphics[width=512\unitlength]{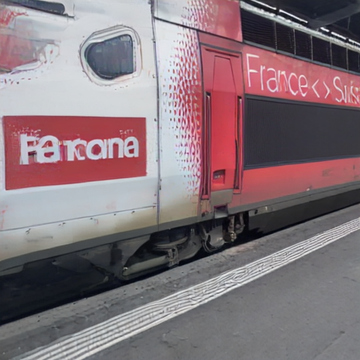}}\linethickness{0.9pt}\restoreBoxD\end{picture}
& \begin{picture}(512,512)\put(0,0){\includegraphics[width=512\unitlength]{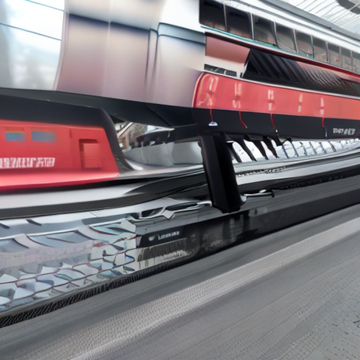}}\linethickness{0.9pt}\restoreBoxD\end{picture}
& \begin{picture}(512,512)\put(0,0){\includegraphics[width=512\unitlength]{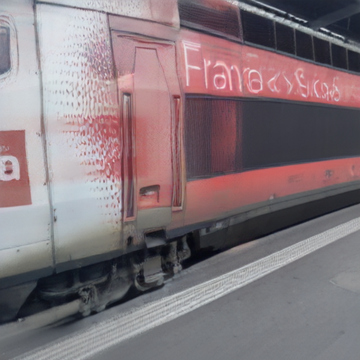}}\linethickness{0.9pt}\restoreBoxD\end{picture}
& \begin{picture}(512,512)\put(0,0){\includegraphics[width=512\unitlength]{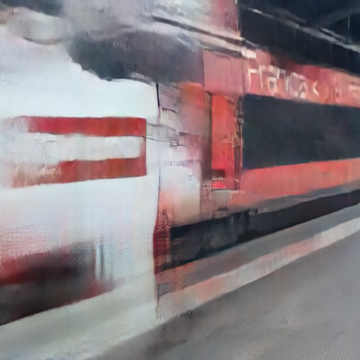}}\linethickness{0.9pt}\restoreBoxD\end{picture}
& \begin{picture}(512,512)\put(0,0){\includegraphics[width=512\unitlength]{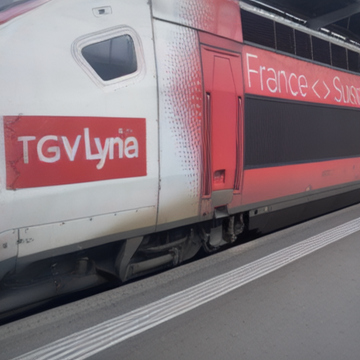}}\linethickness{0.9pt}\restoreBoxD\end{picture}
& \begin{picture}(512,512)\put(0,0){\includegraphics[width=512\unitlength]{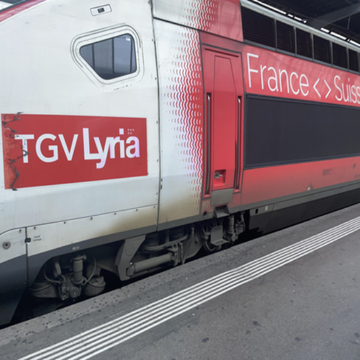}}\linethickness{0.9pt}\restoreBoxD\end{picture} \\[-1.5pt]
\end{tabular}
\endgroup
\end{minipage}
\vspace{-8pt}
\caption{\textbf{Qualitative comparison with diffusion-based generative restoration methods.} \textsuperscript{$\dagger$} denotes inference using frozen pre-trained weights.}
\label{fig:qualitative_comparison}
\label{fig:frozen_qualitative}
\end{figure*}
\subsection{Uncertainty Mixing Strategy}
\label{Sec:3}
Under the training paradigm in Sec.~\ref{Sec:2}, the diffusion model is required to learn the mapping from the rendered image $\check{I}$ to the distractor-corrupted image $I$.
However, since the rendered image $\check{I}$ lacks corresponding content for these distractors, optimizing Eq.~\ref{eq:3} would force the model to absorb distractor-corrupted supervision, thereby corrupting its generative prior and severely degrading its structural restoration capability.

We propose an Uncertainty Mixing Strategy that treats the uncertainty $\beta$ extracted in Sec.~\ref{Sec:1} as a continuous variable characterizing distractors, and accordingly models a conditional distribution $p(\cdot \mid \beta)$:
higher uncertainty introduces more perturbations, leading the model to leverage generative priors to fit distractors, whereas lower uncertainty preserves more of the original rendering for structural restoration;
this enables the model to stably learn an uncertainty-conditioned mapping.
Since $\beta$ is spatially continuous, a single training sample can simultaneously encompass varying degrees ranging from low to high uncertainty.
Consequently, the model can jointly learn a continuum of behaviors within a unified latent space, spanning from structural restoration to distractor fitting, without explicitly partitioning different degradation levels.
Specifically, given a rendered image $\check{I}$, the restored image $I^\beta$ is sampled conditioned on $\beta$:
\begin{equation}
I^\beta \sim p_\theta (\cdot \mid \check{I}, \beta)
\label{eq:4}
\end{equation}
where $p_\theta(\cdot)$ denotes the parameterized generative distribution.
For this purpose, we construct a degraded observation $\tilde{z}$ using uncertainty to serve as the conditional input:
\begin{equation}
\tilde{z} = (1-\beta) \odot\check{z} + \beta \odot \epsilon, \quad \epsilon \sim p_\epsilon(\cdot)
\label{eq:5}
\end{equation}
where $\check{z} = \mathcal{E}(\check{I})$, $\odot$ is element-wise multiplication, and $p_\epsilon(\cdot)$ represents a predefined perturbation pattern.
As shown in Fig.~\ref{Fig:3}, as $\beta$ is close to $\mathbf{0}$, $\tilde{z}$ becomes exceptionally close to $\check{z}$, and $I^\beta$ is gradually dominated by the distribution $p_\theta(\cdot \mid \check{I}, \mathbf{0})$;
at this point, the model maximally preserves the rendered content in $\check{z}$ and gradually converts into generative restoration for static structures.
Conversely, when the conditional input deviates from $\check{z}$, it relies more on the generative prior to fit distractors and align with real observations.
Accordingly, Uncertainty Mixing Strategy establishes a $\beta$-controlled continuous conditional mapping between the two behaviors;
at inference, when $\beta=\mathbf{0}$, the model naturally converts into a pure static structure restorer.

\begin{figure*}[t]
\centering
\begin{minipage}{0.96\textwidth}
\centering
\begingroup
\setlength{\tabcolsep}{0pt}
\definecolor{ablred}{RGB}{230,27,27}
\newcommand{\ablBoxA}{\linethickness{0.9pt}\put(424,59){\color{ablred}\framebox(80,80){}}}
\newcommand{\ablBoxB}{\linethickness{0.9pt}\put(76,8){\color{ablred}\framebox(80,80){}}}
\newcommand{\ablBoxC}{\linethickness{0.9pt}\put(8,12){\color{ablred}\framebox(110,280){}}}
\newcommand{\ablBoxD}{\linethickness{0.9pt}\put(115,57){\color{ablred}\framebox(390,240){}}}

\setlength{\unitlength}{0.140\linewidth}
\divide\unitlength by 512
\begin{tabular}{@{}c@{\hspace{0.003\linewidth}}c@{\hspace{0.003\linewidth}}c@{\hspace{0.003\linewidth}}c@{\hspace{0.003\linewidth}}c@{\hspace{0.003\linewidth}}c@{\hspace{0.003\linewidth}}c@{}}
\makebox[512\unitlength][c]{\fontsize{9}{10.5}\selectfont Rendered} & \makebox[512\unitlength][c]{\fontsize{9}{10.5}\selectfont Baseline} & \makebox[512\unitlength][c]{\fontsize{9}{10.5}\selectfont ControlNet} & \makebox[512\unitlength][c]{\fontsize{9}{10.5}\selectfont Concat} & \makebox[512\unitlength][c]{\fontsize{9}{10.5}\selectfont Cross Attn} & \makebox[512\unitlength][c]{\fontsize{9}{10.5}\selectfont \textbf{Ours}} & \makebox[512\unitlength][c]{\fontsize{9}{10.5}\selectfont GT} \\[-1pt]
\begin{picture}(512,512)\put(0,0){\includegraphics[width=512\unitlength]{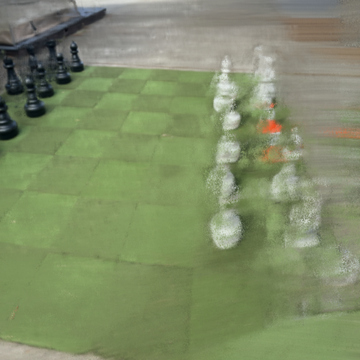}}\ablBoxA\end{picture} &
    \begin{picture}(512,512)\put(0,0){\includegraphics[width=512\unitlength]{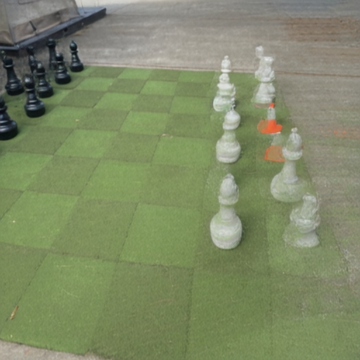}}\ablBoxA\end{picture} &
    \begin{picture}(512,512)\put(0,0){\includegraphics[width=512\unitlength]{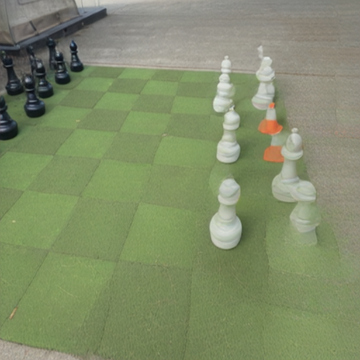}}\ablBoxA\end{picture} &
    \begin{picture}(512,512)\put(0,0){\includegraphics[width=512\unitlength]{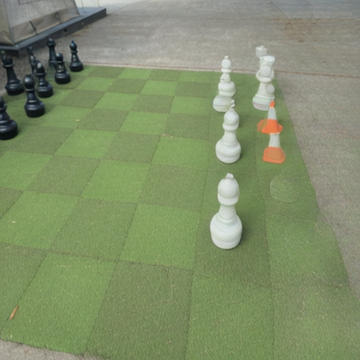}}\ablBoxA\end{picture} &
    \begin{picture}(512,512)\put(0,0){\includegraphics[width=512\unitlength]{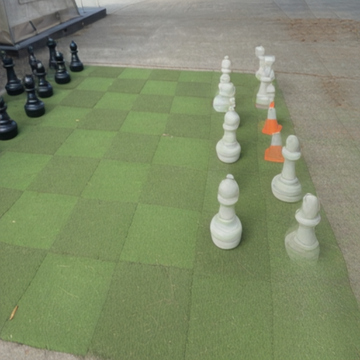}}\ablBoxA\end{picture} &
    \begin{picture}(512,512)\put(0,0){\includegraphics[width=512\unitlength]{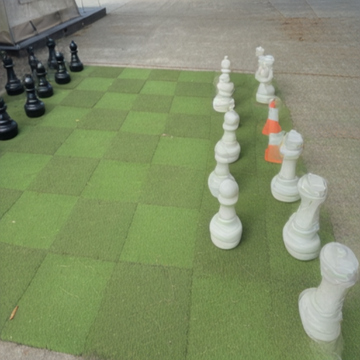}}\ablBoxA\end{picture} &
    \begin{picture}(512,512)\put(0,0){\includegraphics[width=512\unitlength]{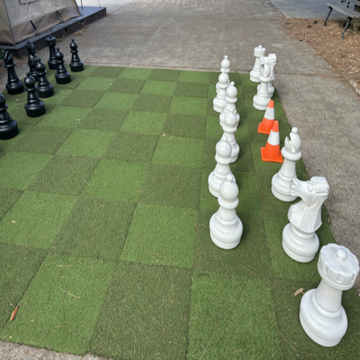}}\ablBoxA\end{picture} \\[-1.5pt]
\begin{picture}(512,512)\put(0,0){\includegraphics[width=512\unitlength]{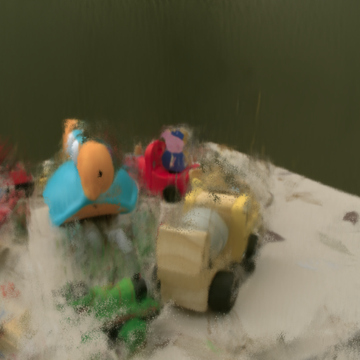}}\ablBoxB\end{picture} &
    \begin{picture}(512,512)\put(0,0){\includegraphics[width=512\unitlength]{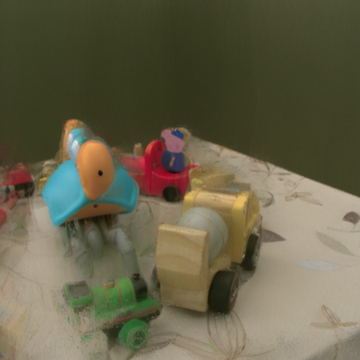}}\ablBoxB\end{picture} &
    \begin{picture}(512,512)\put(0,0){\includegraphics[width=512\unitlength]{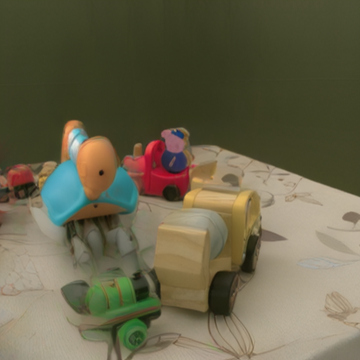}}\ablBoxB\end{picture} &
    \begin{picture}(512,512)\put(0,0){\includegraphics[width=512\unitlength]{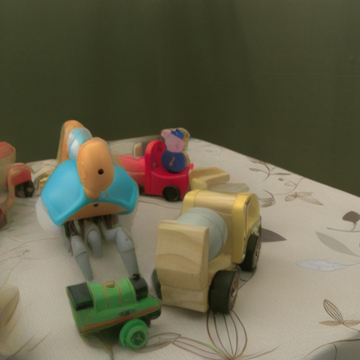}}\ablBoxB\end{picture} &
    \begin{picture}(512,512)\put(0,0){\includegraphics[width=512\unitlength]{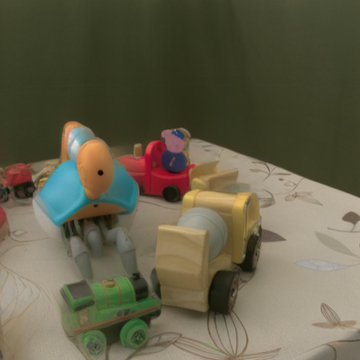}}\ablBoxB\end{picture} &
    \begin{picture}(512,512)\put(0,0){\includegraphics[width=512\unitlength]{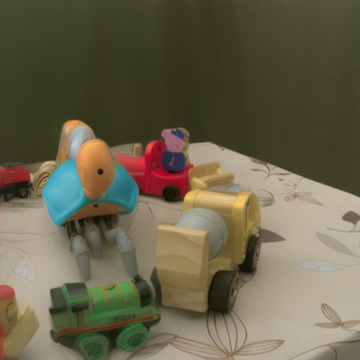}}\ablBoxB\end{picture} &
    \begin{picture}(512,512)\put(0,0){\includegraphics[width=512\unitlength]{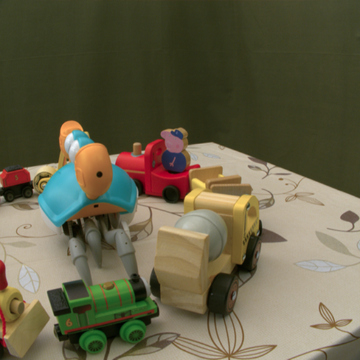}}\ablBoxB\end{picture} \\[1pt]
\end{tabular}

\par\vspace{-0.2em}
\setlength{\unitlength}{0.122\linewidth}
\divide\unitlength by 512
\begin{tabular}{@{}c@{\hspace{0.003\linewidth}}c@{\hspace{0.003\linewidth}}c@{\hspace{0.003\linewidth}}c@{\hspace{0.003\linewidth}}c@{\hspace{0.003\linewidth}}c@{\hspace{0.003\linewidth}}c@{\hspace{0.003\linewidth}}c@{}}
\makebox[512\unitlength][c]{\fontsize{9}{10.5}\selectfont Rendered} & \makebox[512\unitlength][c]{\fontsize{9}{10.5}\selectfont Uncertainty} & \makebox[512\unitlength][c]{\fontsize{9}{10.5}\selectfont Baseline} & \makebox[512\unitlength][c]{\fontsize{9}{10.5}\selectfont ControlNet} & \makebox[512\unitlength][c]{\fontsize{9}{10.5}\selectfont Concat} & \makebox[512\unitlength][c]{\fontsize{9}{10.5}\selectfont Cross Attn} & \makebox[512\unitlength][c]{\fontsize{9}{10.5}\selectfont \textbf{Ours}} & \makebox[512\unitlength][c]{\fontsize{9}{10.5}\selectfont GT} \\[-1pt]
\begin{picture}(512,512)\put(0,0){\includegraphics[width=512\unitlength]{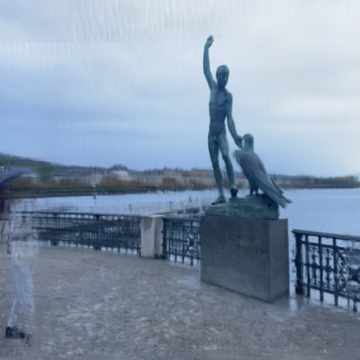}}\ablBoxC\end{picture} &
    \begin{picture}(512,512)\put(0,0){\includegraphics[width=512\unitlength]{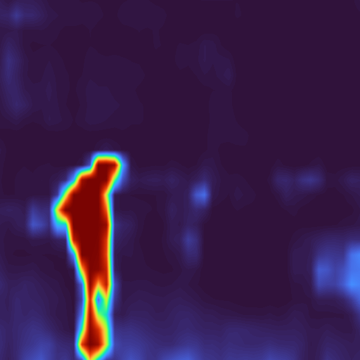}}\ablBoxC\end{picture} &
    \begin{picture}(512,512)\put(0,0){\includegraphics[width=512\unitlength]{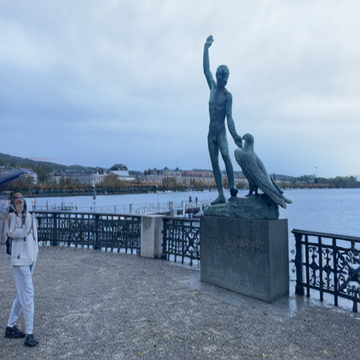}}\ablBoxC\end{picture} &
    \begin{picture}(512,512)\put(0,0){\includegraphics[width=512\unitlength]{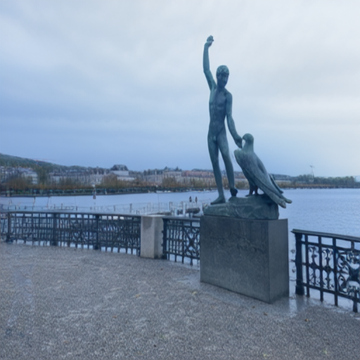}}\ablBoxC\end{picture} &
    \begin{picture}(512,512)\put(0,0){\includegraphics[width=512\unitlength]{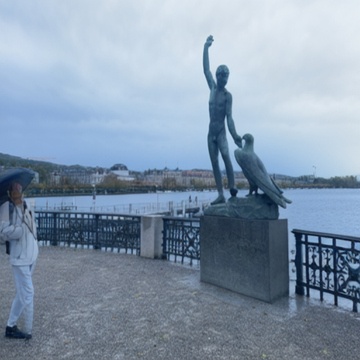}}\ablBoxC\end{picture} &
    \begin{picture}(512,512)\put(0,0){\includegraphics[width=512\unitlength]{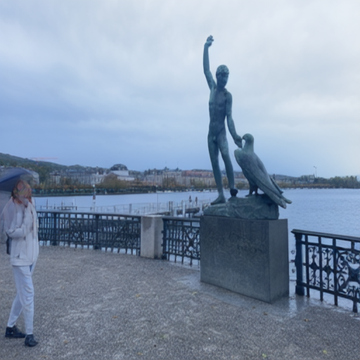}}\ablBoxC\end{picture} &
    \begin{picture}(512,512)\put(0,0){\includegraphics[width=512\unitlength]{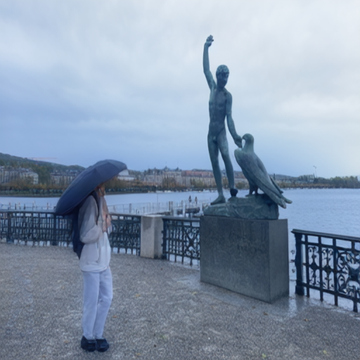}}\ablBoxC\end{picture} &
    \begin{picture}(512,512)\put(0,0){\includegraphics[width=512\unitlength]{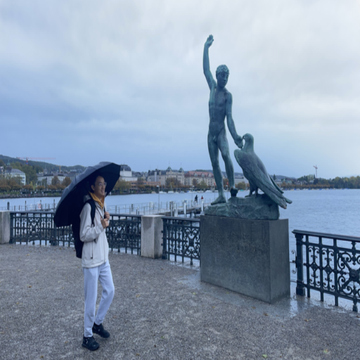}}\ablBoxC\end{picture} \\[-1.5pt]
\begin{picture}(512,512)\put(0,0){\includegraphics[width=512\unitlength]{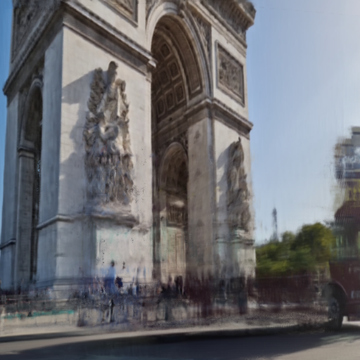}}\ablBoxD\end{picture} &
    \begin{picture}(512,512)\put(0,0){\includegraphics[width=512\unitlength]{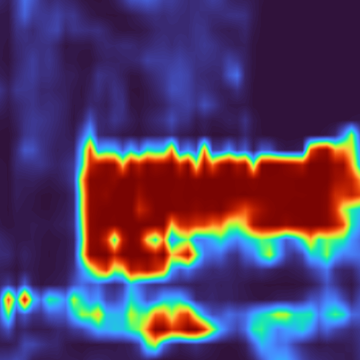}}\ablBoxD\end{picture} &
    \begin{picture}(512,512)\put(0,0){\includegraphics[width=512\unitlength]{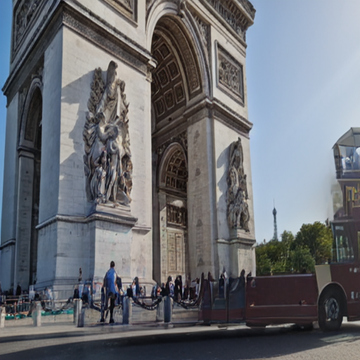}}\ablBoxD\end{picture} &
    \begin{picture}(512,512)\put(0,0){\includegraphics[width=512\unitlength]{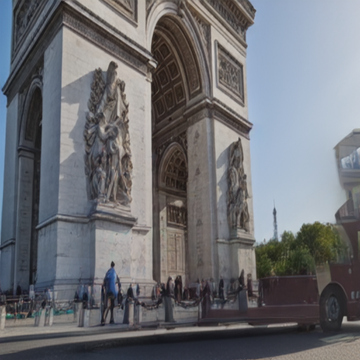}}\ablBoxD\end{picture} &
    \begin{picture}(512,512)\put(0,0){\includegraphics[width=512\unitlength]{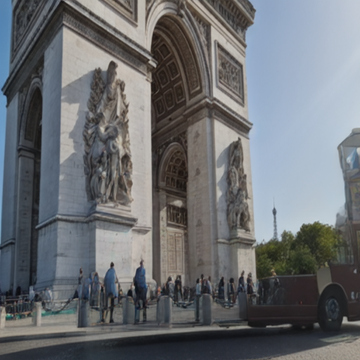}}\ablBoxD\end{picture} &
    \begin{picture}(512,512)\put(0,0){\includegraphics[width=512\unitlength]{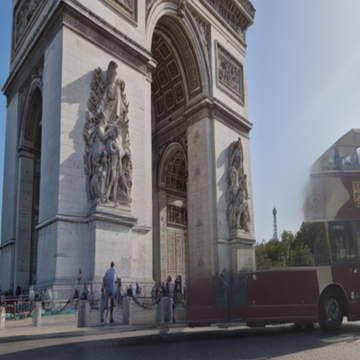}}\ablBoxD\end{picture} &
    \begin{picture}(512,512)\put(0,0){\includegraphics[width=512\unitlength]{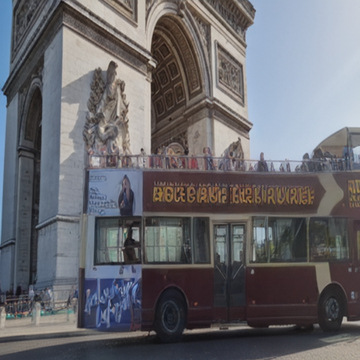}}\ablBoxD\end{picture} &
    \begin{picture}(512,512)\put(0,0){\includegraphics[width=512\unitlength]{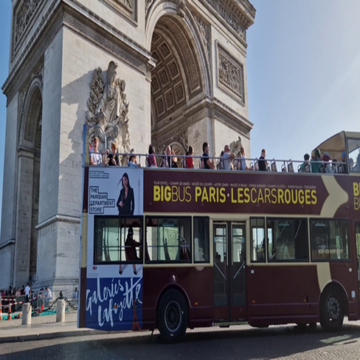}}\ablBoxD\end{picture} \\[1pt]
\end{tabular}
\endgroup
\end{minipage}
\vspace{-8pt}
\caption{\textbf{Qualitative ablation of uncertainty modulation strategies.} ``Baseline'' denotes the setting without any uncertainty modulation.}
\label{fig:ablation_qualitative}
\end{figure*}
\subsection{Multi-view Condition Injection}
\label{Sec:4}
Due to local information loss caused by distractor corruption, single-view rendering alone makes it difficult to reliably restore static structures and lacks the observational evidence needed to fit distractors.
Therefore, we introduce Multi-view Condition Injection, which enables the model to retrieve scene structure and appearance information from multiple reference views, providing complementary cross-view cues for both static structure restoration and distractor fitting.
Specifically, in addition to constructing $\tilde{z}$, we also select $R$ views as reference conditions $\{I_{r}^{ref}\}_{r=1}^R$ and encode them into latent features $z_{r}^{ref} = \mathcal{E}(I_{r}^{ref})$.
To enable cross-view interaction, we compute two types of attention outputs in each self-attention block.
First, each view independently performs cross-attention with the text prompt, yielding $X_{sv} \in \mathbb{R}^{B \times M \times N \times C}$, where $M=1+R$ with the rendered view corresponding to $m=0$, $N$ is the number of tokens and $C$ is the feature dimension.
Then, $\tilde{z}$ and $\{z_r^{ref}\}_{r=1}^R$ are concatenated along the sequence dimension to form $A \in \mathbb{R}^{B \times L \times C}$, after which self-attention is performed:
\begin{equation}
{X}_{mv} = \text{Softmax}\left(\frac{\mathbf{Q}\mathbf{K}^\top}{\sqrt{d}}\right)\mathbf{V}, \quad \mathbf{Q}=W_Q A, \; \mathbf{K}=W_K A, \; \mathbf{V}=W_VA
\end{equation}
where $W_Q$, $W_K$, and $W_V$ are projection matrices, and $d$ is the scaling dimension.
To incorporate cross-view information while preserving the original generative prior, we residually fuse ${X}_{sv}$ and ${X}_{mv}$ with a fixed weight $\alpha$:
\begin{equation}
X_{out} = {X}_{sv} + \alpha  (X_{mv} - X_{sv})
\end{equation}
Unlike Difix3D \cite{wu2025difix3d+}, which directly adopts the multi-view attention output, we retain $X_{sv}$ via residual fusion to ensure that the target view's features consistently provide a direct contribution, thereby preventing the final representation from being overly dominated by reference views.
All input views pass through the denoising backbone, after which only the rendered view feature $x_{re}$ ($m=0$) is extracted at the final layer while the remaining reference view features are discarded.
Finally, $x_{re}$ completes the denoising step and is decoded back into image space to produce the restored image $I^\beta=\mathcal{D}(x_{re})$.

\subsection{Training Objective}
\label{Sec:5}
We adopt the pixel-level reconstruction loss $\mathcal{L}_{\text{recon}}$ and a structure-aware loss $\mathcal{L}_{\text{lpips}}$ to jointly train diffusion model:
$\mathcal{L}_{\text{recon}}$ computes the $\ell_2$ distance between restored image $I^\beta$ and ground-truth image $I$ to constrain structural recovery;
$\mathcal{L}_{\text{lpips}}$ measures their perceptual discrepancy to enhance semantic consistency and improve high-frequency details affected by distractors. The overall loss is:
\begin{equation}
\mathcal{L} = \lambda_{1}\mathcal{L}_{\text{recon}} + \lambda_{2}\mathcal{L}_{\text{lpips}}
\label{eq:8}
\end{equation}
where $\lambda_{1}$ and $\lambda_{2}$ denote the loss weights.
Notably, prior methods often introduce a Gram loss to enhance textures by modeling global feature correlations \cite{wu2025difix3d+,cao2026geoquery}. However, in distractor-corrupted scenes, distractor components are also incorporated into the global statistics, which can impair the recovery of stable scene structures.

\begin{figure*}[t]
\centering
\begin{minipage}{1.0\textwidth}
\centering
\begingroup
\setlength{\tabcolsep}{0pt}
\setlength{\unitlength}{0.1645\linewidth}
\divide\unitlength by 512
\definecolor{pertred}{RGB}{230,27,27}
\newcommand{\pertBoxA}{\linethickness{0.9pt}\put(420,0){\color{pertred}\framebox(92,162){}}}
\newcommand{\pertBoxB}{\linethickness{0.9pt}\put(90,107){\color{pertred}\framebox(160,310){}}}
\begin{tabular}{@{}c@{\hspace{0.002\linewidth}}c@{\hspace{0.002\linewidth}}c@{\hspace{0.002\linewidth}}c@{\hspace{0.002\linewidth}}c@{\hspace{0.002\linewidth}}c@{}}
\makebox[512\unitlength][c]{\fontsize{9}{10.5}\selectfont Rendered} & \makebox[512\unitlength][c]{\fontsize{9}{10.5}\selectfont Gaussian} & \makebox[512\unitlength][c]{\fontsize{9}{10.5}\selectfont Uniform} & \makebox[512\unitlength][c]{\fontsize{9}{10.5}\selectfont Pixel Space} & \makebox[512\unitlength][c]{\fontsize{9}{10.5}\selectfont \textbf{Ours}} & \makebox[512\unitlength][c]{\fontsize{9}{10.5}\selectfont GT} \\[-1pt]
\begin{picture}(512,512)\put(0,0){\includegraphics[width=512\unitlength]{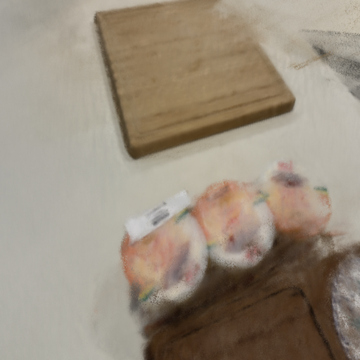}}\pertBoxA\end{picture} &
\begin{picture}(512,512)\put(0,0){\includegraphics[width=512\unitlength]{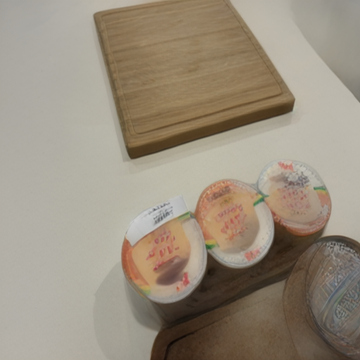}}\pertBoxA\end{picture} &
\begin{picture}(512,512)\put(0,0){\includegraphics[width=512\unitlength]{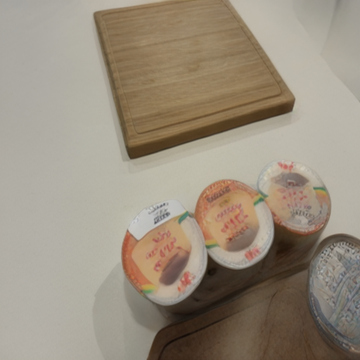}}\pertBoxA\end{picture} &
\begin{picture}(512,512)\put(0,0){\includegraphics[width=512\unitlength]{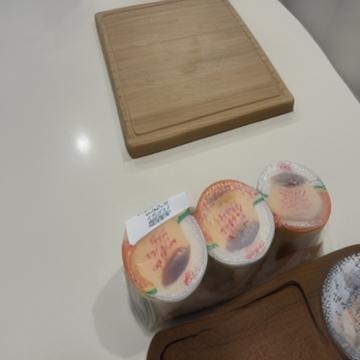}}\pertBoxA\end{picture} &
\begin{picture}(512,512)\put(0,0){\includegraphics[width=512\unitlength]{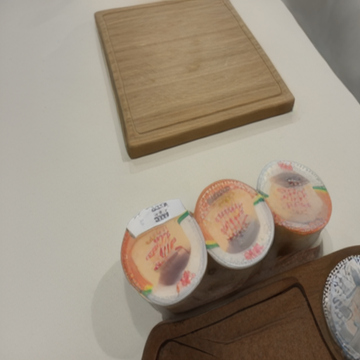}}\pertBoxA\end{picture} &
\begin{picture}(512,512)\put(0,0){\includegraphics[width=512\unitlength]{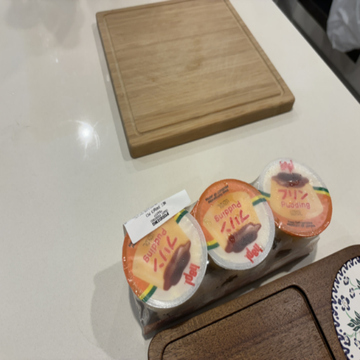}}\pertBoxA\end{picture} \\[-1.5pt]
\begin{picture}(512,512)\put(0,0){\includegraphics[width=512\unitlength]{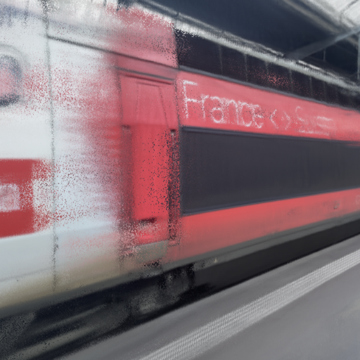}}\pertBoxB\end{picture} &
\begin{picture}(512,512)\put(0,0){\includegraphics[width=512\unitlength]{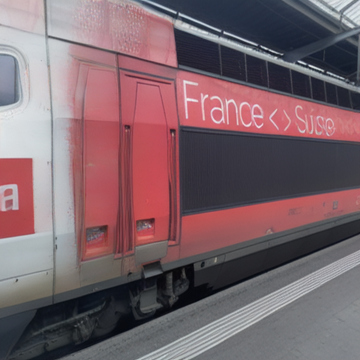}}\pertBoxB\end{picture} &
\begin{picture}(512,512)\put(0,0){\includegraphics[width=512\unitlength]{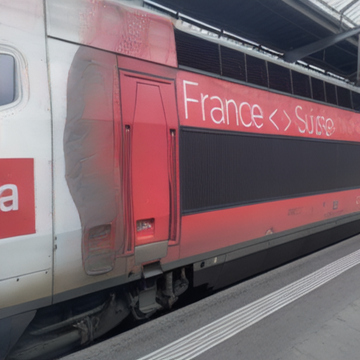}}\pertBoxB\end{picture} &
\begin{picture}(512,512)\put(0,0){\includegraphics[width=512\unitlength]{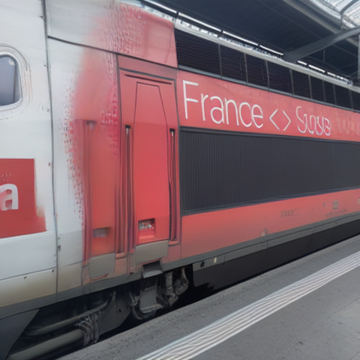}}\pertBoxB\end{picture} &
\begin{picture}(512,512)\put(0,0){\includegraphics[width=512\unitlength]{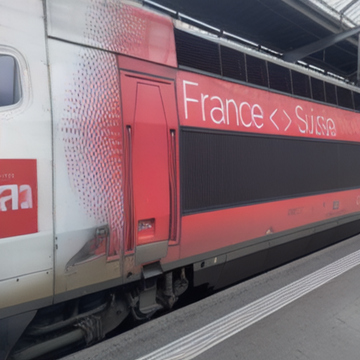}}\pertBoxB\end{picture} &
\begin{picture}(512,512)\put(0,0){\includegraphics[width=512\unitlength]{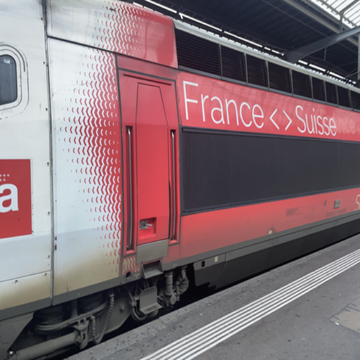}}\pertBoxB\end{picture} \\
\end{tabular}
\endgroup
\end{minipage}
\vspace{-8pt}
\caption{\textbf{Qualitative ablation of perturbation patterns and their operating spaces.}}
\label{fig:perturbation_ablation}
\end{figure*}
\section{Experiments}
\subsection{Datasets and Baselines}
\label{Sec:6}
We train on the distractor-corrupted datasets DF3DV-1K \cite{lu2026df3dv} and On-the-go \cite{ren2024nerf}, and evaluate on DF3DV-41 and On-the-go for in-domain, and on RobustNeRF \cite{sabour2023robustnerf} for cross-domain.
We compare UG-Diff against recent diffusion-based restoration methods, including Difix3D \cite{wu2025difix3d+}, GenFusion \cite{wu2025genfusion}, ArtiFixer \cite{de2026artifixer} and GeoQuery \cite{cao2026geoquery}.
For a fair comparison, we train all baselines on the above datasets to evaluate their robustness to corrupted supervision;
we also directly perform inference with their pretrained weights to assess adaptability to scene-specific corruptions.

\subsection{Experiment Settings}
\label{Sec:7}
We adopt SD-Turbo \cite{sauer2024adversarial} as the base diffusion model and fine-tune it using the AdamW optimizer, with a learning rate of $2 \times 10^{-5}$ and a batch size of 1. 
Unless otherwise specified, we set the number of reference views to $R=2$, the fusion coefficient to $\alpha=0.7$, and the loss weights to $\lambda_{1}=1.0$ and $\lambda_{2}=1.0$. 
All input images are processed at a resolution of $512 \times 512$. We employ MU-GeNeRF \cite{Mu2026GeNeRF} as the neural rendering backbone to generate the rendered image $\check{I}$ and the corresponding uncertainty map $\beta$, which serve as inputs to UG-Diff. All experiments are conducted on a single NVIDIA A6000 GPU.

\subsection{Comparison of Restoration Quality}
\label{Sec:8}
As shown in Fig.~\ref{fig:qualitative_comparison} and Tab.~\ref{tab:quantitative_comparison}, compared with the original MU-GeNeRF renderings, UG-Diff effectively mitigates artifacts and missing textures caused by distractors, substantially enhancing overall rendering quality, with particularly notable gains in LPIPS/FID.
In contrast, Difix3D and ArtiFixer yield negative gains in PSNR/SSIM on all three datasets, and GeoQuery shows inconsistent gains, indicating a failure to reliably preserve scene structure, while GenFusion suffers a marked performance drop.
We hypothesize that they rely on clean and consistent supervision to constrain generation, and are thus prone to overfit distractor-corrupted targets during training while disrupting the original generative prior;
furthermore, on unseen cross-domain data, frozen generative priors struggle to adapt to complex corruptions, causing restoration results to deviate from the actual structure.
Conversely, UG-Diff leverages uncertainty to modulate perturbations, enabling the model to adapt to distractor-corrupted supervision and learn a continuum of behaviors ranging from static structure restoration to distractor fitting, thereby improving rendering restoration robustness in complex scenes.

\begin{table}[t]
    \centering
    \caption{\textbf{Quantitative Comparison of Ablation Components.}
    “Ours” denotes the default setting: Uncertainty Mixing with Checkerboard Noise applied in latent space.}
    \label{tab:ablation}
    \vspace{-4pt}
    \scalebox{1.00}{\begingroup
    \setlength{\tabcolsep}{4pt}
    \renewcommand{\arraystretch}{0.95}
    \setlength{\aboverulesep}{1.2pt}
    \setlength{\belowrulesep}{1.2pt}
    \begin{tabular}{@{}lcccc@{}}
        \toprule
        \textbf{Setting}
        & \textbf{PSNR}$\uparrow$
        & \textbf{SSIM}$\uparrow$
        & \textbf{LPIPS}$\downarrow$
        & \textbf{FID}$\downarrow$ \\
        \midrule

        Baseline
        & 20.45 & 0.668 & 0.317 & 40.66 \\

        \midrule
        \multicolumn{5}{@{}l}{\textit{Uncertainty Modulation}} \\
        ControlNet
        & 21.00 & 0.684 & 0.280 & 31.38 \\
        Concat
        & \underline{21.47} & \underline{0.691} & 0.256 & 25.79 \\
        Cross Attention
        & 21.32 & \textbf{0.694} & 0.255 & 26.23 \\

        \midrule
        \multicolumn{5}{@{}l}{\textit{Perturbation Pattern}} \\
        Uniform Noise
        & 21.31 & 0.689 & \underline{0.254} & \underline{25.42} \\
        Gaussian Noise
        & 21.24 & 0.687 & 0.256 & 25.88 \\

        \midrule
        \multicolumn{5}{@{}l}{\textit{Operation Space}} \\
        Pixel Space
        & 21.27 & 0.668 & 0.262 & 25.81 \\

        \midrule
        \textbf{Ours}
        & \textbf{21.60} & \textbf{0.694} & \textbf{0.246} & \textbf{24.77} \\

        \bottomrule
    \end{tabular}
    \endgroup
    }
    \vspace{-2pt}
\end{table}
\begin{figure*}[t]
\centering
\begingroup
\newlength{\attngap}
\setlength{\attngap}{2pt}
\newlength{\attnwidth}
\setlength{\attnwidth}{\dimexpr(1.0\textwidth-7\attngap)/8\relax}
\newcommand{\attnBoxA}{\put(5,\numexpr512-207-298\relax){\color{red}\framebox(193,298){}}}
\newcommand{\attnBoxB}{\put(139,\numexpr512-5-273\relax){\color{red}\framebox(111,273){}}}
\noindent\vtop{\offinterlineskip
  \hbox{\strut{\fontsize{9}{10.5}\selectfont
    \makebox[\attnwidth]{Rendered}\kern\attngap
    \makebox[\attnwidth]{Uncertainty}\kern\attngap
    \makebox[\attnwidth]{Ours Ref. 1}\kern\attngap
    \makebox[\attnwidth]{Ours Ref. 2}\kern\attngap
    \makebox[\attnwidth]{Ours Restored}\kern\attngap
    \makebox[\attnwidth]{Difix3D Ref. 1}\kern\attngap
    \makebox[\attnwidth]{Difix3D Ref. 2}\kern\attngap
    \makebox[\attnwidth]{Difix3D Restored}}}\vskip-1pt
  \hbox{{\setlength{\unitlength}{\dimexpr\attnwidth/512\relax}\begin{picture}(512,512)\put(0,0){\includegraphics[width=\attnwidth]{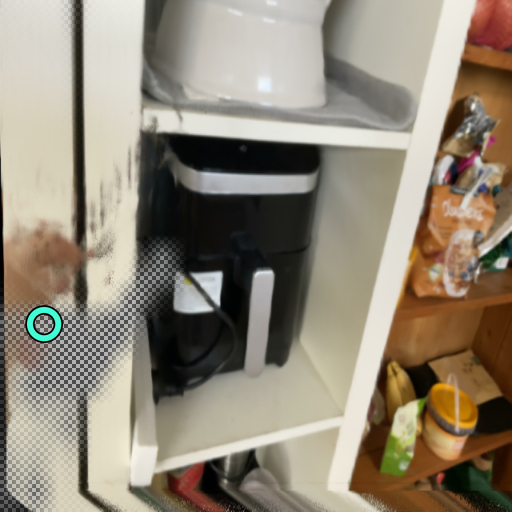}}\linethickness{0.9pt}\attnBoxA\end{picture}}\kern\attngap
    \includegraphics[width=\attnwidth]{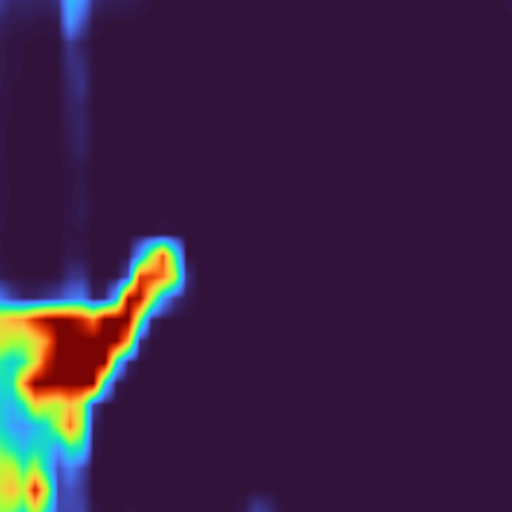}\kern\attngap
    \includegraphics[width=\attnwidth]{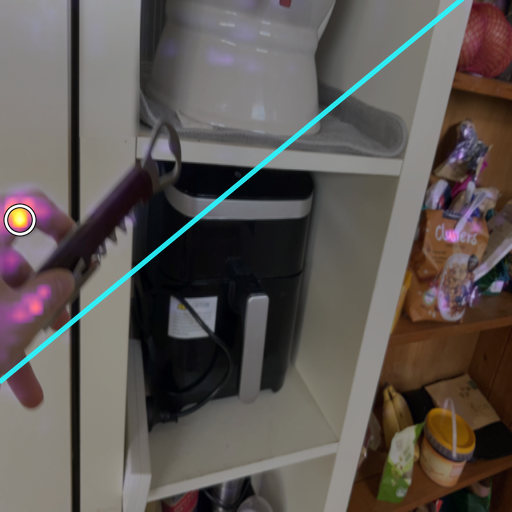}\kern\attngap
    \includegraphics[width=\attnwidth]{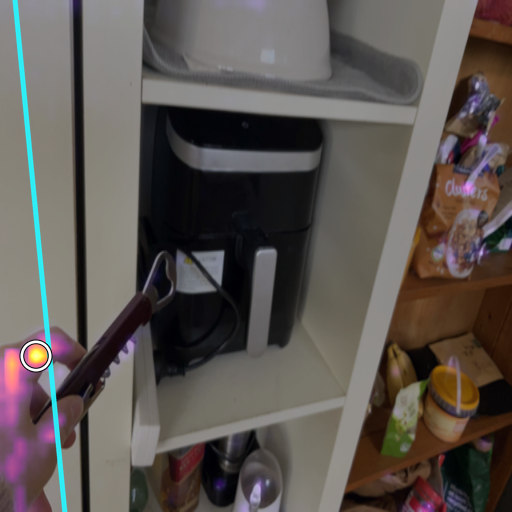}\kern\attngap
    {\setlength{\unitlength}{\dimexpr\attnwidth/512\relax}\begin{picture}(512,512)\put(0,0){\includegraphics[width=\attnwidth]{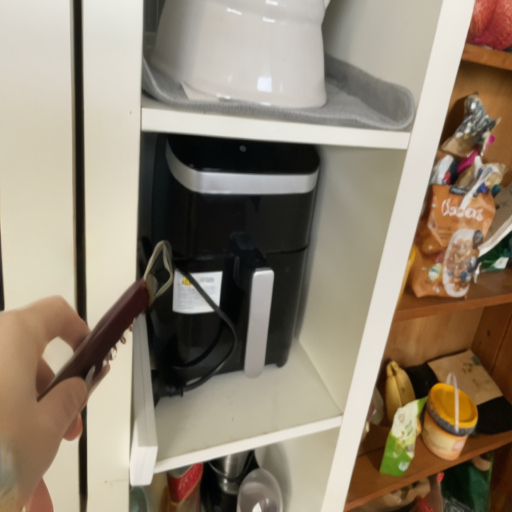}}\linethickness{0.9pt}\attnBoxA\end{picture}}\kern\attngap
    \includegraphics[width=\attnwidth]{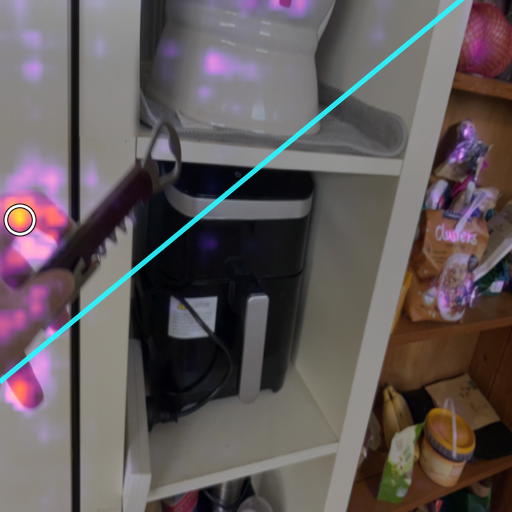}\kern\attngap
    \includegraphics[width=\attnwidth]{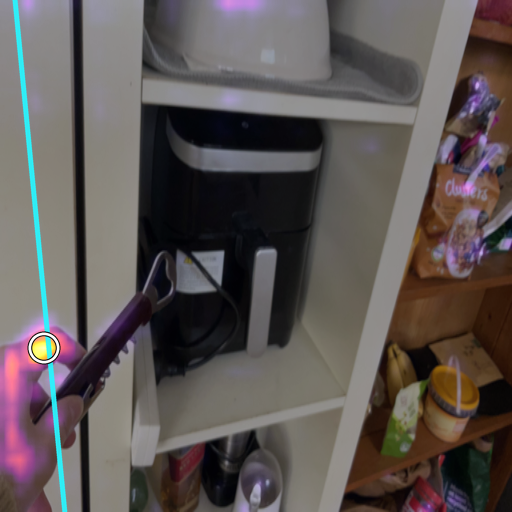}\kern\attngap
    {\setlength{\unitlength}{\dimexpr\attnwidth/512\relax}\begin{picture}(512,512)\put(0,0){\includegraphics[width=\attnwidth]{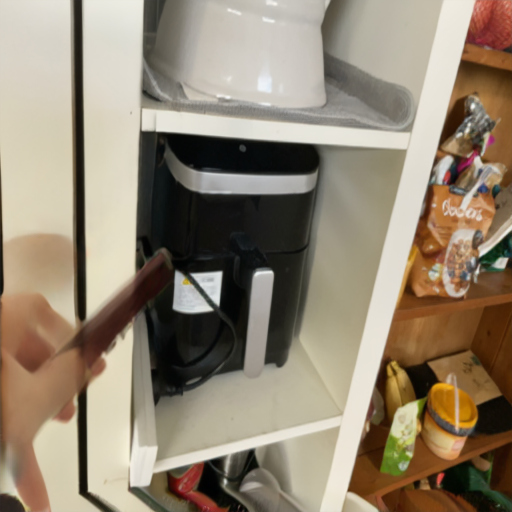}}\linethickness{0.9pt}\attnBoxA\end{picture}}}%
  \hbox{{\setlength{\unitlength}{\dimexpr\attnwidth/512\relax}\begin{picture}(512,512)\put(0,0){\includegraphics[width=\attnwidth]{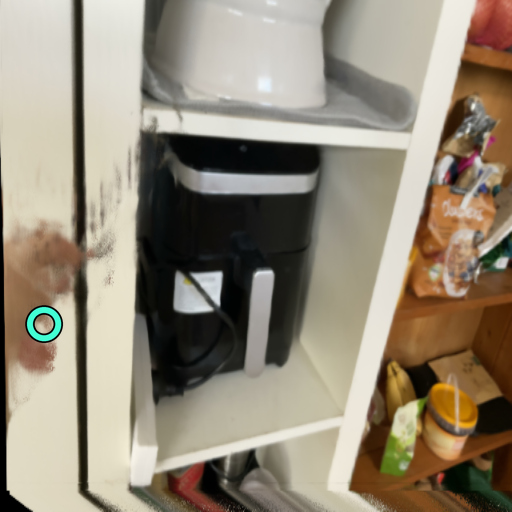}}\linethickness{0.9pt}\attnBoxA\end{picture}}\kern\attngap
    \includegraphics[width=\attnwidth]{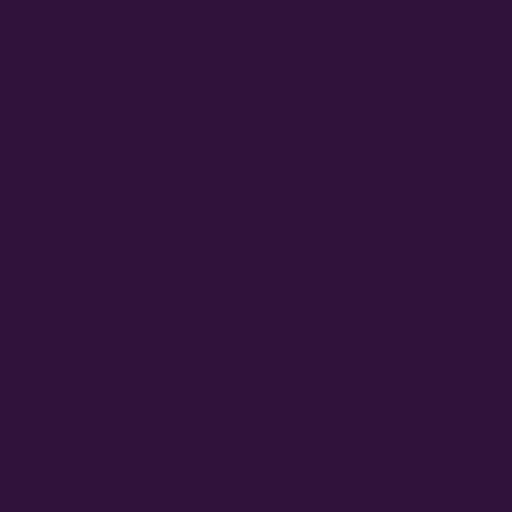}\kern\attngap
    \includegraphics[width=\attnwidth]{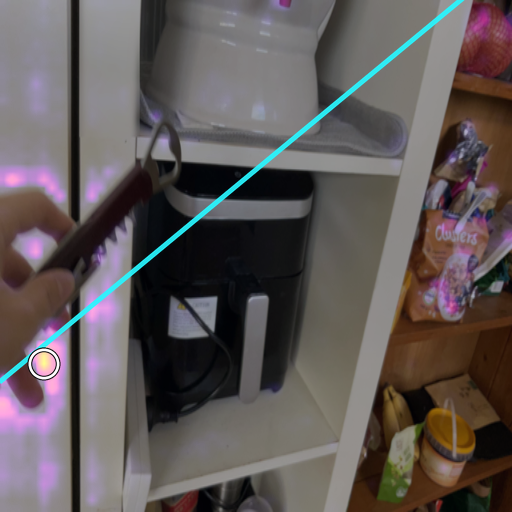}\kern\attngap
    \includegraphics[width=\attnwidth]{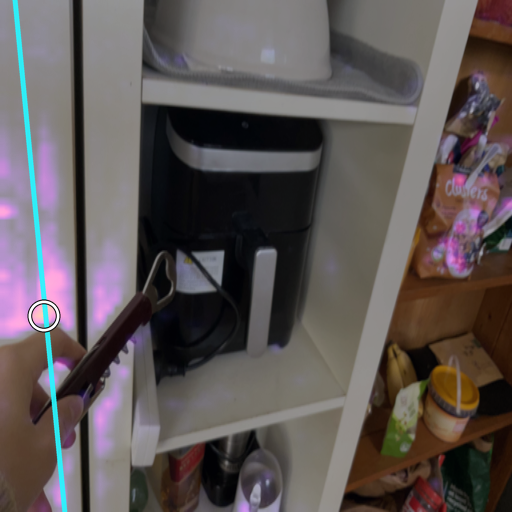}\kern\attngap
    {\setlength{\unitlength}{\dimexpr\attnwidth/512\relax}\begin{picture}(512,512)\put(0,0){\includegraphics[width=\attnwidth]{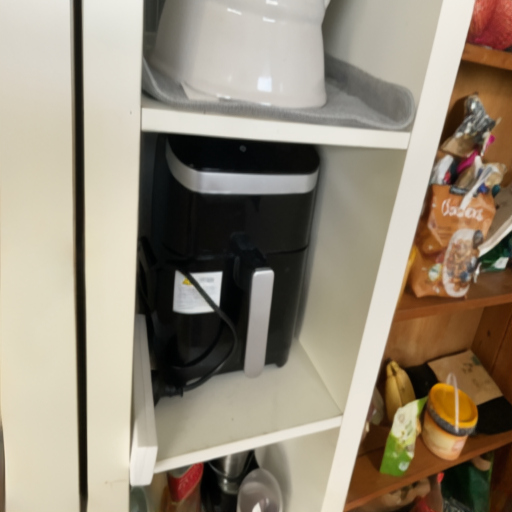}}\linethickness{0.9pt}\attnBoxA\end{picture}}\kern\attngap
    \includegraphics[width=\attnwidth]{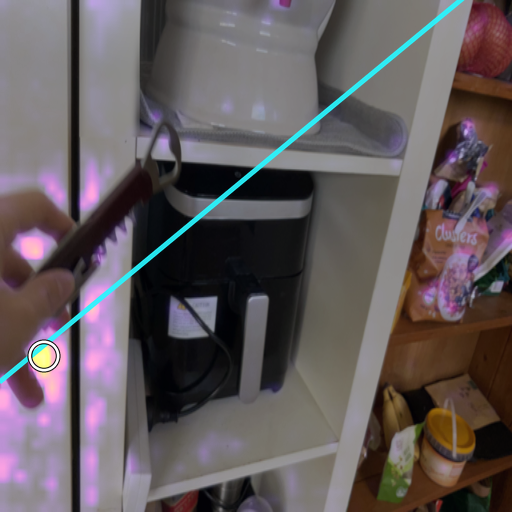}\kern\attngap
    \includegraphics[width=\attnwidth]{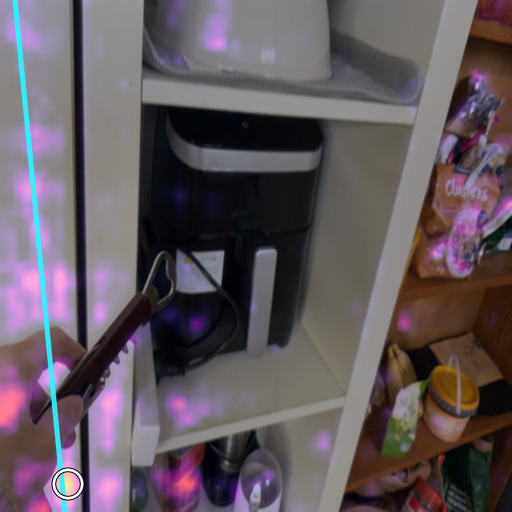}\kern\attngap
    {\setlength{\unitlength}{\dimexpr\attnwidth/512\relax}\begin{picture}(512,512)\put(0,0){\includegraphics[width=\attnwidth]{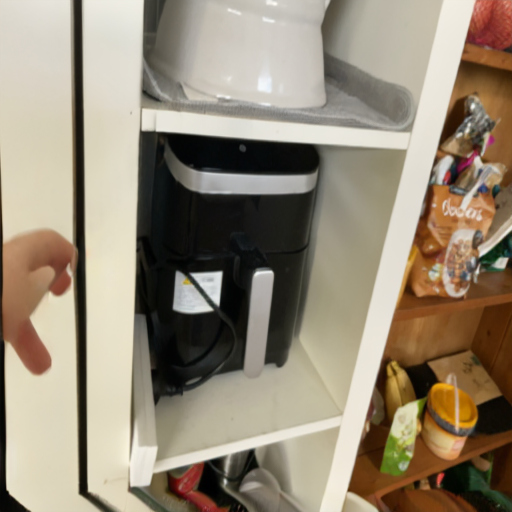}}\linethickness{0.9pt}\attnBoxA\end{picture}}}\vskip2pt
  \hbox{{\setlength{\unitlength}{\dimexpr\attnwidth/512\relax}\begin{picture}(512,512)\put(0,0){\includegraphics[width=\attnwidth]{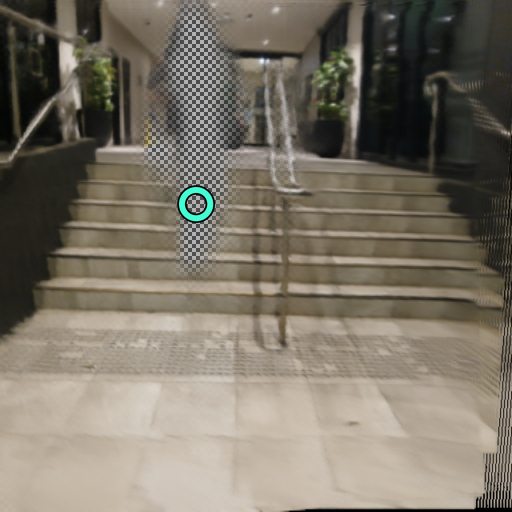}}\linethickness{0.9pt}\attnBoxB\end{picture}}\kern\attngap
    \includegraphics[width=\attnwidth]{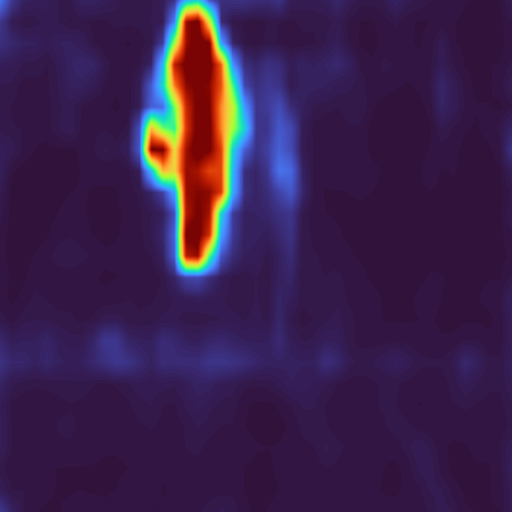}\kern\attngap
    \includegraphics[width=\attnwidth]{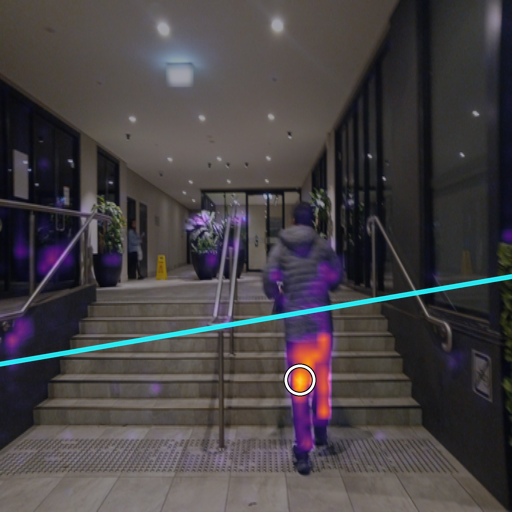}\kern\attngap
    \includegraphics[width=\attnwidth]{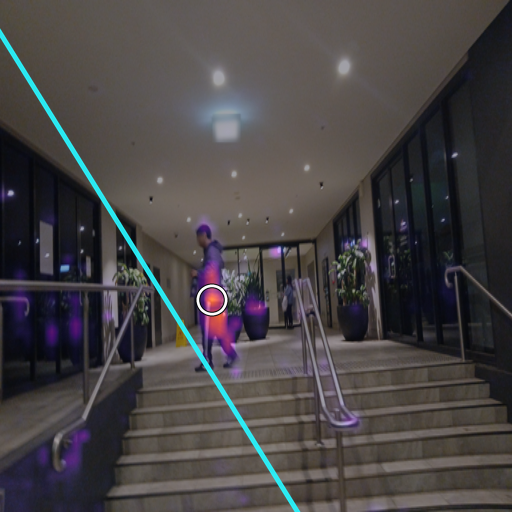}\kern\attngap
    {\setlength{\unitlength}{\dimexpr\attnwidth/512\relax}\begin{picture}(512,512)\put(0,0){\includegraphics[width=\attnwidth]{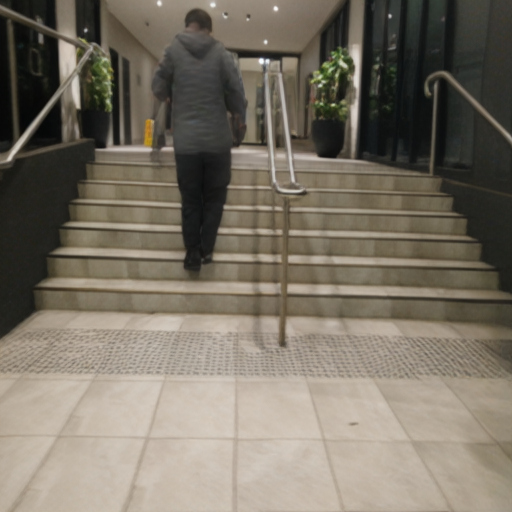}}\linethickness{0.9pt}\attnBoxB\end{picture}}\kern\attngap
    \includegraphics[width=\attnwidth]{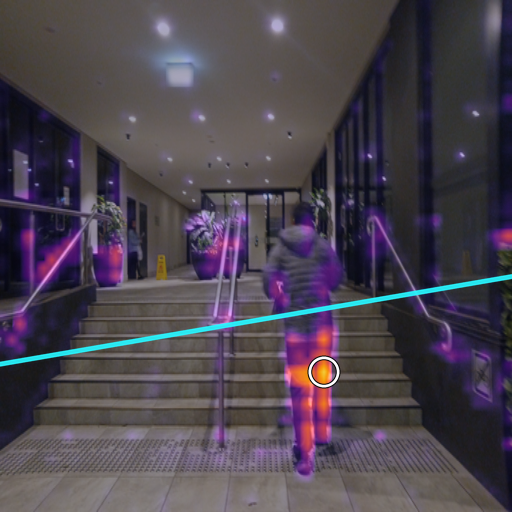}\kern\attngap
    \includegraphics[width=\attnwidth]{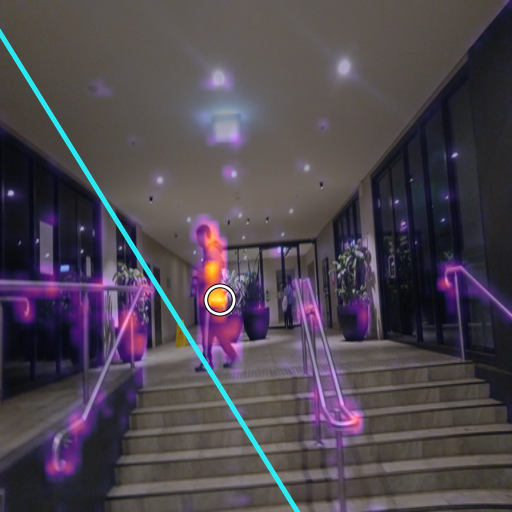}\kern\attngap
    {\setlength{\unitlength}{\dimexpr\attnwidth/512\relax}\begin{picture}(512,512)\put(0,0){\includegraphics[width=\attnwidth]{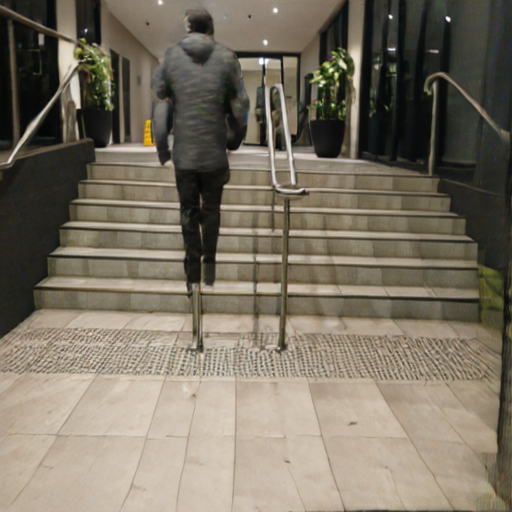}}\linethickness{0.9pt}\attnBoxB\end{picture}}}%
  \hbox{{\setlength{\unitlength}{\dimexpr\attnwidth/512\relax}\begin{picture}(512,512)\put(0,0){\includegraphics[width=\attnwidth]{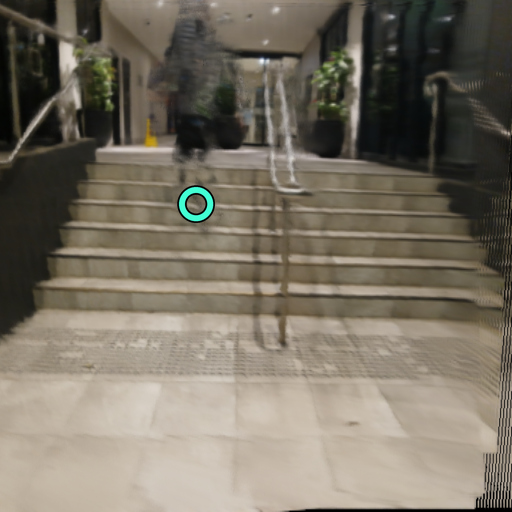}}\linethickness{0.9pt}\attnBoxB\end{picture}}\kern\attngap
    \includegraphics[width=\attnwidth]{fig/attention-off-uncertainty.png}\kern\attngap
    \includegraphics[width=\attnwidth]{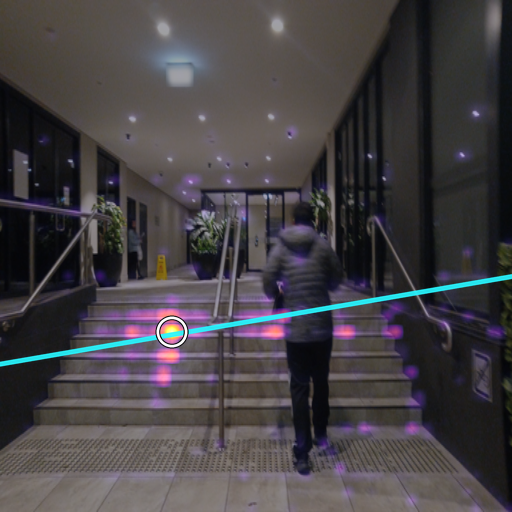}\kern\attngap
    \includegraphics[width=\attnwidth]{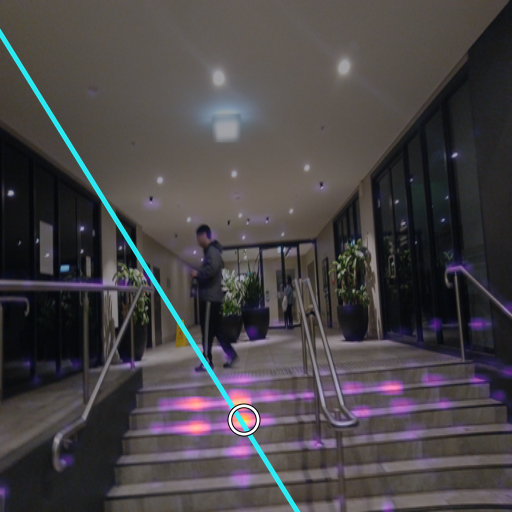}\kern\attngap
    {\setlength{\unitlength}{\dimexpr\attnwidth/512\relax}\begin{picture}(512,512)\put(0,0){\includegraphics[width=\attnwidth]{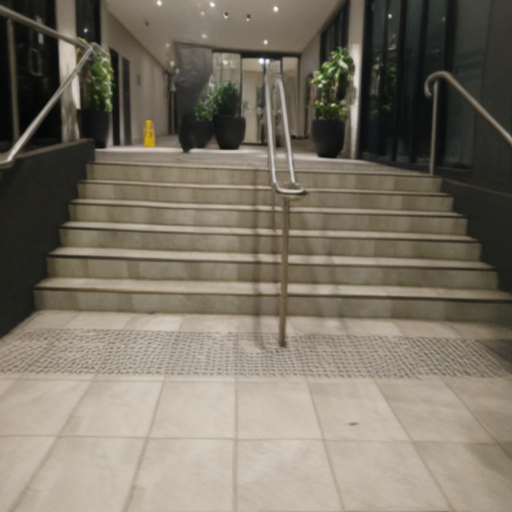}}\linethickness{0.9pt}\attnBoxB\end{picture}}\kern\attngap
    \includegraphics[width=\attnwidth]{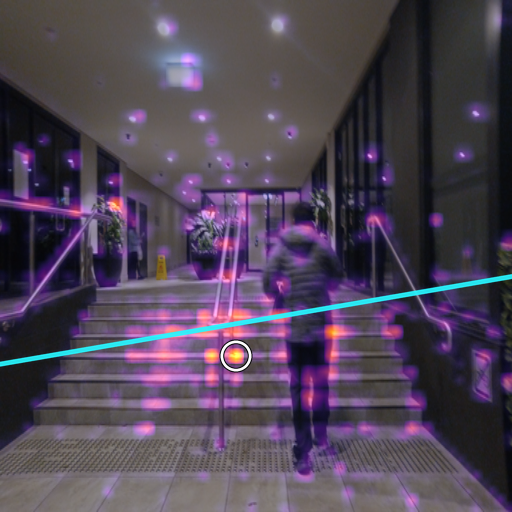}\kern\attngap
    \includegraphics[width=\attnwidth]{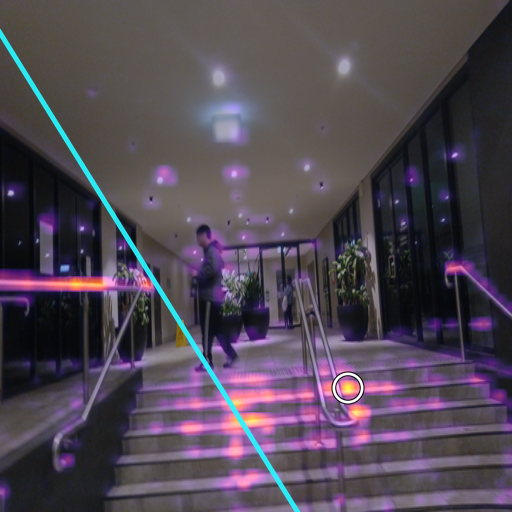}\kern\attngap
    {\setlength{\unitlength}{\dimexpr\attnwidth/512\relax}\begin{picture}(512,512)\put(0,0){\includegraphics[width=\attnwidth]{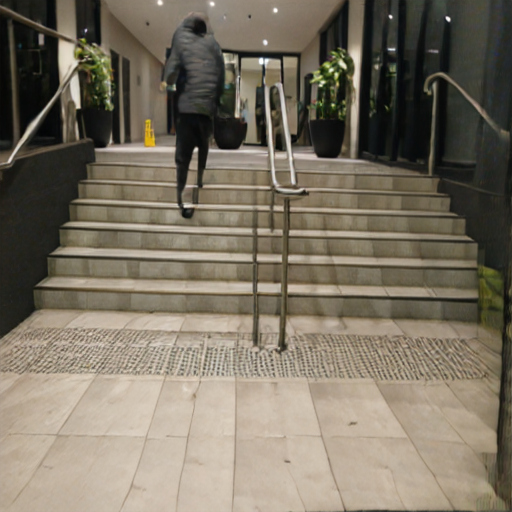}}\linethickness{0.9pt}\attnBoxB\end{picture}}}}\par
\endgroup
\vspace{-4pt}
\caption{\textbf{Effectiveness of Uncertainty Mixing and Multi-view Condition Injection.}
Each scene contains two rows: the top row applies perturbations modulated by the Uncertainty Mixing Strategy, while the bottom row removes the perturbation ($\beta=\mathbf{0}$). From left to right: the rendered view, the uncertainty map, the reference-view attention maps (Ours Ref. 1 and 2) and restored result (Ours Restored) using our Multi-view Condition Injection, and the reference-view attention maps (Difix3D Ref. 1 and 2) and restored result (Difix3D Restored) using the Difix3D-style attention mechanism.}
\label{fig:cross_attention}
\end{figure*}

\subsection{Ablation Study}
\label{Sec:9}
As shown in Fig.~\ref{fig:ablation_qualitative} and Tab.~\ref{tab:ablation}, we first investigate different uncertainty modulation strategies for modeling the conditional distribution in Eq.~\ref{eq:4} (details in Appendix).
All strategies outperform the Baseline, confirming the effectiveness of uncertainty conditioning in jointly learning static structure restoration and distractor fitting.
Specifically, ControlNet struggles to sufficiently alter the generation trajectory, limiting its generative capability in degraded regions. Cancat directly introduces uncertainty along the channel dimension without explicit spatial modulation, while Cross Attention relies on token-level feature matching that may weaken local spatial correspondences.
In contrast, Uncertainty Mixing in Eq.~\ref{eq:5} smoothly incorporates uncertainty into the structural signal through continuous element-wise modulation, enabling more stable learning of restoration behaviors under distractor-corrupted supervision.

As shown in Fig.~\ref{fig:perturbation_ablation}, further ablation on the perturbation patterns and their operating spaces reveals that checkerboard noise outperforms both uniform and Gaussian noise.
This may be because its regular structured perturbations help the model better distinguish distractors from scene structure; applying perturbations in the latent space directly acts on the denoising process, making uncertainty modulation in latent space outperform that in pixel space.
As shown in Tab.~\ref{tab:ref_views}, the analysis of Multi-view Condition Injection reveals that only two views significantly improve restoration performance, with particularly notable gains in LPIPS and FID.
This suggests that a small number of cross-view observations can already provide effective complementary cues.
As more reference views are added, performance saturates; we therefore set $R=2$ by default.

\begin{table}[t]
    \centering
    \caption{\textbf{Ablation on Multi-View Condition Injection.}
    $R=2$ is used as the default setting.}
    \label{tab:ref_views}
    \vspace{-4pt}
    \scalebox{1.00}{\begingroup
    \setlength{\tabcolsep}{4pt}
    \renewcommand{\arraystretch}{0.95}
    \setlength{\aboverulesep}{1.2pt}
    \setlength{\belowrulesep}{1.2pt}
    \begin{tabular}{@{}lcccc@{}}
        \toprule
        \textbf{Ref. Views}
        & \textbf{PSNR}$\uparrow$
        & \textbf{SSIM}$\uparrow$
        & \textbf{LPIPS}$\downarrow$
        & \textbf{FID}$\downarrow$ \\
        \midrule

        $R=0$ & 20.77 & 0.686 & 0.297 & 38.54 \\
        $\mathbf{R=2}$ & \textbf{21.60} & \textbf{0.694} & \textbf{0.246} & \underline{24.77} \\
        $R=4$ & 21.40 & 0.692 & \underline{0.252} & 24.84 \\
        $R=6$ & \underline{21.53} & \underline{0.693} & \textbf{0.246} & \textbf{24.46} \\

        \bottomrule
    \end{tabular}
    \endgroup
    }
    \vspace{-2pt}
\end{table}
To further verify the effects of the Uncertainty Mixing Strategy and Multi-view Condition Injection, we visualize in Fig.~\ref{fig:cross_attention} the cross-view attention distributions of Query tokens from the same region with and without perturbation; for comparison, we also replace our Multi-view Condition Injection with the Difix3D-style attention mechanism while keeping the Uncertainty Mixing Strategy unchanged.
When the perturbation is modulated by the Uncertainty Mixing Strategy (top), the attention peaks in the reference views deviate markedly from the epipolar lines and focus directly on transient distractors, consistent with the distractor-fitting behavior learned under high uncertainty;
once the perturbation is removed (bottom, i.e., $\beta=\mathbf{0}$), the attention exhibits implicit geometric correspondences consistent with static structures, with peaks mostly located near the epipolar lines, thereby providing complementary cues for static structure restoration.
In contrast, with the Difix3D-style attention mechanism, although the attention responses exhibit similar changes with perturbation, their overall distributions are more dispersed and fail to effectively focus on content relevant to the query region:
correspondingly, its distractor-fitting results exhibit ghosting and distortion, and noticeable distractor residues remain in the restored results even after the perturbation is removed.
This indicates that the Uncertainty Mixing Strategy not only regulates the utilization of generative priors but also adaptively guides cross-view feature aggregation according to uncertainty, enabling a transition between distractor fitting and static structure restoration. 
Meanwhile, Multi-view Condition Injection retains target-view features to prevent the reference views from overly dominating, resulting in more focused and effective cross-view feature aggregation and thereby improving performance under both behaviors.

\begin{figure}[t]
\centering
\begingroup
\fontsize{8}{9.5}\selectfont
\newcommand{\mixwidth}{\dimexpr(\linewidth-25pt)/5\relax}
\begin{tabular}{@{}c@{\hspace{1.5pt}}c@{\hspace{3pt}}c@{\hspace{1.5pt}}c@{\hspace{1pt}}c@{\hspace{1pt}}c@{\hspace{1pt}}c@{}}
 & & & Difix3D & GenFusion & GeoQuery & ArtiFixer \\[0pt]
\makebox[8pt][r]{\raisebox{-.5\height}{\rotatebox{90}{Rendered}}} &
    \raisebox{-.5\height}{\includegraphics[width=\mixwidth]{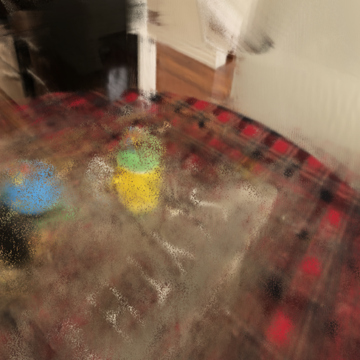}} & \makebox[8pt][r]{\raisebox{-.5\height}{\rotatebox{90}{w/o uncer}}} &
    \raisebox{-.5\height}{\includegraphics[width=\mixwidth]{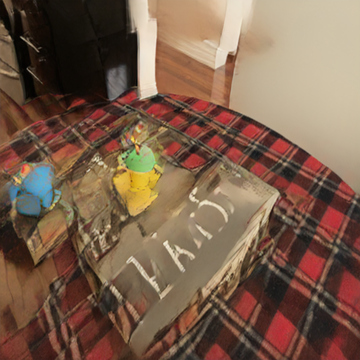}} &
    \raisebox{-.5\height}{\includegraphics[width=\mixwidth]{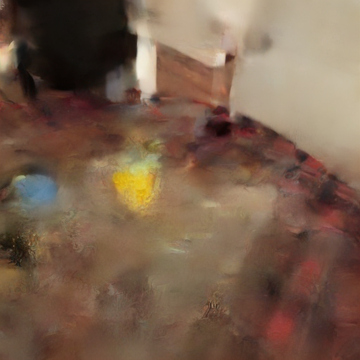}} &
    \raisebox{-.5\height}{\includegraphics[width=\mixwidth]{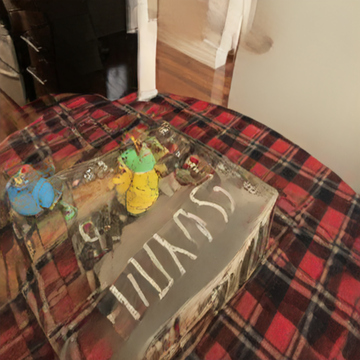}} &
    \raisebox{-.5\height}{\includegraphics[width=\mixwidth]{fig/general-a-artifixer-base.jpg}}\\
\noalign{\vskip 1pt}
\makebox[8pt][r]{\raisebox{-.5\height}{\rotatebox{90}{GT}}} &
    \raisebox{-.5\height}{\includegraphics[width=\mixwidth]{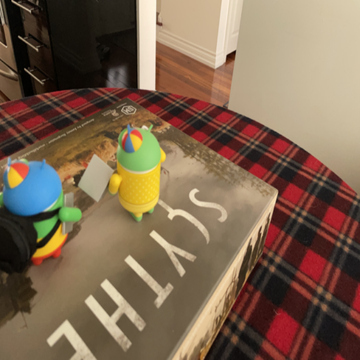}} & \makebox[8pt][r]{\raisebox{-.5\height}{\rotatebox{90}{w/ uncer}}} &
    \raisebox{-.5\height}{\includegraphics[width=\mixwidth]{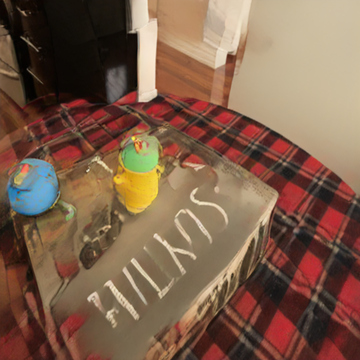}} &
    \raisebox{-.5\height}{\includegraphics[width=\mixwidth]{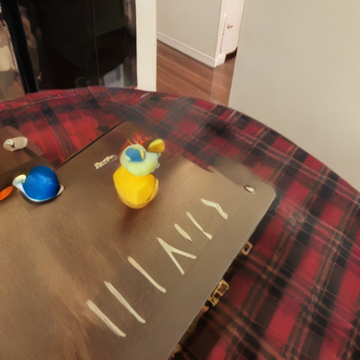}} &
    \raisebox{-.5\height}{\includegraphics[width=\mixwidth]{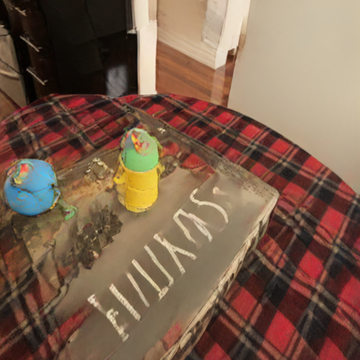}} &
    \raisebox{-.5\height}{\includegraphics[width=\mixwidth]{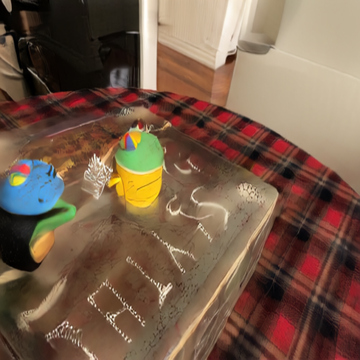}}\\
\noalign{\vskip 3pt}
\makebox[8pt][r]{\raisebox{-.5\height}{\rotatebox{90}{Rendered}}} &
    \raisebox{-.5\height}{\includegraphics[width=\mixwidth]{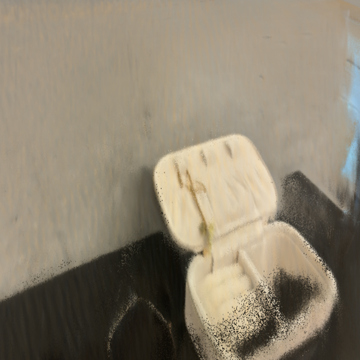}} & \makebox[8pt][r]{\raisebox{-.5\height}{\rotatebox{90}{w/o uncer}}} &
    \raisebox{-.5\height}{\includegraphics[width=\mixwidth]{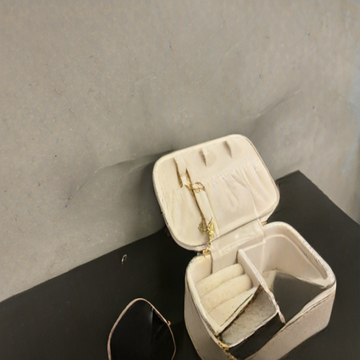}} &
    \raisebox{-.5\height}{\includegraphics[width=\mixwidth]{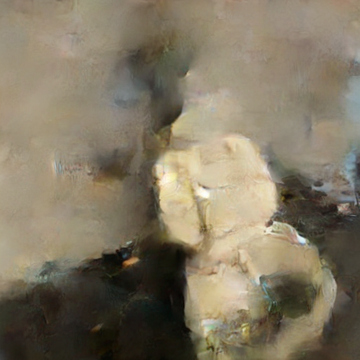}} &
    \raisebox{-.5\height}{\includegraphics[width=\mixwidth]{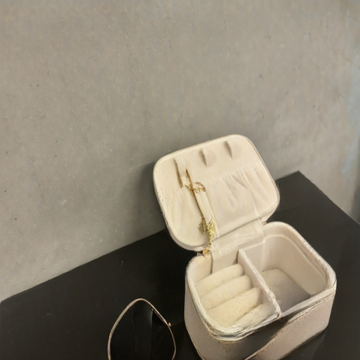}} &
    \raisebox{-.5\height}{\includegraphics[width=\mixwidth]{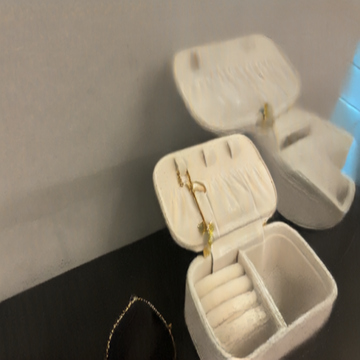}}\\
\noalign{\vskip 1pt}
\makebox[8pt][r]{\raisebox{-.5\height}{\rotatebox{90}{GT}}} &
    \raisebox{-.5\height}{\includegraphics[width=\mixwidth]{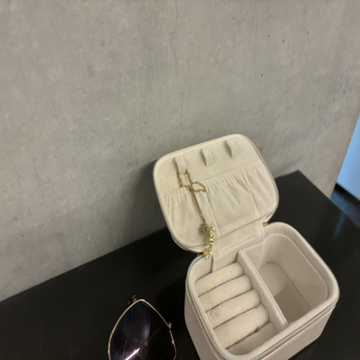}} & \makebox[8pt][r]{\raisebox{-.5\height}{\rotatebox{90}{w/ uncer}}} &
    \raisebox{-.5\height}{\includegraphics[width=\mixwidth]{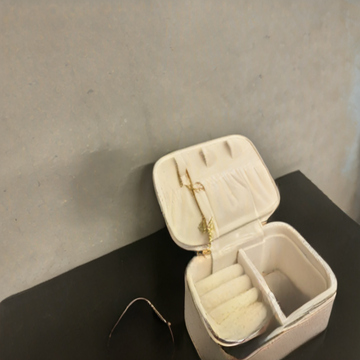}} &
    \raisebox{-.5\height}{\includegraphics[width=\mixwidth]{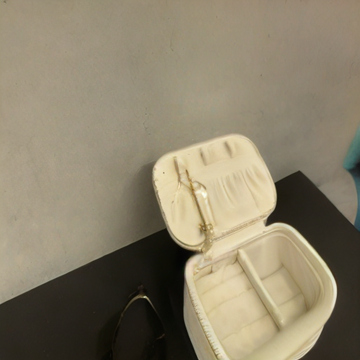}} &
    \raisebox{-.5\height}{\includegraphics[width=\mixwidth]{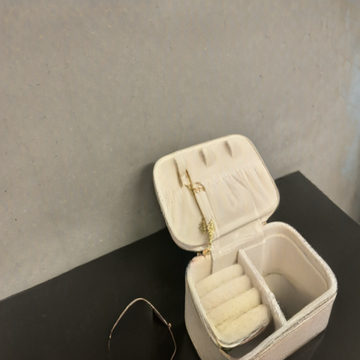}} &
    \raisebox{-.5\height}{\includegraphics[width=\mixwidth]{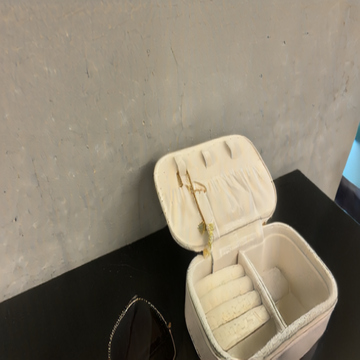}}\\
\end{tabular}\endgroup
\vspace{-4pt}
\caption{\textbf{Generalization of the Uncertainty Mixing Strategy.}}
\vspace{-10pt}
\label{fig:generality}
\end{figure}
\begin{figure}[t]
\centering
\begingroup
\fontsize{8}{9.5}\selectfont
\setlength{\unitlength}{\dimexpr(\linewidth-24pt)/1440\relax}
\newcommand{\awBoxA}{\put(67,24){\framebox(289,202){}}}
\newcommand{\awBoxB}{\put(200,58){\framebox(96,206){}}}
\begin{tabular}{@{}c@{\hspace{1.5pt}}c@{\hspace{3pt}}c@{\hspace{1.5pt}}c@{\hspace{1pt}}c@{\hspace{1pt}}c@{}}
 & & & Feat. sim. & Binary mask & \textbf{Unc. (ours)} \\[0pt]
\makebox[8pt][r]{\raisebox{-.5\height}{\rotatebox{90}{GT}}} &
    \raisebox{-.5\height}{\begin{picture}(360,360)
    \put(0,0){\includegraphics[width=360\unitlength]{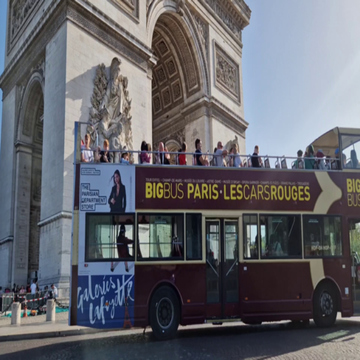}}\linethickness{0.9pt}\color{red}\awBoxA\end{picture}} & \makebox[8pt][r]{\raisebox{-.5\height}{\rotatebox{90}{Dis. repres}}} &
    \raisebox{-.5\height}{\begin{picture}(360,360)
    \put(0,0){\includegraphics[width=360\unitlength]{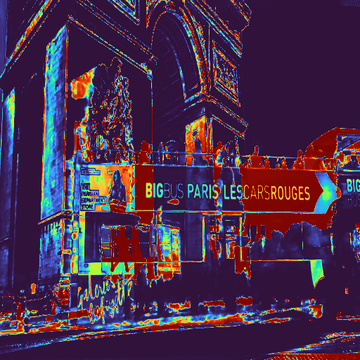}}\linethickness{0.9pt}\color{red}\awBoxA\end{picture}} &
    \raisebox{-.5\height}{\begin{picture}(360,360)
    \put(0,0){\includegraphics[width=360\unitlength]{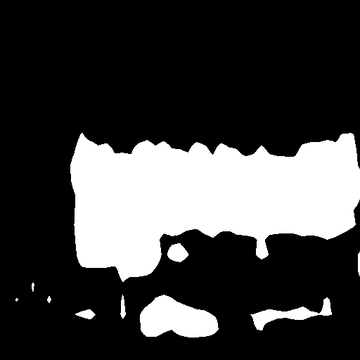}}\linethickness{0.9pt}\color{red}\awBoxA\end{picture}} &
    \raisebox{-.5\height}{\begin{picture}(360,360)
    \put(0,0){\includegraphics[width=360\unitlength]{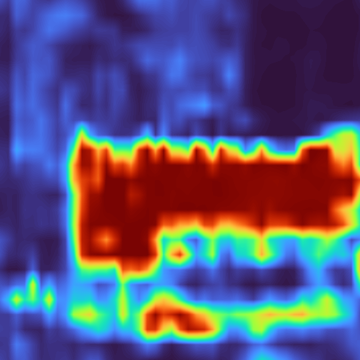}}\linethickness{0.9pt}\color{red}\awBoxA\end{picture}}\\
\noalign{\vskip 1pt}
\makebox[8pt][r]{\raisebox{-.5\height}{\rotatebox{90}{Rendered}}} &
    \raisebox{-.5\height}{\begin{picture}(360,360)
    \put(0,0){\includegraphics[width=360\unitlength]{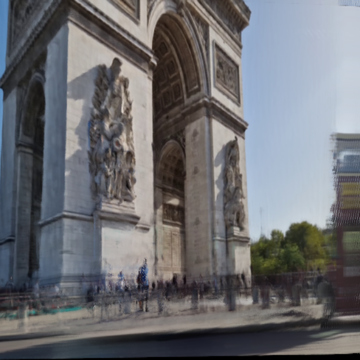}}\linethickness{0.9pt}\color{red}\awBoxA\end{picture}} & \makebox[8pt][r]{\raisebox{-.5\height}{\rotatebox{90}{Restored}}} &
    \raisebox{-.5\height}{\begin{picture}(360,360)
    \put(0,0){\includegraphics[width=360\unitlength]{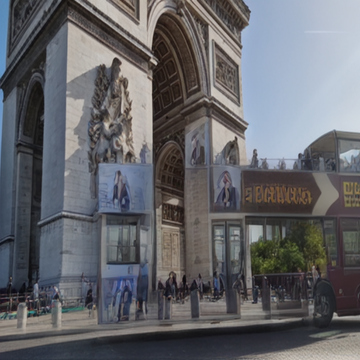}}\linethickness{0.9pt}\color{red}\awBoxA\end{picture}} &
    \raisebox{-.5\height}{\begin{picture}(360,360)
    \put(0,0){\includegraphics[width=360\unitlength]{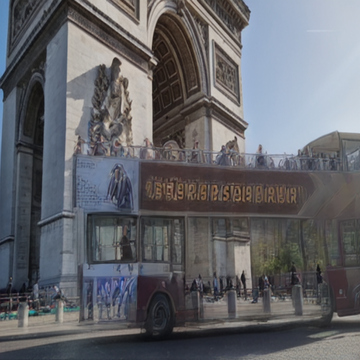}}\linethickness{0.9pt}\color{red}\awBoxA\end{picture}} &
    \raisebox{-.5\height}{\begin{picture}(360,360)
    \put(0,0){\includegraphics[width=360\unitlength]{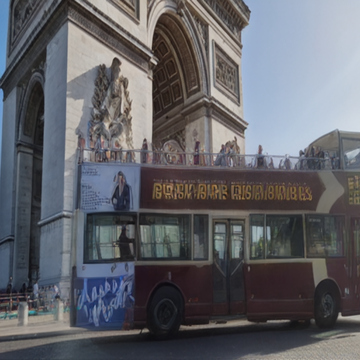}}\linethickness{0.9pt}\color{red}\awBoxA\end{picture}}\\
\noalign{\vskip 3pt}
\makebox[8pt][r]{\raisebox{-.5\height}{\rotatebox{90}{GT}}} &
    \raisebox{-.5\height}{\begin{picture}(360,360)
    \put(0,0){\includegraphics[width=360\unitlength]{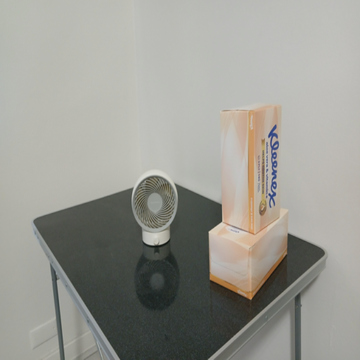}}\linethickness{0.9pt}\color{red}\awBoxB\end{picture}} & \makebox[8pt][r]{\raisebox{-.5\height}{\rotatebox{90}{Dis. repres}}} &
    \raisebox{-.5\height}{\begin{picture}(360,360)
    \put(0,0){\includegraphics[width=360\unitlength]{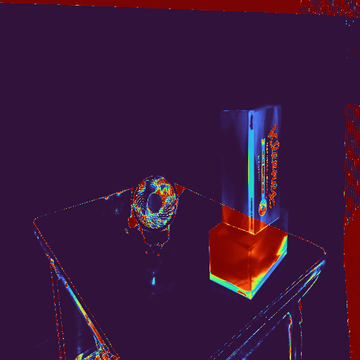}}\linethickness{0.9pt}\color{red}\awBoxB\end{picture}} &
    \raisebox{-.5\height}{\begin{picture}(360,360)
    \put(0,0){\includegraphics[width=360\unitlength]{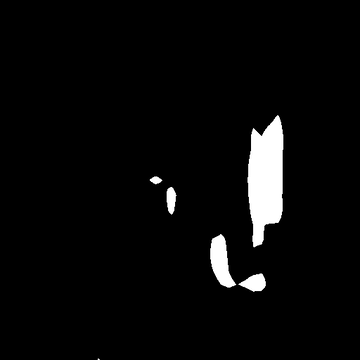}}\linethickness{0.9pt}\color{red}\awBoxB\end{picture}} &
    \raisebox{-.5\height}{\begin{picture}(360,360)
    \put(0,0){\includegraphics[width=360\unitlength]{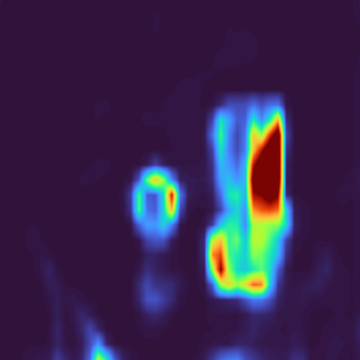}}\linethickness{0.9pt}\color{red}\awBoxB\end{picture}}\\
\noalign{\vskip 1pt}
\makebox[8pt][r]{\raisebox{-.5\height}{\rotatebox{90}{Rendered}}} &
    \raisebox{-.5\height}{\begin{picture}(360,360)
    \put(0,0){\includegraphics[width=360\unitlength]{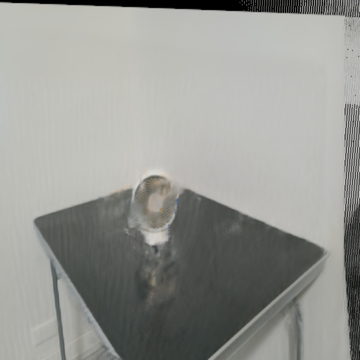}}\linethickness{0.9pt}\color{red}\awBoxB\end{picture}} & \makebox[8pt][r]{\raisebox{-.5\height}{\rotatebox{90}{Restored}}} &
    \raisebox{-.5\height}{\begin{picture}(360,360)
    \put(0,0){\includegraphics[width=360\unitlength]{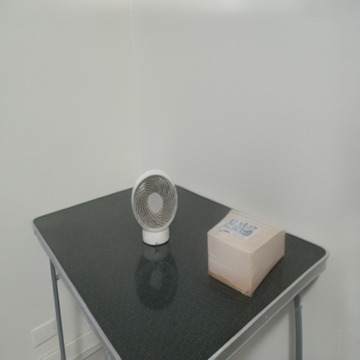}}\linethickness{0.9pt}\color{red}\awBoxB\end{picture}} &
    \raisebox{-.5\height}{\begin{picture}(360,360)
    \put(0,0){\includegraphics[width=360\unitlength]{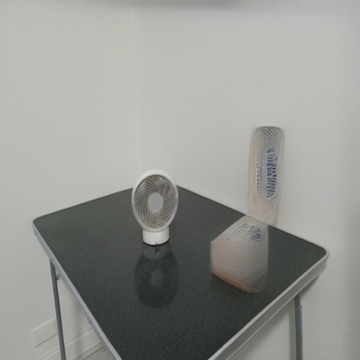}}\linethickness{0.9pt}\color{red}\awBoxB\end{picture}} &
    \raisebox{-.5\height}{\begin{picture}(360,360)
    \put(0,0){\includegraphics[width=360\unitlength]{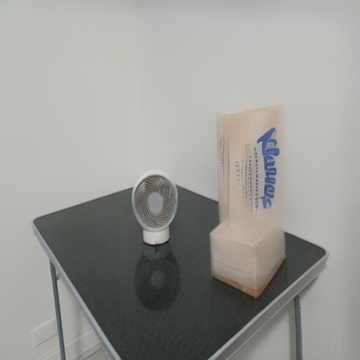}}\linethickness{0.9pt}\color{red}\awBoxB\end{picture}}\\
\end{tabular}
\endgroup
\vspace{-4pt}
\caption{\textbf{Qualitative comparison of distractor-aware representations.}}
\vspace{-6pt}
\label{fig:distractor_aware}
\end{figure}
\subsection{Analysis of Generality}
\label{Sec:11}
We further evaluate the generalizability of the Uncertainty Mixing Strategy.
As shown in Fig.~\ref{fig:generality} and Tab.~\ref{tab:quantitative_comparison}, integrating this strategy improves the overall restoration quality of Difix3D, GenFusion and ArtiFixer, with particularly notable gains for GenFusion and ArtiFixer.
This indicates that it effectively mitigates the disruption of the generative prior by distractor-corrupted supervision and encourages the model to learn conditional behaviors under varying degrees of uncertainty, thereby improving their adaptability to distractor-corrupted scenes.
In contrast, GeoQuery shows relatively limited gains, possibly because its geometry-aware constraints conflict with uncertainty-based modulation in the latent space, thereby limiting the model's ability to adapt to distractors.

\begin{table}[t]
    \centering
    \caption{\textbf{Quantitative comparison of distractor-aware representations.}}
    \label{tab:distractor_aware}
    \vspace{-4pt}
    \scalebox{1.00}{\begingroup
    \setlength{\tabcolsep}{4pt}
    \renewcommand{\arraystretch}{0.95}
    \setlength{\aboverulesep}{1.2pt}
    \setlength{\belowrulesep}{1.2pt}
    \begin{tabular}{@{}lcccc@{}}
        \toprule
        \textbf{Setting}
        & \textbf{PSNR}$\uparrow$
        & \textbf{SSIM}$\uparrow$
        & \textbf{LPIPS}$\downarrow$
        & \textbf{FID}$\downarrow$ \\
        \midrule

        Feature Similarity
        & 20.32 & 0.677 & 0.269 & 29.16 \\

        Binary Mask
        & \underline{21.10} & \underline{0.682} & \underline{0.264} & \underline{26.50} \\

        \textbf{Uncertainty (Ours)}
        & \textbf{21.60} & \textbf{0.694} & \textbf{0.246} & \textbf{24.77} \\

        \bottomrule
    \end{tabular}
    \endgroup
    }
\end{table}
\subsection{Comparison of Distractor-Aware Representations}
\label{Sec:10}
We compare continuous uncertainty with two alternative distractor-aware representations, with results shown in Fig.~\ref{fig:distractor_aware} and Tab.~\ref{tab:distractor_aware}.
RogSplat \cite{kong2025rogsplat} perceives distractors via feature similarity between rendered and ground-truth images, but it cannot effectively distinguish rendering errors from distractors and also responds to static structure edges, thus failing to establish a reliable conditional mapping.
The binary mask identifies distractor regions using a hard threshold, whose discrete nature breaks the continuity of the conditional mapping and hinders stable learning of continuous behaviors.
Conversely, MU-GeNeRF's uncertainty continuously characterizes distractor intensity across regions, thereby smoothly modulating perturbations.
Importantly, UG-Diff does not require a strict pixel-level correspondence between the uncertainty and distractors;
instead, it uses uncertainty as a continuous conditioning variable to control perturbation strength and model conditional mappings under varying degrees of distractor corruption.
Therefore, even when the uncertainty response to distractors exhibits local deviations, the model can still stably learn continuous behaviors ranging from static structure restoration to transient distractor fitting under distractor-corrupted supervision.

\begin{figure}[t]
\centering
\begin{minipage}{\linewidth}
\centering
\begingroup
\setlength{\tabcolsep}{1pt}
\renewcommand{\arraystretch}{1.0}
\fontsize{8}{9.5}\selectfont

\begin{tabular}{@{}c@{\hspace{2.5pt}}cccc@{}}
\raisebox{-.5\height}{\rotatebox{90}{Rendered}}
& \raisebox{-.5\height}{\includegraphics[width=.23\linewidth]{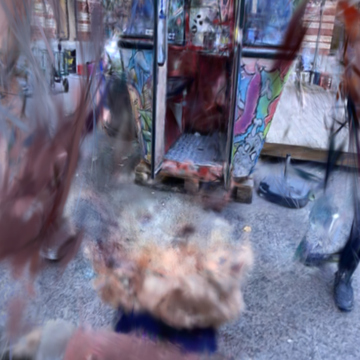}}
& \raisebox{-.5\height}{\includegraphics[width=.23\linewidth]{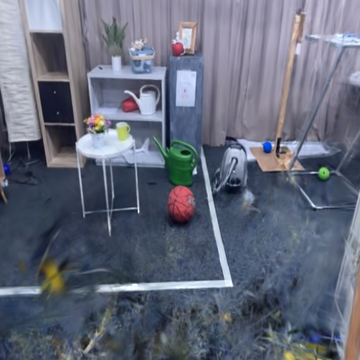}}
& \raisebox{-.5\height}{\includegraphics[width=.23\linewidth]{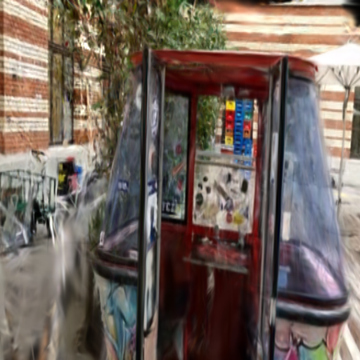}}
& \raisebox{-.5\height}{\includegraphics[width=.23\linewidth]{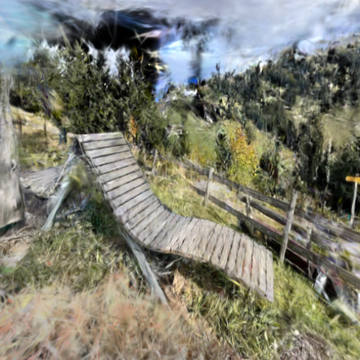}} \\
\noalign{\vskip 1.5pt}
\raisebox{-.5\height}{\rotatebox{90}{Restored}}
& \raisebox{-.5\height}{\includegraphics[width=.23\linewidth]{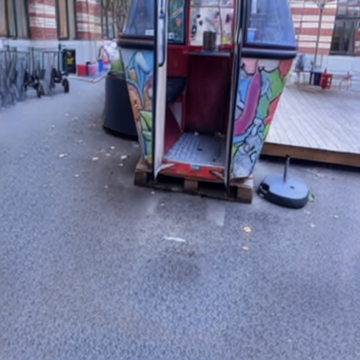}}
& \raisebox{-.5\height}{\includegraphics[width=.23\linewidth]{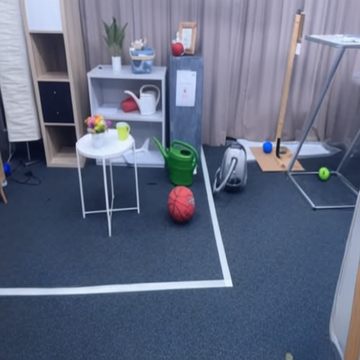}}
& \raisebox{-.5\height}{\includegraphics[width=.23\linewidth]{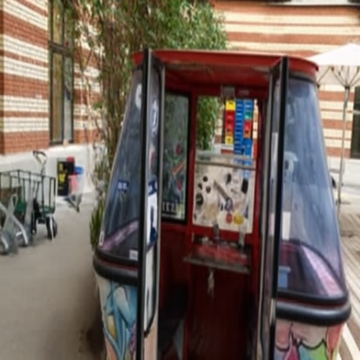}}
& \raisebox{-.5\height}{\includegraphics[width=.23\linewidth]{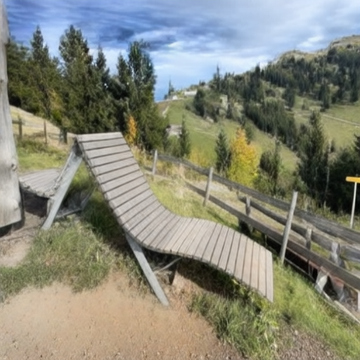}} \\
\noalign{\vskip 1.5pt}
\raisebox{-.5\height}{\rotatebox{90}{GT}}
& \raisebox{-.5\height}{\includegraphics[width=.23\linewidth]{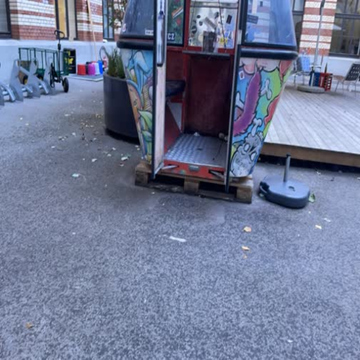}}
& \raisebox{-.5\height}{\includegraphics[width=.23\linewidth]{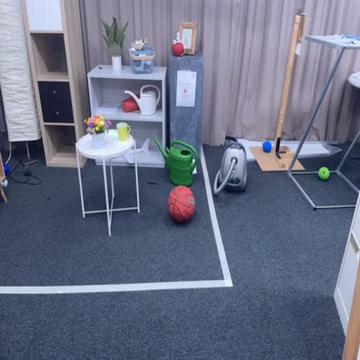}}
& \raisebox{-.5\height}{\includegraphics[width=.23\linewidth]{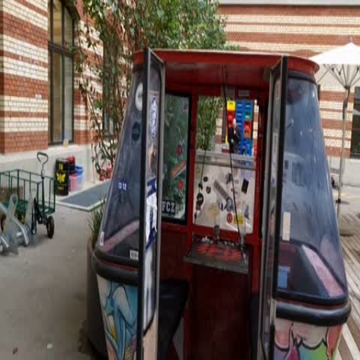}}
& \raisebox{-.5\height}{\includegraphics[width=.23\linewidth]{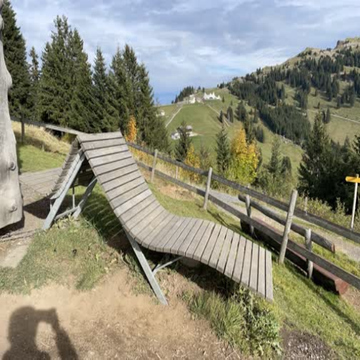}} \\
\end{tabular}
\endgroup
\end{minipage}
\vspace{-4pt}
\caption{\textbf{Qualitative results of UG-Diff applied to the 3DGS-based WildGaussians.}}
\vspace{-2pt}
\label{fig:wildgs_applicability}
\end{figure}
\subsection{Evaluation of Applicability}
To evaluate whether UG-Diff depends on a specific rendering backbone, we replace the NeRF-based MU-GeNeRF \cite{Mu2026GeNeRF} with the 3DGS-based WildGaussians \cite{kulhanek2024wildgaussians}, and use its rendered results and uncertainty to train UG-Diff.
The two backbones differ in scene representation and rendering pipeline, and thus exhibit different artifact patterns.
As shown in Fig.~\ref{fig:wildgs_applicability}, UG-Diff still effectively enhances rendering quality and mitigates structural defects caused by sparse views and distractor corruption, recovering clearer scene structures and textures.
This demonstrates that the training paradigm of UG-Diff is not tied to a specific neural rendering method and exhibits excellent applicability.

\section{Conclusion and Limitations}
\label{Sec:12}
This paper presents UG-Diff, an uncertainty-guided, weakly supervised diffusion restoration framework for distractor-corrupted scenes.
It uses continuous uncertainty as a conditioning signal to modulate the diffusion input, enabling the model to learn, directly from distractor-corrupted supervision, a continuum of behaviors ranging from static structure restoration to transient distractor fitting, and to reduce to static structure restoration when uncertainty is set to zero at inference.
Meanwhile, we aggregate complementary cues from multiple reference views to provide cross-view support for these behaviors.
Experiments demonstrate that UG-Diff effectively improves rendering restoration in complex scenes and exhibits strong applicability across various diffusion-based restoration models and neural rendering pipelines.
However, UG-Diff still has several limitations:
\textbf{1)} Under large-scale rendering collapse, limited structural information may cause over-reliance on generative priors, leading to restorations that deviate from the real scene.
\textbf{2)} The performance of UG-Diff depends on reference views; with large viewpoint discrepancies or insufficient co-visibility between rendered and reference views, the model may struggle to acquire sufficient cross-view cues.
In future work, we will explore stricter geometric consistency constraints or uncertainty calibration to further improve restoration quality.

\bibliographystyle{ACM-Reference-Format}
\bibliography{main}

@article{mildenhall2021nerf,
  title={Nerf: Representing scenes as neural radiance fields for view synthesis},
  author={Mildenhall, Ben and Srinivasan, Pratul P and Tancik, Matthew and Barron, Jonathan T and Ramamoorthi, Ravi and Ng, Ren},
  journal={Communications of the ACM},
  volume={65},
  number={1},
  pages={99--106},
  year={2021},
  publisher={ACM New York, NY, USA}
}

@article{kerbl20233d,
  title = {{3D Gaussian Splatting for Real-Time Radiance Field Rendering}},
  author = {Kerbl, Bernhard and Kopanas, Georgios and Leimk{\"u}hler, Thomas and Drettakis, George},
  journal = {ACM Transactions on Graphics},
  volume = {42},
  number = {4},
  pages = {1--14},
  year = {2023},
  doi = {10.1145/3592433}
}

@article{xiao2026neural,
  title={Neural radiance fields for the real world: A survey},
  author={Xiao, Wenhui and Chierchia, Remi and Santa Cruz, Rodrigo and Li, Xuesong and Ahmedt Aristizabal, David and Salvado, Olivier and Fookes, Clinton and Lebrat, Leo},
  journal={ACM Computing Surveys},
  volume={58},
  number={15},
  pages={1--36},
  year={2026},
  publisher={ACM New York, NY}
}

@article{he2026survey,
  title={{A Survey on 3D Gaussian Splatting Applications: Segmentation, Editing, and Generation}},
  author={He, Shuting and Ji, Peilin and Yang, Yitong and Wang, Changshuo and Ji, Jiayi and Wang, Yinglin and Ding, Henghui},
  journal={IEEE Transactions on Pattern Analysis and Machine Intelligence},
  pages={1--20},
  year={2026},
  publisher={IEEE},
  doi={10.1109/tpami.2026.3704980},
  note={Early Access}
}

@inproceedings{martin2021nerf,
  title={{NeRF in the Wild: Neural Radiance Fields for Unconstrained Photo Collections}},
  author={Martin-Brualla, Ricardo and Radwan, Noha and Sajjadi, Mehdi S. M. and Barron, Jonathan T. and Dosovitskiy, Alexey and Duckworth, Daniel},
  booktitle={Proceedings of the IEEE/CVF Conference on Computer Vision and Pattern Recognition (CVPR)},
  pages={7210--7219},
  year={2021},
  organization={IEEE}
}

@inproceedings{chen2022hallucinated,
  title={{Hallucinated Neural Radiance Fields in the Wild}},
  author={Chen, Xingyu and Zhang, Qi and Li, Xiaoyu and Chen, Yue and Feng, Ying and Wang, Xuan and Wang, Jue},
  booktitle={Proceedings of the IEEE/CVF Conference on Computer Vision and Pattern Recognition (CVPR)},
  pages={12943--12952},
  year={2022}
}

@inproceedings{yang2023cross,
  title={{Cross-Ray Neural Radiance Fields for Novel-View Synthesis from Unconstrained Image Collections}},
  author={Yang, Yifan and Zhang, Shuhai and Huang, Zixiong and Zhang, Yubing and Tan, Mingkui},
  booktitle={Proceedings of the IEEE/CVF International Conference on Computer Vision (ICCV)},
  pages={15901--15911},
  year={2023}
}

@inproceedings{kim2023up,
  title={{UP-NeRF: Unconstrained Pose Prior-Free Neural Radiance Field}},
  author={Kim, Injae and Choi, Minhyuk and Kim, Hyunwoo J},
  booktitle={Advances in Neural Information Processing Systems},
  volume={36},
  pages={68184--68196},
  year={2023},
  doi={10.52202/075280-2981}
}

@inproceedings{ren2024nerf,
  title={{NeRF On-the-go: Exploiting Uncertainty for Distractor-free NeRFs in the Wild}},
  author={Ren, Weining and Zhu, Zihan and Sun, Boyang and Chen, Jiaqi and Pollefeys, Marc and Peng, Songyou},
  booktitle={Proceedings of the IEEE/CVF Conference on Computer Vision and Pattern Recognition (CVPR)},
  pages={8931--8940},
  year={2024}
}

@inproceedings{sabour2023robustnerf,
  title={{RobustNeRF: Ignoring Distractors With Robust Losses}},
  author={Sabour, Sara and Vora, Suhani and Duckworth, Daniel and Krasin, Ivan and Fleet, David J. and Tagliasacchi, Andrea},
  booktitle={Proceedings of the IEEE/CVF Conference on Computer Vision and Pattern Recognition (CVPR)},
  pages={20626--20636},
  year={2023}
}

@inproceedings{lu2026df3dv,
  title={{DF3DV-1K: A Large-Scale Dataset and Benchmark for Distractor-Free Novel View Synthesis}},
  author={Lu, Cheng-You and Hung, Yi-Shan and Chi, Wei-Ling and Wang, Hao-Ping and Tsai, Charlie Li-Ting and Chang, Yu-Cheng and Liu, Yu-Lun and Do, Thomas and Lin, Chin-Teng},
  booktitle={European Conference on Computer Vision},
  pages={185--206},
  year={2026},
  publisher={Springer},
  doi={10.1007/978-3-032-37429-5_12}
}

@inproceedings{zhang2024gaussian,
  title={{Gaussian in the Wild: 3D Gaussian Splatting for Unconstrained Image Collections}},
  author={Zhang, Dongbin and Wang, Chuming and Wang, Weitao and Li, Peihao and Qin, Minghan and Wang, Haoqian},
  booktitle={European Conference on Computer Vision},
  pages={341--359},
  year={2024},
  organization={Springer},
  doi={10.1007/978-3-031-73116-7_20}
}

@inproceedings{xu2024wild,
  title={{Wild-GS: Real-Time Novel View Synthesis from Unconstrained Photo Collections}},
  author={Xu, Jiacong and Mei, Yiqun and Patel, Vishal M},
  booktitle={Advances in Neural Information Processing Systems},
  volume={37},
  pages={103334--103355},
  year={2024},
  doi={10.52202/079017-3283}
}

@inproceedings{dahmani2024swag,
  title={{SWAG: Splatting in the Wild Images with Appearance-Conditioned Gaussians}},
  author={Dahmani, Hiba and Bennehar, Moussab and Piasco, Nathan and Rold{\~a}o, Luis and Tsishkou, Dzmitry},
  booktitle={European Conference on Computer Vision},
  pages={325--340},
  year={2024},
  organization={Springer},
  doi={10.1007/978-3-031-73116-7_19}
}

@inproceedings{fu2025robustsplat,
  title={{RobustSplat: Decoupling Densification and Dynamics for Transient-Free 3DGS}},
  author={Fu, Chuanyu and Zhang, Yuqi and Yao, Kunbin and Chen, Guanying and Xiong, Yuan and Huang, Chuan and Cui, Shuguang and Cao, Xiaochun},
  booktitle={Proceedings of the IEEE/CVF International Conference on Computer Vision (ICCV)},
  pages={27126--27136},
  year={2025},
  organization={IEEE}
}

@inproceedings{lin2025hybridgs,
  title={{HybridGS: Decoupling Transients and Statics with 2D and 3D Gaussian Splatting}},
  author={Lin, Jingyu and Gu, Jiaqi and Fan, Lubin and Wu, Bojian and Lou, Yujing and Chen, Renjie and Liu, Ligang and Ye, Jieping},
  booktitle={Proceedings of the IEEE/CVF Conference on Computer Vision and Pattern Recognition (CVPR)},
  pages={788--797},
  year={2025},
  organization={IEEE}
}

@inproceedings{wang2025degauss,
  title={{DeGauss: Dynamic-Static Decomposition with Gaussian Splatting for Distractor-free 3D Reconstruction}},
  author={Wang, Rui and Lohmeyer, Quentin and Meboldt, Mirko and Tang, Siyu},
  booktitle={Proceedings of the IEEE/CVF International Conference on Computer Vision (ICCV)},
  pages={6294--6303},
  year={2025},
  organization={IEEE}
}

@inproceedings{tang2025dronesplat,
  title={{DroneSplat: 3D Gaussian Splatting for Robust 3D Reconstruction from In-the-Wild Drone Imagery}},
  author={Tang, Jiadong and Gao, Yu and Yang, Dianyi and Yan, Liqi and Yue, Yufeng and Yang, Yi},
  booktitle={Proceedings of the IEEE/CVF Conference on Computer Vision and Pattern Recognition (CVPR)},
  pages={833--843},
  year={2025},
  organization={IEEE}
}

@article{sabour2025spotlesssplats,
  title={{SpotLessSplats: Ignoring Distractors in 3D Gaussian Splatting}},
  author={Sabour, Sara and Goli, Lily and Kopanas, George and Matthews, Mark and Lagun, Dmitry and Guibas, Leonidas and Jacobson, Alec and Fleet, David and Tagliasacchi, Andrea},
  journal={ACM Transactions on Graphics},
  volume={44},
  number={2},
  pages={1--11},
  year={2025},
  publisher={ACM New York, NY},
  doi={10.1145/3727143}
}

@inproceedings{kulhanek2024wildgaussians,
  title={{WildGaussians: 3D Gaussian Splatting In the Wild}},
  author={Kulhanek, Jonas and Peng, Songyou and Kukelova, Zuzana and Pollefeys, Marc and Sattler, Torsten},
  booktitle={Advances in Neural Information Processing Systems},
  volume={37},
  pages={21271--21288},
  year={2024},
  doi={10.52202/079017-0670}
}

@inproceedings{li2026robust,
  title={{Robust Neural Rendering in the Wild with Asymmetric Dual 3D Gaussian Splatting}},
  author={Li, Chengqi and Shi, Zhihao and Lu, Yangdi and He, Wenbo and Xu, Xiangyu},
  booktitle={Advances in Neural Information Processing Systems},
  volume={38},
  pages={50166--50191},
  year={2025},
  doi={10.52202/085713-1672}
}

@inproceedings{li2025wild3a,
  title={{Wild3A: Novel View Synthesis from Any Dynamic Images in Seconds}},
  author={Li, Mingrui and Zhai, Shuhao and Zhao, Zibing and Sun, Luyue and Wang, Xinxiao and Li, Dong and Liu, Shuhong and Wang, Hongyu},
  booktitle={Proceedings of the 33rd ACM International Conference on Multimedia},
  pages={7472--7480},
  year={2025},
  doi={10.1145/3746027.3754899}
}

@inproceedings{Mu2026GeNeRF,
  title={{MU-GeNeRF: Multi-view Uncertainty-guided Generalizable Neural Radiance Fields for Distractor-aware Scene}},
  author={Mu, Wenjie and Li, Zhan and Su, Chuanzhou and Shen, Xuanyi and Liu, Ziniu and Lu, Fan and Mo, Yujian and Zhao, Junqiao and Feng, Tiantian and Ye, Chen and Chen, Guang},
  booktitle={Proceedings of the IEEE/CVF Conference on Computer Vision and Pattern Recognition (CVPR)},
  pages={38049--38059},
  year={2026},
  month={June}
}

@inproceedings{bao2026distractorfree,
  title={{Distractor-free Generalizable 3D Gaussian Splatting}},
  author={Yanqi Bao and Jing Liao and Jing Huo and Yang Gao},
  booktitle={International Conference on Learning Representations},
  volume={2026},
  pages={33344--33365},
  year={2026}
}

@inproceedings{gupta2026genwildsplat,
  title={{Generalizable Sparse-View 3D Reconstruction from Unconstrained Images}},
  author={Gupta, Vinayak and Lin, Chih-Hao and Wang, Shenlong and Bhattad, Anand and Huang, Jia-Bin},
  booktitle={Proceedings of the IEEE/CVF Conference on Computer Vision and Pattern Recognition (CVPR)},
  pages={33217--33226},
  year={2026},
  month={June}
}

@inproceedings{shaw2026wildanysplat,
  title={WildAnySplat: Feed-Forward 3D Gaussian Splatting in the Wild},
  author={Shaw, Richard and Moreau, Arthur and Papaioannou, Athanasios and Tanay, Thomas and Zhensong, Zhang and P{\'e}rez Pellitero, Eduardo},
  booktitle={Proceedings of the SIGGRAPH Asia 2026 Conference Papers},
  pages={1--11},
  year={2026}
}

@inproceedings{kong2025rogsplat,
  title={{RogSplat: Robust Gaussian Splatting via Generative Priors}},
  author={Kong, Hanyang and Yang, Xingyi and Wang, Xinchao},
  booktitle={Proceedings of the IEEE/CVF International Conference on Computer Vision (ICCV)},
  pages={25735--25745},
  year={2025},
  organization={IEEE}
}

@article{feng2026breaking,
  title={{Breaking the Vicious Cycle: Coherent 3D Gaussian Splatting From Sparse and Motion-Blurred Views}},
  author={Feng, Chaoran and Xu, Zhankuo and Li, Yingtao and Zhao, Jianbin and Yang, Jiashu and Yu, Wangbo and Yuan, Li and Tian, Yonghong},
  journal={IEEE Transactions on Circuits and Systems for Video Technology},
  volume={36},
  number={9},
  pages={13723--13737},
  year={2026},
  publisher={IEEE},
  doi={10.1109/tcsvt.2026.3700148}
}

@inproceedings{vuong2026fixanything,
  title={FixAnything: 3D-consistent rendering refinement via video generative priors},
  author={Vuong, Khiem and Ramanan, Deva and Narasimhan, Srinivasa},
  booktitle={European Conference on Computer Vision},
  pages={61--78},
  year={2026},
  organization={Springer}
}

@inproceedings{li2026syncfix,
  title={Syncfix: Fixing 3d reconstructions via multi-view synchronization},
  author={Li, Deming and Yadav, Abhay and Peng, Cheng and Chellappa, Rama and Bhattad, Anand},
  booktitle={European Conference on Computer Vision},
  pages={1--19},
  year={2026},
  organization={Springer}
}

@inproceedings{zhu2026gaussfusion,
  title={Gaussfusion: Improving 3d reconstruction in the wild with a geometry-informed video generator},
  author={Zhu, Liyuan and Narayana, Manjunath and Stary, Michal and Hutchcroft, Will and Wetzstein, Gordon and Armeni, Iro},
  booktitle={Proceedings of the IEEE/CVF Conference on Computer Vision and Pattern Recognition},
  pages={15432--15442},
  year={2026}
}

@inproceedings{wu2025difix3d+,
  title={{DIFIX3D+: Improving 3D Reconstructions with Single-Step Diffusion Models}},
  author={Wu, Jay Zhangjie and Zhang, Yuxuan and Turki, Haithem and Ren, Xuanchi and Gao, Jun and Shou, Mike Zheng and Fidler, Sanja and Gojcic, Zan and Ling, Huan},
  booktitle={Proceedings of the IEEE/CVF Conference on Computer Vision and Pattern Recognition (CVPR)},
  pages={26024--26035},
  year={2025},
  organization={IEEE}
}

@inproceedings{wu2025genfusion,
  title={{GenFusion: Closing the Loop between Reconstruction and Generation via Videos}},
  author={Wu, Sibo and Xu, Congrong and Huang, Binbin and Geiger, Andreas and Chen, Anpei},
  booktitle={Proceedings of the IEEE/CVF Conference on Computer Vision and Pattern Recognition (CVPR)},
  pages={6078--6088},
  year={2025},
  organization={IEEE}
}

@article{dong2026one,
  title={{One-Shot Refiner: Boosting Feed-forward Novel View Synthesis via One-Step Diffusion}},
  author={Dong, Yitong and Zhang, Qi and Jiang, Minchao and Wu, Zhiqiang and Fan, Qingnan and Feng, Ying and Zhang, Huaqi and Bao, Hujun and Zhang, Guofeng},
  journal={Proceedings of the AAAI Conference on Artificial Intelligence},
  volume={40},
  number={5},
  pages={3659--3667},
  year={2026},
  doi={10.1609/aaai.v40i5.37365}
}

@inproceedings{cao2026geoquery,
  title={{GeoQuery: Geometry-Query Diffusion for Sparse-View Reconstruction}},
  author={Cao, Xiao and Li, Yuze and Zhang, Youmin and Song, Jiayu and Yan, Cheng and Li, Wen and Duan, Lixin},
  booktitle={Proceedings of the Special Interest Group on Computer Graphics and Interactive Techniques Conference Conference Papers},
  pages={1--11},
  year={2026},
  doi={10.1145/3799902.3811222}
}

@article{chen2026anyrecon,
  title={{AnyRecon: Arbitrary-View 3D Reconstruction with Video Diffusion Model}},
  author={Chen, Yutian and Guo, Shi and Jin, Renbiao and Yang, Tianshuo and Cai, Xin and Luo, Yawen and Yang, Mingxin and Yu, Mulin and Xu, Linning and Xue, Tianfan},
  journal={arXiv preprint arXiv:2604.19747},
  year={2026},
  url={https://arxiv.org/abs/2604.19747}
}

@article{yu2024viewcrafter,
  title={{ViewCrafter: Taming Video Diffusion Models for High-fidelity Novel View Synthesis}},
  author={Yu, Wangbo and Xing, Jinbo and Yuan, Li and Hu, Wenbo and Li, Xiaoyu and Huang, Zhipeng and Gao, Xiangjun and Wong, Tien-Tsin and Shan, Ying and Tian, Yonghong},
  journal={IEEE Transactions on Pattern Analysis and Machine Intelligence},
  pages={1--18},
  year={2025},
  doi={10.1109/tpami.2025.3613256},
  note={Early Access}
}

@article{ji2026lidarpainter,
  title={{LidarPainter: One-Step Away from Any Lidar View to Novel Guidance}},
  author={Ji, Yuzhou and Ma, Ke and Cai, Hong and Zhang, Anchun and Ma, Lizhuang and Tan, Xin},
  journal={Proceedings of the AAAI Conference on Artificial Intelligence},
  volume={40},
  number={7},
  pages={5332--5340},
  year={2026},
  doi={10.1609/aaai.v40i7.37449}
}

@inproceedings{gu2023nerfdiff,
  title={{{N}erf{D}iff: Single-image View Synthesis with {N}e{RF}-guided Distillation from 3{D}-aware Diffusion}},
  author={Gu, Jiatao and Trevithick, Alex and Lin, Kai-En and Susskind, Joshua M. and Theobalt, Christian and Liu, Lingjie and Ramamoorthi, Ravi},
  booktitle={Proceedings of the 40th International Conference on Machine Learning},
  series={Proceedings of Machine Learning Research},
  volume={202},
  pages={11808--11826},
  year={2023},
  organization={PMLR}
}

@inproceedings{yang2024dreamcomposer,
  title={{DreamComposer: Controllable 3D Object Generation via Multi-View Conditions}},
  author={Yang, Yunhan and Huang, Yukun and Wu, Xiaoyang and Guo, Yuan-Chen and Zhang, Song-Hai and Zhao, Hengshuang and He, Tong and Liu, Xihui},
  booktitle={Proceedings of the IEEE/CVF Conference on Computer Vision and Pattern Recognition (CVPR)},
  pages={8111--8120},
  year={2024},
  organization={IEEE}
}

@inproceedings{lin2025diffsplat,
  title={{DiffSplat: Repurposing Image Diffusion Models for Scalable Gaussian Splat Generation}},
  author={Lin, Chenguo and Pan, Panwang and Yang, Bangbang and Li, Zeming and Mu, Yadong},
  booktitle={International Conference on Learning Representations},
  volume={2025},
  pages={40745--40767},
  year={2025}
}

@inproceedings{liu2024syncdreamer,
  title={{SyncDreamer: Generating Multiview-consistent Images from a Single-view Image}},
  author={Liu, Yuan and Lin, Cheng and Zeng, Zijiao and Long, Xiaoxiao and Liu, Lingjie and Komura, Taku and Wang, Wenping},
  booktitle={International Conference on Learning Representations},
  volume={2024},
  pages={27676--27697},
  year={2024}
}

@inproceedings{zhang2025spatialcrafter,
  title={{SpatialCrafter: Unleashing the Imagination of Video Diffusion Models for Scene Reconstruction from Limited Observations}},
  author={Zhang, Songchun and Xu, Huiyao and Guo, Sitong and Xie, Zhongwei and Bao, Hujun and Xu, Weiwei and Zou, Changqing},
  booktitle={Proceedings of the IEEE/CVF International Conference on Computer Vision (ICCV)},
  pages={27794--27805},
  year={2025},
  organization={IEEE}
}

@article{liu2026reconx,
  title={{ReconX: Reconstruct Any Scene From Sparse Views With Video Diffusion Model}},
  author={Liu, Fangfu and Sun, Wenqiang and Wang, Hanyang and Wang, Yikai and Sun, Haowen and Ye, Junliang and Zhang, Jun and Duan, Yueqi},
  journal={IEEE Transactions on Image Processing},
  volume={35},
  pages={2305--2319},
  year={2026},
  publisher={IEEE},
  doi={10.1109/tip.2026.3666733}
}

@inproceedings{sauer2024adversarial,
  title={{Adversarial Diffusion Distillation}},
  author={Sauer, Axel and Lorenz, Dominik and Blattmann, Andreas and Rombach, Robin},
  booktitle={European Conference on Computer Vision},
  pages={87--103},
  year={2024},
  organization={Springer},
  doi={10.1007/978-3-031-73016-0_6}
}

@inproceedings{zhou2026freefix,
  title={FreeFix: Boosting 3D Gaussian Splatting via Fine-Tuning-Free Diffusion Models},
  author={Zhou, Hongyu and Shao, Zisen and Miao, Sheng and Wang, Pan and Bai, Dongfeng and Liu, Bingbing and Liao, Yiyi},
  booktitle={2026 International Conference on 3D Vision (3DV)},
  pages={1--16},
  year={2026},
  organization={IEEE}
}

@inproceedings{wang2026faithfusion,
  title={Faithfusion: Harmonizing reconstruction and generation via pixel-wise information gain},
  author={Wang, YuAn and Li, Xiaofan and Huang, Chi and Zhang, Wenhao and Li, Hao and Wang, Bosheng and Sun, Xun and Wang, Jun},
  booktitle={Proceedings of the IEEE/CVF Conference on Computer Vision and Pattern Recognition},
  pages={1198--1209},
  year={2026}
}

@inproceedings{liu2026had,
  title={HAD: Hallucination-Aware Diffusion Priors for 3D Reconstruction},
  author={Liu, Xi and Sun, Weiwei and Ren, Zhou and Broaddus, Chris and Huang, Siyu and Guigues, Laurent},
  booktitle={Proceedings of the IEEE/CVF Conference on Computer Vision and Pattern Recognition},
  pages={29781--29791},
  year={2026}
}

@inproceedings{de2026artifixer,
  title={{ArtiFixer: Enhancing and Extending 3D Reconstruction with Auto-Regressive Diffusion Models}},
  author={De Lutio, Riccardo and Fischer, Tobias and Chang, Yen-Yu and Zhang, Yuxuan and Wu, Zhangjie and Ren, Xuanchi and Shen, Tianchang and T{\'o}thov{\'a}, Katar{\'\i}na and Gojcic, Zan and Turki, Haithem},
  booktitle={Proceedings of the Special Interest Group on Computer Graphics and Interactive Techniques Conference Conference Papers},
  pages={1--12},
  year={2026},
  doi={10.1145/3799902.3811060}
}

@inproceedings{yin2025gsfixer,
  title={{GSFixer: Improving 3D Gaussian Splatting with Reference-Guided Video Diffusion Priors}},
  author={Yin, Xingyilang and Zhang, Qi and Chang, Jiahao and Feng, Ying and Fan, Qingnan and Yang, Xi and Pun, Chi-Man and Zhang, Huaqi and Cun, Xiaodong},
  booktitle={Proceedings of the 43rd International Conference on Machine Learning},
  year={2026},
  url={https://icml.cc/virtual/2026/poster/63372}
}

@article{depthanything3,
  title={{Depth Anything 3: Recovering the Visual Space from Any Views}},
  author={Lin, Haotong and Chen, Sili and Liew, Junhao and Chen, Donny Y. and Li, Zhenyu and Shi, Guang and Feng, Jiashi and Kang, Bingyi},
  journal={CoRR},
  volume={abs/2511.10647},
  numpages={32},
  year={2025},
  doi={10.48550/arXiv.2511.10647}
}

\clearpage
\appendix
\section{Appendix}
\subsection{Additional Experimental Details}
\label{appendix:1}
We train on DF3DV~\cite{lu2026df3dv} and On-the-go~\cite{ren2024nerf}.
For in-domain evaluation, we test on DF3DV-41 and four indoor and outdoor scenes from On-the-go, namely Corner, Train, Patio, and Patio-High, with the remaining On-the-go scenes used for training. For cross-domain evaluation, we test on the Android, Crab1, Crab2, and Statue scenes from RobustNeRF~\cite{sabour2023robustnerf}.

We adopt MU-GeNeRF~\cite{Mu2026GeNeRF} as our rendering backbone and follow its official training and evaluation protocol, including pre-extracted DINOv2 features, clutter/clean data splits, view selection, and hyperparameter settings.
Specifically, candidate source views are ranked according to their camera pose differences $[R\mid T]$ relative to each target view.
During training, both the source views used for rendering and the target views used for supervision are drawn from the distractor-corrupted (clutter) split.
At test time, each target view is rendered from clean source views, and evaluation metrics are reported on the corresponding target views.
During both training and testing, UG-Diff directly reuses two of these source views ($R=2$) as references for restoration.
Thus, the default use of clean reference views at inference follows the existing evaluation protocol and requires no additional clean observations.

For each target view, MU-GeNeRF produces a rendered image $\check{I}$ and an uncertainty map $\hat{\beta}$.
Since $\hat{\beta}$ is not bounded within $[0,1]$, we apply quantile-based normalization prior to Uncertainty Mixing:
\begin{equation}
\beta = \text{clip}\left( \frac{\hat{\beta} - q_{0.01}}{q_{0.99} - q_{0.01}}, 0, 1 \right)
\end{equation}
where $q_{0.01}$ and $q_{0.99}$ denote the $1\%$ and $99\%$ quantiles of the original uncertainty, respectively.
This operation mitigates the impact of extreme outliers and stably maps $\beta$ into $[0,1]$ for subsequent uncertainty-conditioned modulation.

We select Difix3D+~\cite{wu2025difix3d+}, GenFusion~\cite{wu2025genfusion}, GeoQuery~\cite{cao2026geoquery}, and ArtiFixer~\cite{de2026artifixer} as representative diffusion-based baselines for post-rendering restoration.
Following the same evaluation protocol as UG-Diff, we evaluate each baseline both with its pretrained weights and after training on the same distractor-corrupted datasets. We additionally use depth maps estimated by Depth Anything 3~\cite{depthanything3} to establish geometric correspondences in GeoQuery and provide pseudo-ground-truth depth supervision for GenFusion.
RogSplat~\cite{kong2025rogsplat} also employs diffusion models to restore renderings of distractor-corrupted scenes.
However, we exclude it from quantitative comparisons because its code is not publicly available and the published training details are insufficient for full reproduction.

\subsection{Uncertainty Modulation Strategies}
\label{Appix:2}
This section describes the implementation details of the uncertainty modulation strategies introduced in Sec.~\ref{Sec:9}.
For ControlNet, we employ the uncertainty map as an additional condition and inject conditional residuals via the ControlNet branch to guide the diffusion model for restoration;
for Concat, we expand the RGB data into RGB-U data along the channel dimension to independently maintain uncertainty information;
for Cross Attention, we first tokenize the uncertainty map and concatenate it with the text prompt, subsequently performing cross-attention with the latent feature $\check{z}$ to inject the uncertainty condition.

\begin{figure}[t]
\centering
\begin{minipage}{0.46\textwidth}
\centering
\begingroup

\setlength{\tabcolsep}{0pt}
\renewcommand{\arraystretch}{1.0}

\setlength{\unitlength}{0.245\linewidth}
\divide\unitlength by 100

\definecolor{gramred}{RGB}{230,27,27}

\newcommand{\gramBoxA}{\put(4,15){\color{gramred}\rlap{\rule{37\unitlength}{0.9pt}}\rlap{\rule{0.9pt}{85\unitlength}}\rlap{\raisebox{\dimexpr85\unitlength-0.9pt\relax}{\rule{37\unitlength}{0.9pt}}}\rlap{\hspace{\dimexpr37\unitlength-0.9pt\relax}\rule{0.9pt}{85\unitlength}}}}
\newcommand{\gramBoxB}{\put(0,0){\color{gramred}\rlap{\rule{38\unitlength}{0.9pt}}\rlap{\rule{0.9pt}{75\unitlength}}\rlap{\raisebox{\dimexpr75\unitlength-0.9pt\relax}{\rule{38\unitlength}{0.9pt}}}\rlap{\hspace{\dimexpr38\unitlength-0.9pt\relax}\rule{0.9pt}{75\unitlength}}}}
\newcommand{\gramBoxC}{\put(0,36){\color{gramred}\rlap{\rule{35\unitlength}{0.9pt}}\rlap{\rule{0.9pt}{56\unitlength}}\rlap{\raisebox{\dimexpr56\unitlength-0.9pt\relax}{\rule{35\unitlength}{0.9pt}}}\rlap{\hspace{\dimexpr35\unitlength-0.9pt\relax}\rule{0.9pt}{56\unitlength}}}}
\newcommand{\gramBoxD}{\put(0,55){\color{gramred}\rlap{\rule{46\unitlength}{0.9pt}}\rlap{\rule{0.9pt}{34\unitlength}}\rlap{\raisebox{\dimexpr34\unitlength-0.9pt\relax}{\rule{46\unitlength}{0.9pt}}}\rlap{\hspace{\dimexpr46\unitlength-0.9pt\relax}\rule{0.9pt}{34\unitlength}}}}

\begin{tabular}{@{}c@{\hspace{0.006\linewidth}}c@{\hspace{0.006\linewidth}}c@{\hspace{0.006\linewidth}}c@{}}

\makebox[100\unitlength][c]{\fontsize{7.5}{9}\selectfont Rendered} &
\makebox[100\unitlength][c]{\fontsize{7.5}{9}\selectfont w/ Gram loss} &
\makebox[100\unitlength][c]{\fontsize{7.5}{9}\selectfont w/o Gram loss} &
\makebox[100\unitlength][c]{\fontsize{7.5}{9}\selectfont GT} \\[-1pt]

\begin{picture}(100,100)\put(0,0){\includegraphics[width=100\unitlength]{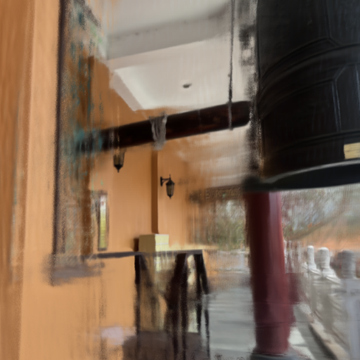}}\gramBoxA\end{picture} &
\begin{picture}(100,100)\put(0,0){\includegraphics[width=100\unitlength]{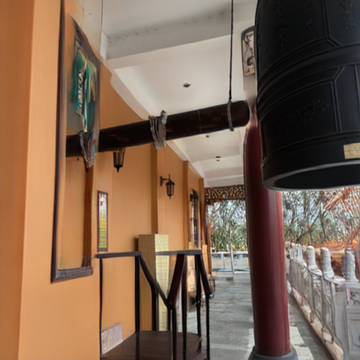}}\gramBoxA\end{picture} &
\begin{picture}(100,100)\put(0,0){\includegraphics[width=100\unitlength]{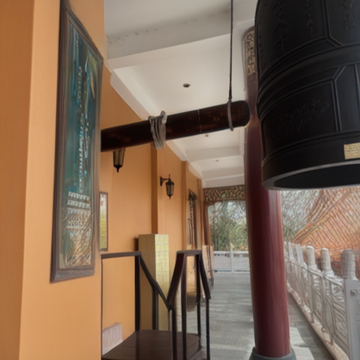}}\gramBoxA\end{picture} &
\begin{picture}(100,100)\put(0,0){\includegraphics[width=100\unitlength]{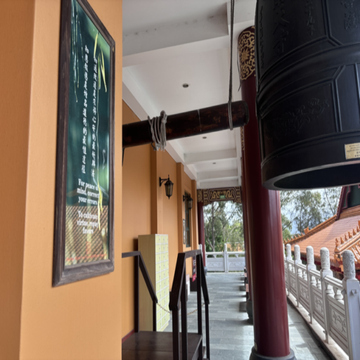}}\gramBoxA\end{picture} \\[-1.5pt]

\begin{picture}(100,100)\put(0,0){\includegraphics[width=100\unitlength]{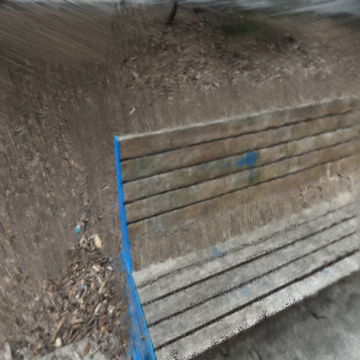}}\gramBoxB\end{picture} &
\begin{picture}(100,100)\put(0,0){\includegraphics[width=100\unitlength]{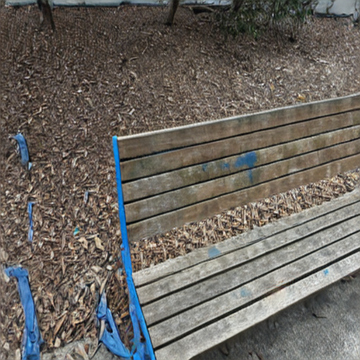}}\gramBoxB\end{picture} &
\begin{picture}(100,100)\put(0,0){\includegraphics[width=100\unitlength]{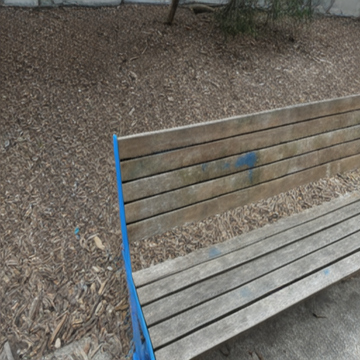}}\gramBoxB\end{picture} &
\begin{picture}(100,100)\put(0,0){\includegraphics[width=100\unitlength]{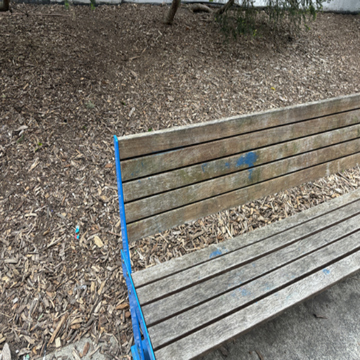}}\gramBoxB\end{picture} \\[-1.5pt]

\begin{picture}(100,100)\put(0,0){\includegraphics[width=100\unitlength]{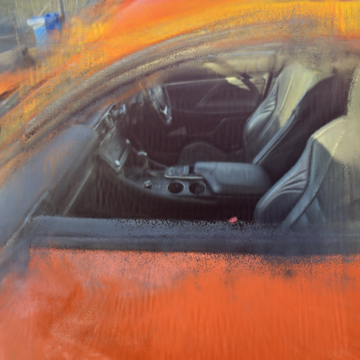}}\gramBoxC\end{picture} &
\begin{picture}(100,100)\put(0,0){\includegraphics[width=100\unitlength]{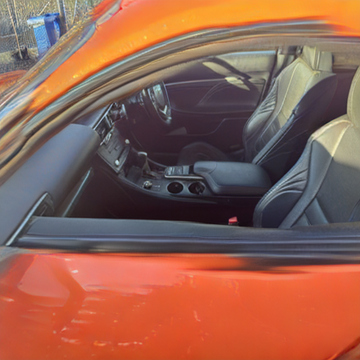}}\gramBoxC\end{picture} &
\begin{picture}(100,100)\put(0,0){\includegraphics[width=100\unitlength]{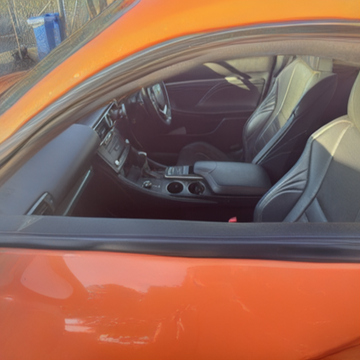}}\gramBoxC\end{picture} &
\begin{picture}(100,100)\put(0,0){\includegraphics[width=100\unitlength]{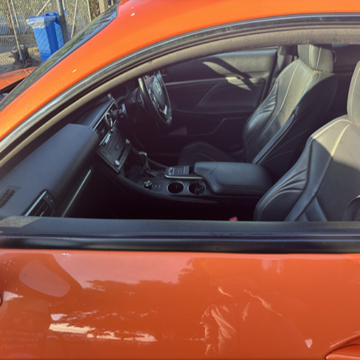}}\gramBoxC\end{picture} \\[-1.5pt]

\begin{picture}(100,100)\put(0,0){\includegraphics[width=100\unitlength]{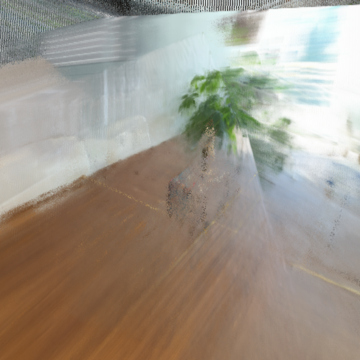}}\gramBoxD\end{picture} &
\begin{picture}(100,100)\put(0,0){\includegraphics[width=100\unitlength]{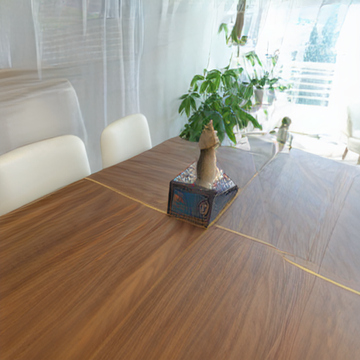}}\gramBoxD\end{picture} &
\begin{picture}(100,100)\put(0,0){\includegraphics[width=100\unitlength]{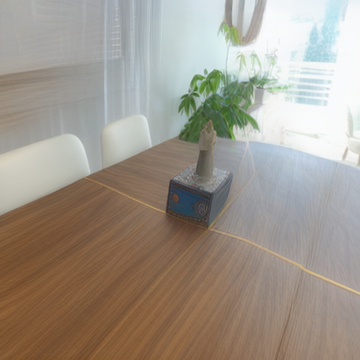}}\gramBoxD\end{picture} &
\begin{picture}(100,100)\put(0,0){\includegraphics[width=100\unitlength]{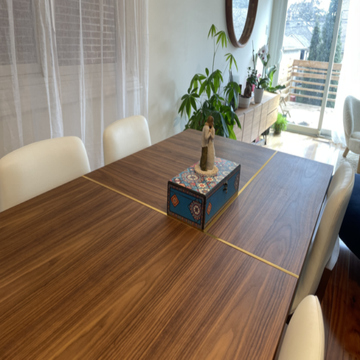}}\gramBoxD\end{picture} \\

\end{tabular}
\endgroup
\vspace{-8pt}
\caption{\textbf{Effect of Gram loss under distractor-corrupted supervision.}}
\label{fig:gram_loss}
\end{minipage}
\vspace{-4pt}
\end{figure}
\subsection{Analysis of Gram Loss}
The Gram loss matches global feature statistics by constraining the Gram matrix differences between generated and ground-truth images, and is commonly used to enhance texture details and perceptual quality \cite{wu2025difix3d+,cao2026geoquery}. However, this loss inherently lacks explicit spatial structural constraints. Under distractor-corrupted supervision, the model may also fit the statistical characteristics of distractors, making it prone to generating content structurally inconsistent with the real scene, thereby impairing stable structural restoration, as shown in Fig.~\ref{fig:gram_loss}.

\begin{figure*}[!tp]
\centering
\begin{minipage}{0.90\textwidth}
\centering
\setlength{\tabcolsep}{1.2pt}
\fontsize{9}{10.5}\selectfont
\begin{tabular}{@{}cccccc@{}}
Rendered & Clutter Ref. & Restored & Clean Ref. & Restored & GT \\[-1pt]
\raisebox{-.5\height}{\includegraphics[width=.188\linewidth]{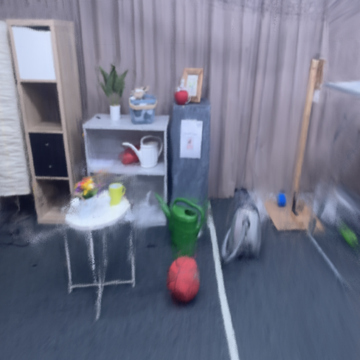}}
& \raisebox{-.5\height}{\vbox{%
    \hbox{\includegraphics[width=\dimexpr.094\linewidth-.75pt\relax]{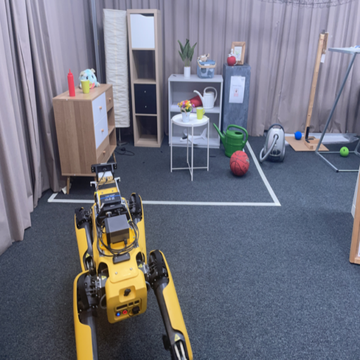}}\kern1.5pt%
    \hbox{\includegraphics[width=\dimexpr.094\linewidth-.75pt\relax]{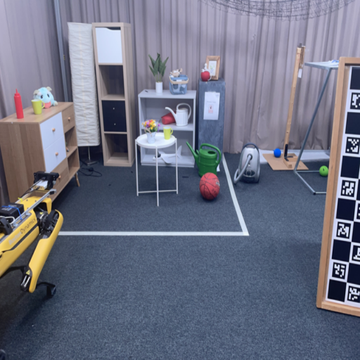}}}}
& \raisebox{-.5\height}{\includegraphics[width=.188\linewidth]{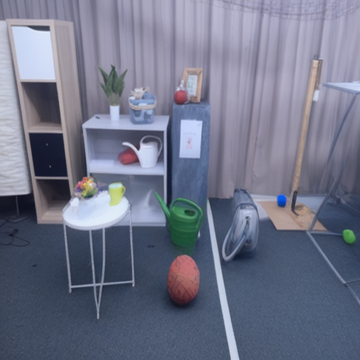}}
& \raisebox{-.5\height}{\vbox{%
    \hbox{\includegraphics[width=\dimexpr.094\linewidth-.75pt\relax]{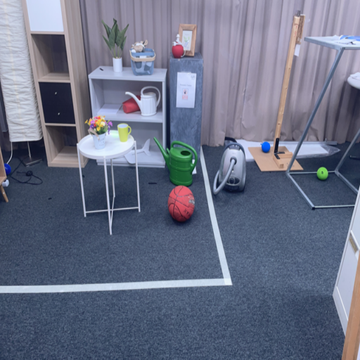}}\kern1.5pt%
    \hbox{\includegraphics[width=\dimexpr.094\linewidth-.75pt\relax]{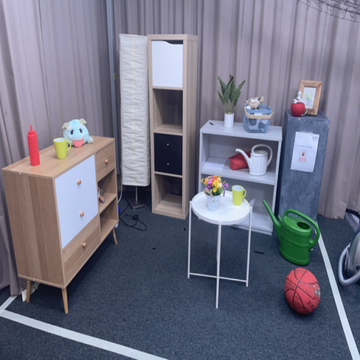}}}}
& \raisebox{-.5\height}{\includegraphics[width=.188\linewidth]{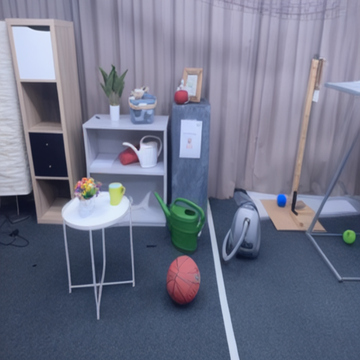}}
& \raisebox{-.5\height}{\includegraphics[width=.188\linewidth]{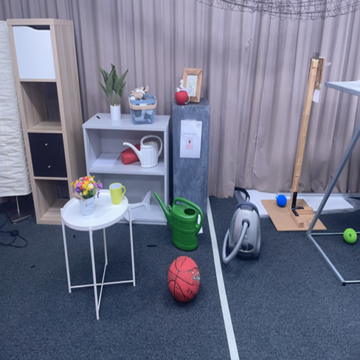}} \\
\noalign{\vskip 1pt}
\raisebox{-.5\height}{\includegraphics[width=.188\linewidth]{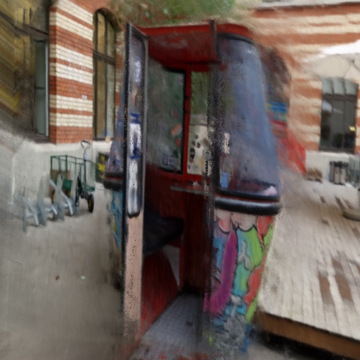}}
& \raisebox{-.5\height}{\vbox{%
    \hbox{\includegraphics[width=\dimexpr.094\linewidth-.75pt\relax]{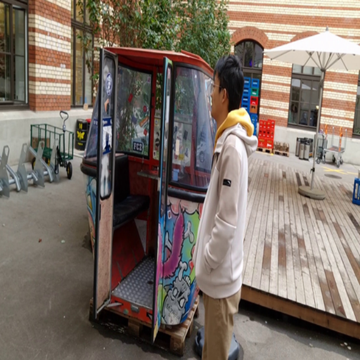}}\kern1.5pt%
    \hbox{\includegraphics[width=\dimexpr.094\linewidth-.75pt\relax]{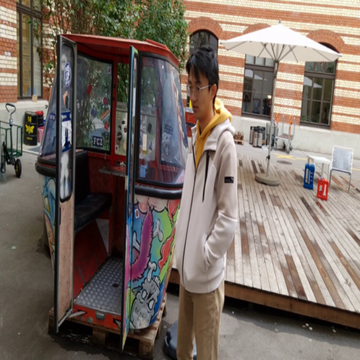}}}}
& \raisebox{-.5\height}{\includegraphics[width=.188\linewidth]{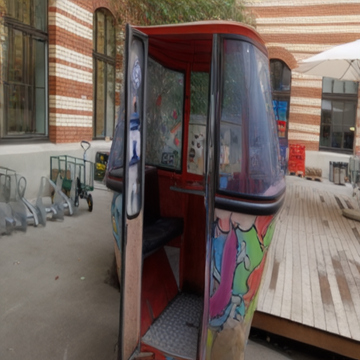}}
& \raisebox{-.5\height}{\vbox{%
    \hbox{\includegraphics[width=\dimexpr.094\linewidth-.75pt\relax]{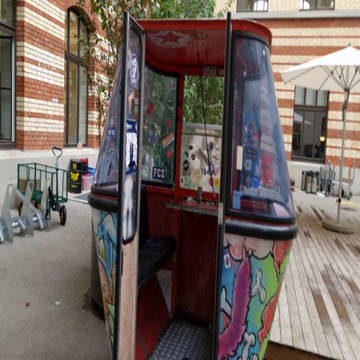}}\kern1.5pt%
    \hbox{\includegraphics[width=\dimexpr.094\linewidth-.75pt\relax]{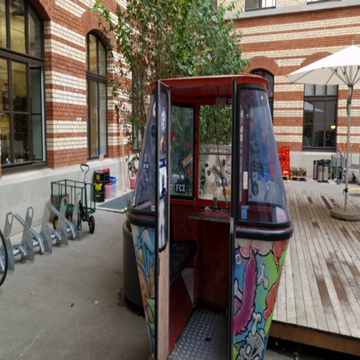}}}}
& \raisebox{-.5\height}{\includegraphics[width=.188\linewidth]{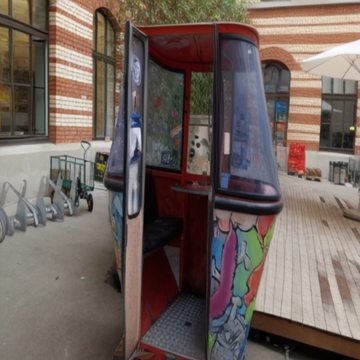}}
& \raisebox{-.5\height}{\includegraphics[width=.188\linewidth]{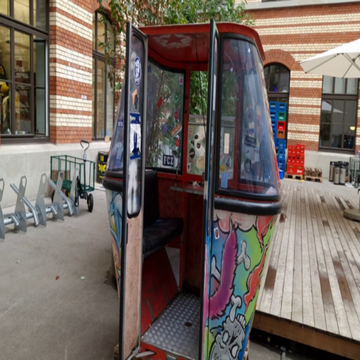}} \\
\noalign{\vskip 1pt}
\raisebox{-.5\height}{\includegraphics[width=.188\linewidth]{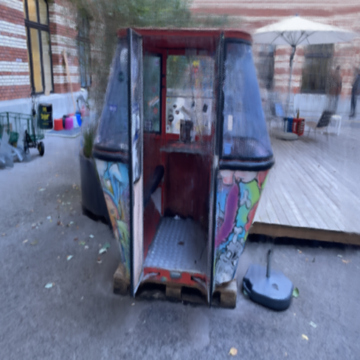}}
& \raisebox{-.5\height}{\vbox{%
    \hbox{\includegraphics[width=\dimexpr.094\linewidth-.75pt\relax]{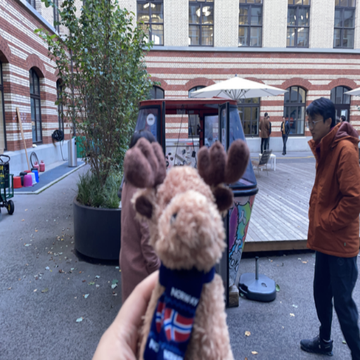}}\kern1.5pt%
    \hbox{\includegraphics[width=\dimexpr.094\linewidth-.75pt\relax]{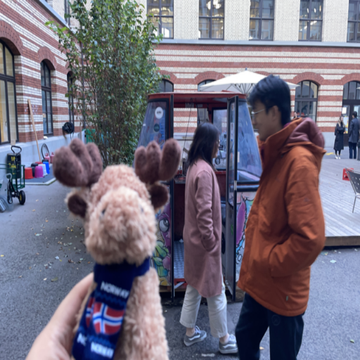}}}}
& \raisebox{-.5\height}{\includegraphics[width=.188\linewidth]{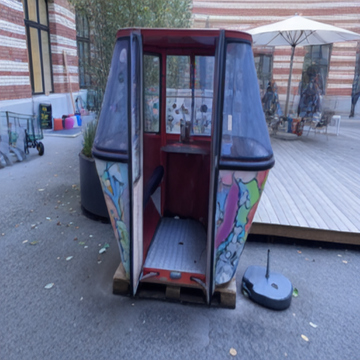}}
& \raisebox{-.5\height}{\vbox{%
    \hbox{\includegraphics[width=\dimexpr.094\linewidth-.75pt\relax]{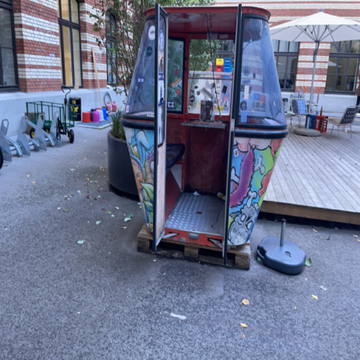}}\kern1.5pt%
    \hbox{\includegraphics[width=\dimexpr.094\linewidth-.75pt\relax]{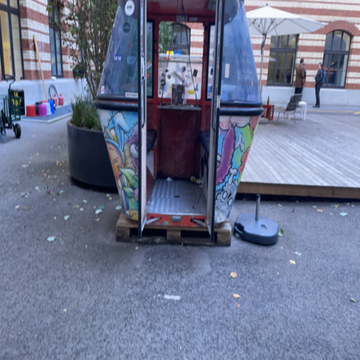}}}}
& \raisebox{-.5\height}{\includegraphics[width=.188\linewidth]{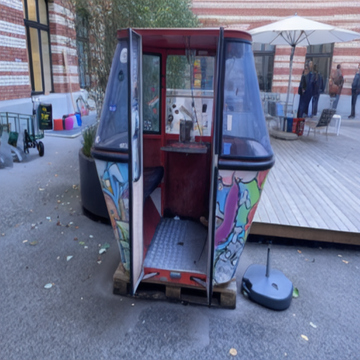}}
& \raisebox{-.5\height}{\includegraphics[width=.188\linewidth]{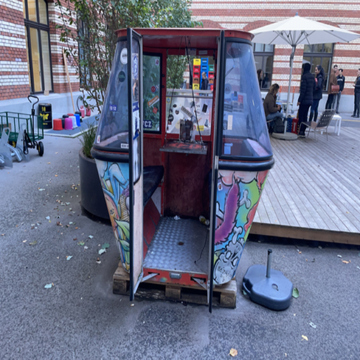}} \\
\noalign{\vskip 4pt}
\raisebox{-.5\height}{\includegraphics[width=.188\linewidth]{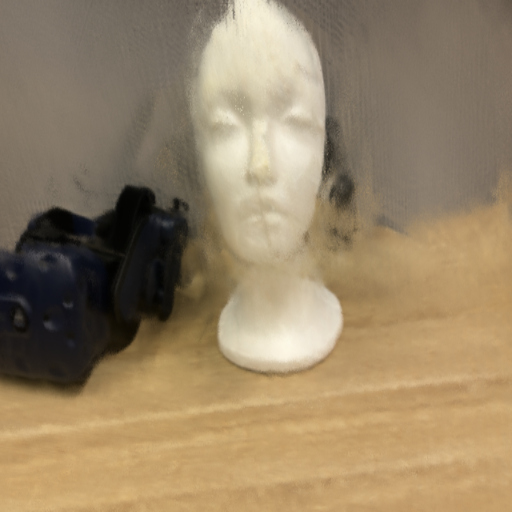}}
& \raisebox{-.5\height}{\vbox{%
    \hbox{\includegraphics[width=\dimexpr.094\linewidth-.75pt\relax]{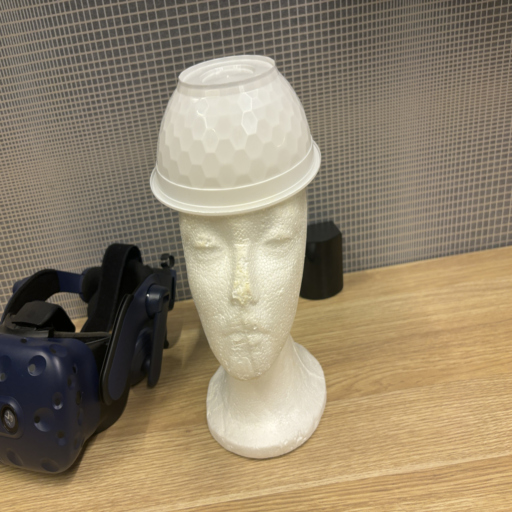}}\kern1.5pt%
    \hbox{\includegraphics[width=\dimexpr.094\linewidth-.75pt\relax]{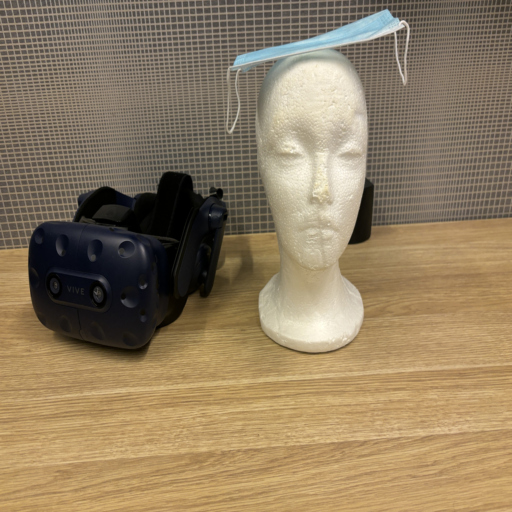}}}}
& \raisebox{-.5\height}{\includegraphics[width=.188\linewidth]{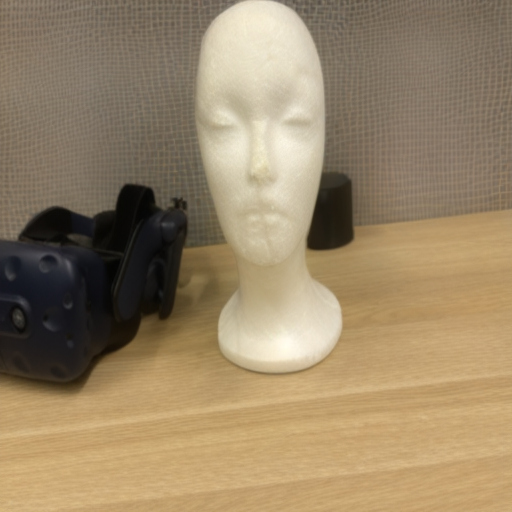}}
& \raisebox{-.5\height}{\vbox{%
    \hbox{\includegraphics[width=\dimexpr.094\linewidth-.75pt\relax]{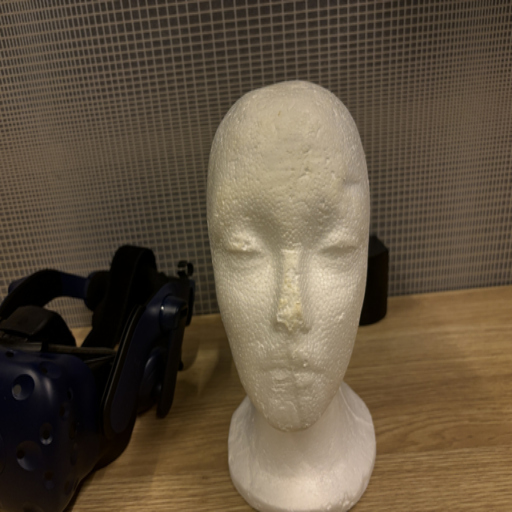}}\kern1.5pt%
    \hbox{\includegraphics[width=\dimexpr.094\linewidth-.75pt\relax]{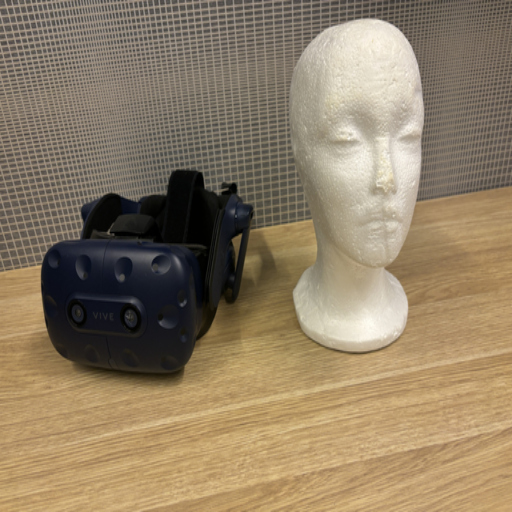}}}}
& \raisebox{-.5\height}{\includegraphics[width=.188\linewidth]{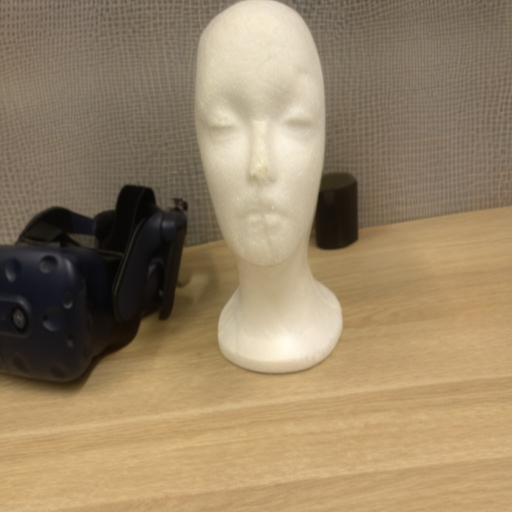}}
& \raisebox{-.5\height}{\includegraphics[width=.188\linewidth]{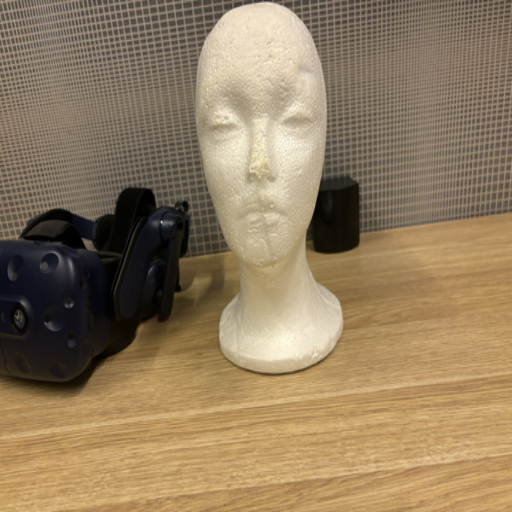}} \\
\noalign{\vskip 1pt}
\raisebox{-.5\height}{\includegraphics[width=.188\linewidth]{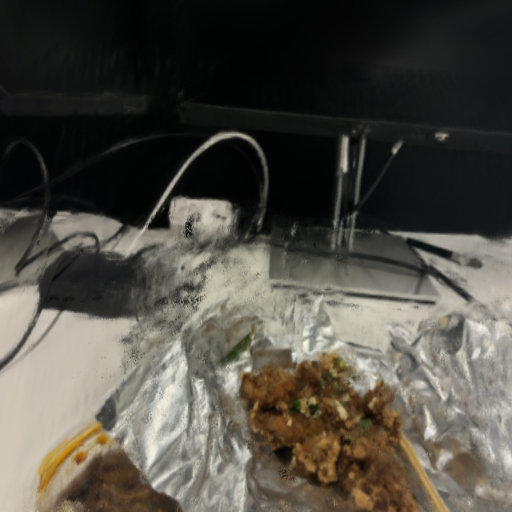}}
& \raisebox{-.5\height}{\vbox{%
    \hbox{\includegraphics[width=\dimexpr.094\linewidth-.75pt\relax]{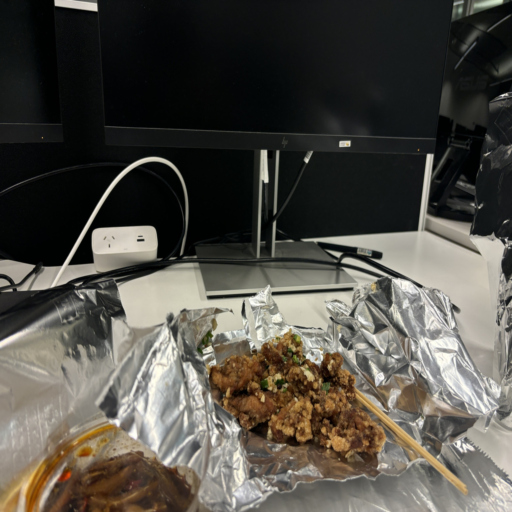}}\kern1.5pt%
    \hbox{\includegraphics[width=\dimexpr.094\linewidth-.75pt\relax]{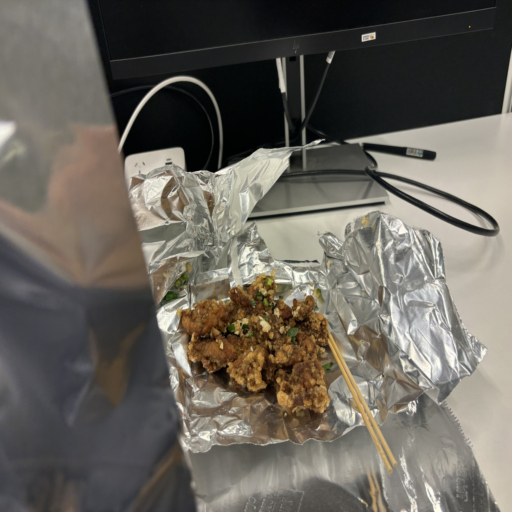}}}}
& \raisebox{-.5\height}{\includegraphics[width=.188\linewidth]{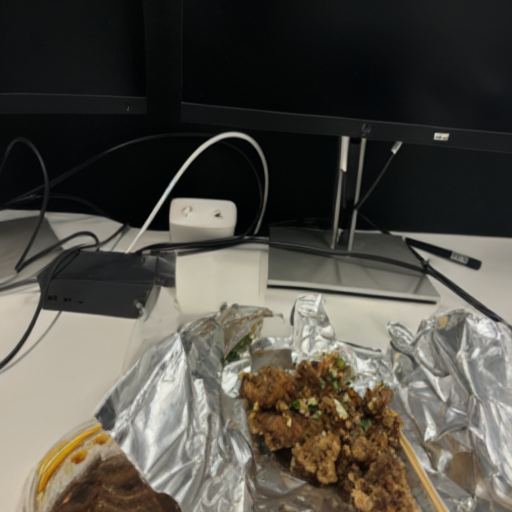}}
& \raisebox{-.5\height}{\vbox{%
    \hbox{\includegraphics[width=\dimexpr.094\linewidth-.75pt\relax]{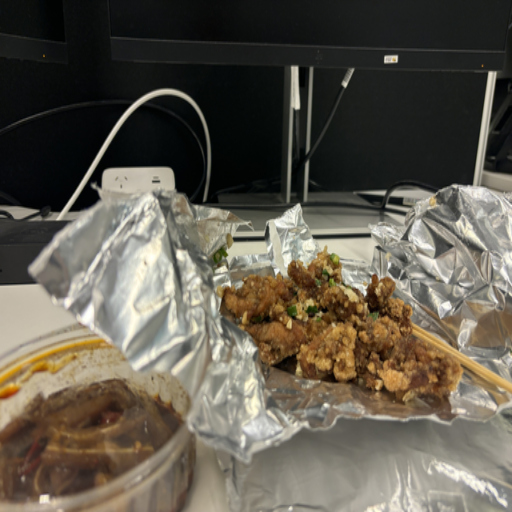}}\kern1.5pt%
    \hbox{\includegraphics[width=\dimexpr.094\linewidth-.75pt\relax]{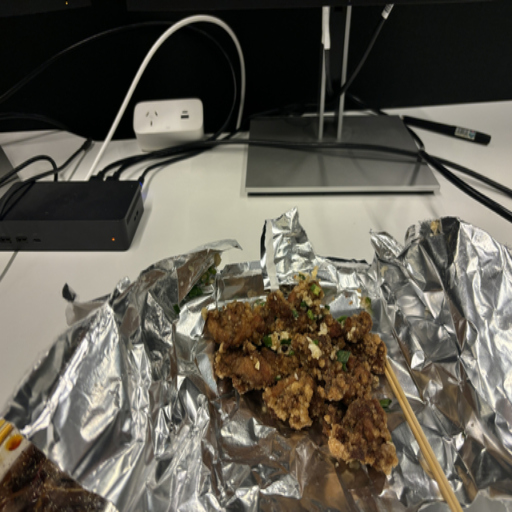}}}}
& \raisebox{-.5\height}{\includegraphics[width=.188\linewidth]{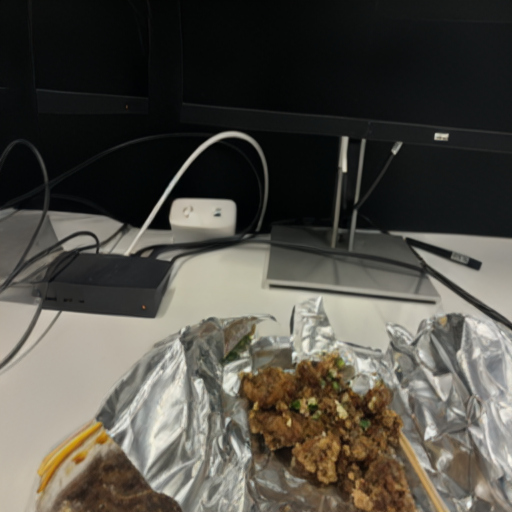}}
& \raisebox{-.5\height}{\includegraphics[width=.188\linewidth]{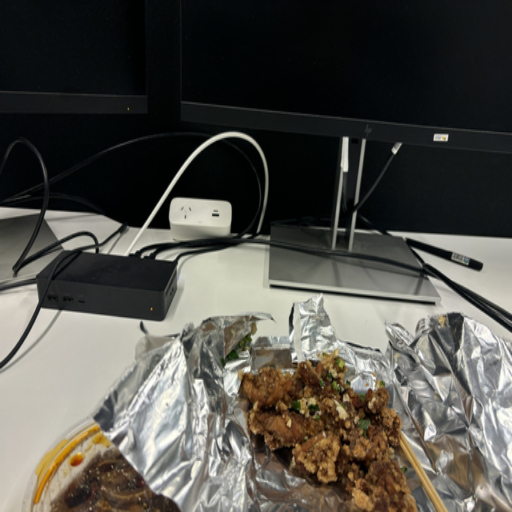}} \\
\noalign{\vskip 1pt}
\raisebox{-.5\height}{\includegraphics[width=.188\linewidth]{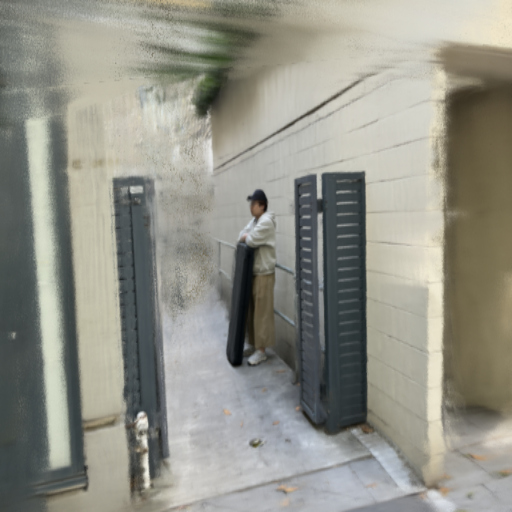}}
& \raisebox{-.5\height}{\vbox{%
    \hbox{\includegraphics[width=\dimexpr.094\linewidth-.75pt\relax]{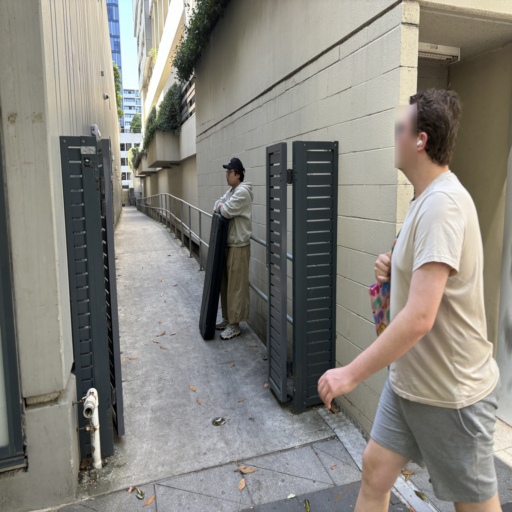}}\kern1.5pt%
    \hbox{\includegraphics[width=\dimexpr.094\linewidth-.75pt\relax]{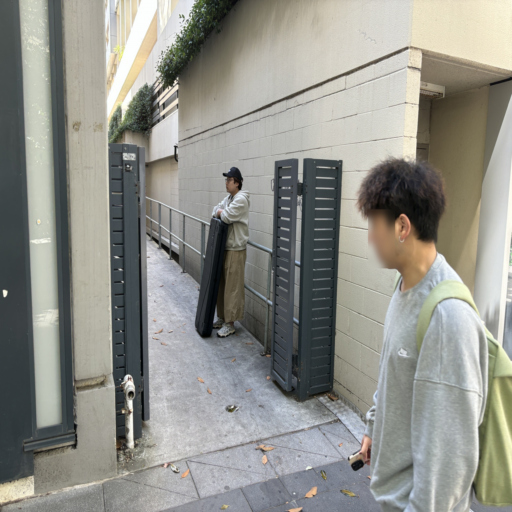}}}}
& \raisebox{-.5\height}{\includegraphics[width=.188\linewidth]{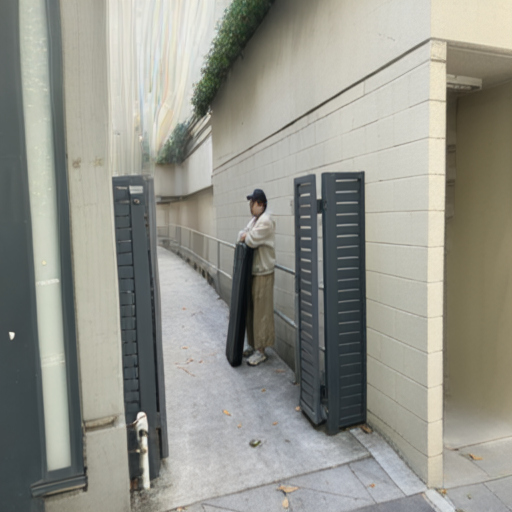}}
& \raisebox{-.5\height}{\vbox{%
    \hbox{\includegraphics[width=\dimexpr.094\linewidth-.75pt\relax]{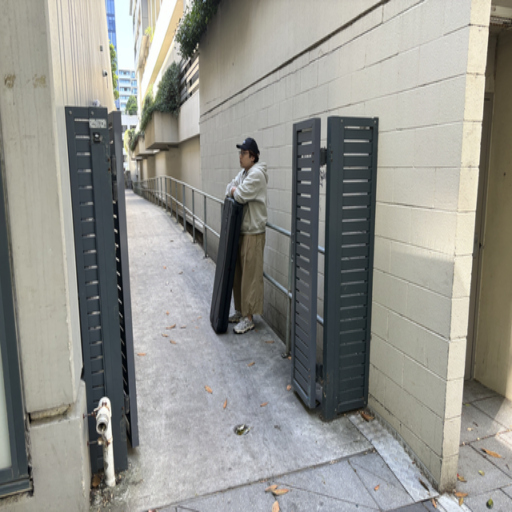}}\kern1.5pt%
    \hbox{\includegraphics[width=\dimexpr.094\linewidth-.75pt\relax]{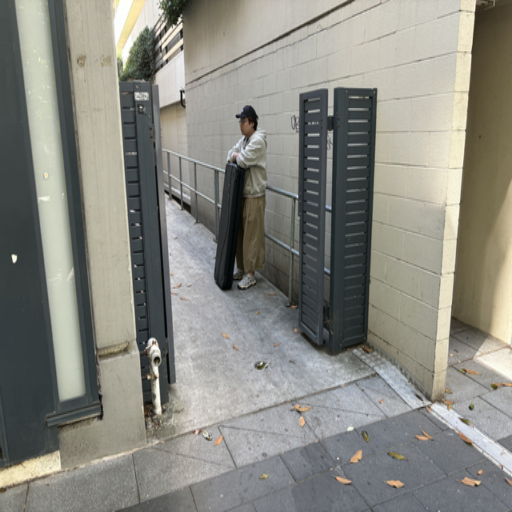}}}}
& \raisebox{-.5\height}{\includegraphics[width=.188\linewidth]{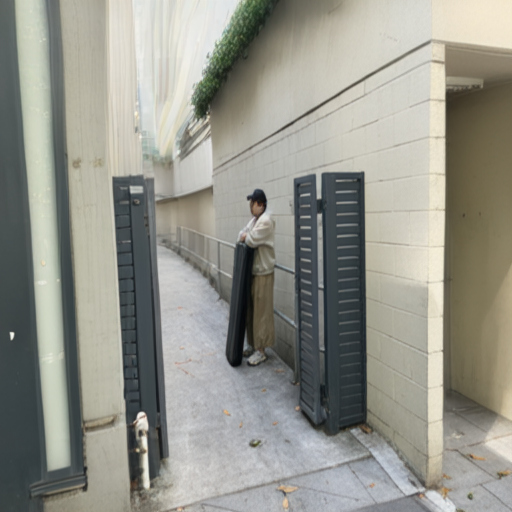}}
& \raisebox{-.5\height}{\includegraphics[width=.188\linewidth]{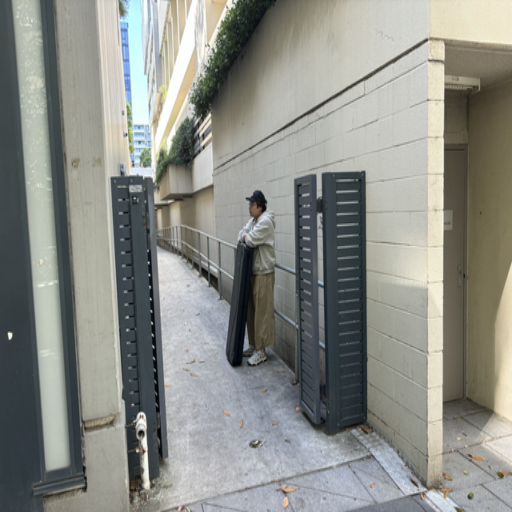}} \\
\end{tabular}
\end{minipage}
\vspace{-4pt}
\caption{\textbf{Robustness of Multi-view Condition Injection to distractor-corrupted reference views.}}
\label{fig:reference_robustness}
\end{figure*}

\subsection{Robustness to Distractor-Corrupted Reference Views}
To assess UG-Diff's robustness to transient distractors in reference views, we replace the default clean references (Appendix~\ref{appendix:1}) with distractor-corrupted ones while keeping the input renderings unchanged.
As shown in Fig.~\ref{fig:reference_robustness} and Tab.~\ref{tab:add_exps}, UG-Diff still recovers static structures consistent with the ground truth and maintains comparable restoration quality.
Even with distractor-corrupted references, UG-Diff outperforms the setting without reference views ($R=0$ in Tab.~\ref{tab:ref_views}) across all metrics.
This indicates that Multi-view Condition Injection effectively aggregates complementary cues from corrupted references to guide structural restoration.

\begin{table}[t]
    \centering
    \caption{\textbf{Addtional Quantitative Comparisons on DF3DV dataset}}
    \label{tab:add_exps}
    \vspace{-4pt}
    \scalebox{1.00}{\begingroup
    \setlength{\tabcolsep}{4pt}
    \renewcommand{\arraystretch}{0.95}
    \setlength{\aboverulesep}{1.2pt}
    \setlength{\belowrulesep}{1.2pt}
    \begin{tabular}{@{}lcccc@{}}
        \toprule
        \textbf{Setting}
        & \textbf{PSNR}$\uparrow$
        & \textbf{SSIM}$\uparrow$
        & \textbf{LPIPS}$\downarrow$
        & \textbf{FID}$\downarrow$ \\
        \midrule
        Loss Reweighting
        & 21.04 & 0.683 & 0.277 & 30.83 \\
        Clutter Ref.
        & 21.34 & 0.693 & 0.264 & 25.65 \\
        \textbf{Ours}
        & \textbf{21.60} & \textbf{0.694} & \textbf{0.246} & \textbf{24.77} \\

        \bottomrule
    \end{tabular}
    \endgroup
    }
    \vspace{-8pt}
\end{table}

\begin{figure*}[!tp]
\centering
\begin{minipage}{0.90\textwidth}
\centering
\setlength{\tabcolsep}{1.2pt}
\fontsize{9}{10.5}\selectfont
\definecolor{lossred}{RGB}{230,27,27}
\setlength{\unitlength}{0.216\linewidth}
\divide\unitlength by 512
\newcommand{\lossBoxA}{\put(394,54){\framebox(114,176){}}}
\newcommand{\lossBoxB}{\put(40,4){\framebox(120,282){}}}
\newcommand{\lossBoxC}{\put(7,374){\framebox(130,132){}}}
\begin{tabular}{@{}ccccc@{}}
Rendered & Ref. Views & Loss Reweighting & \textbf{Ours} & GT \\[-1pt]
\raisebox{-.5\height}{\begin{picture}(512,512)\put(0,0){\includegraphics[width=512\unitlength]{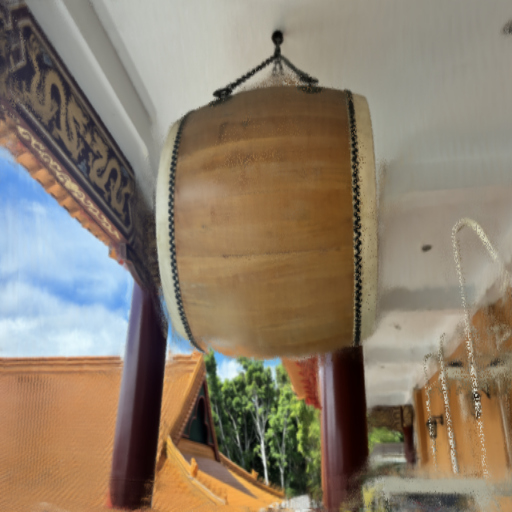}}\linethickness{0.9pt}\color{lossred}\lossBoxA\end{picture}}
& \raisebox{-.5\height}{\vbox{%
    \hbox{\includegraphics[width=\dimexpr256\unitlength-.75pt\relax]{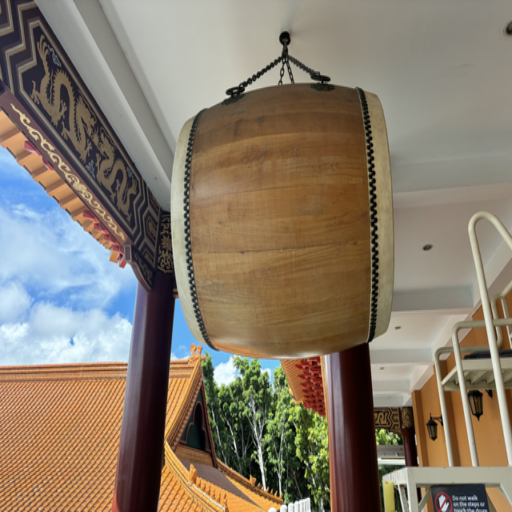}}\kern1.5pt%
    \hbox{\includegraphics[width=\dimexpr256\unitlength-.75pt\relax]{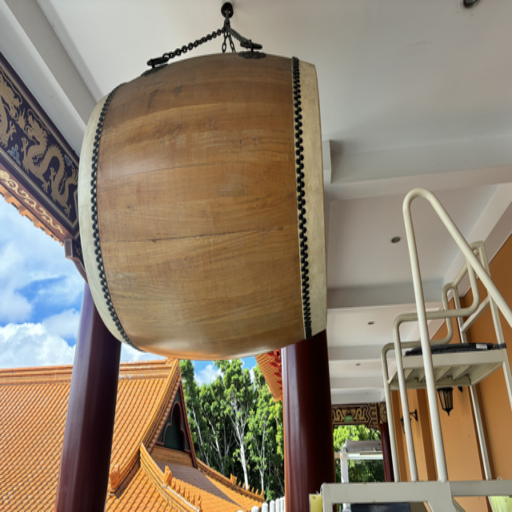}}}}
& \raisebox{-.5\height}{\begin{picture}(512,512)\put(0,0){\includegraphics[width=512\unitlength]{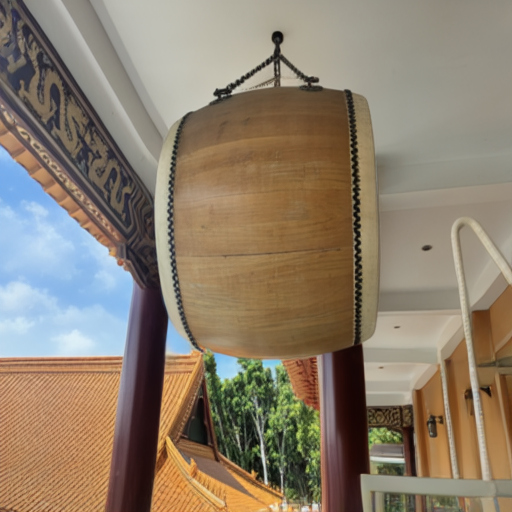}}\linethickness{0.9pt}\color{lossred}\lossBoxA\end{picture}}
& \raisebox{-.5\height}{\begin{picture}(512,512)\put(0,0){\includegraphics[width=512\unitlength]{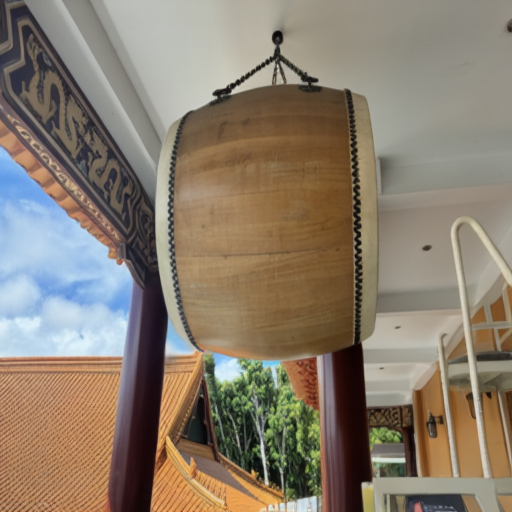}}\linethickness{0.9pt}\color{lossred}\lossBoxA\end{picture}}
& \raisebox{-.5\height}{\begin{picture}(512,512)\put(0,0){\includegraphics[width=512\unitlength]{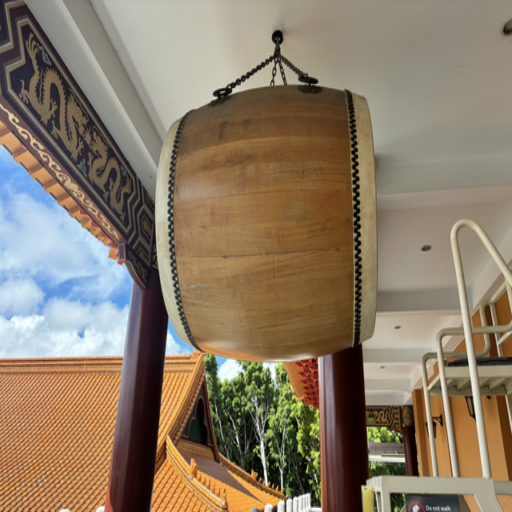}}\linethickness{0.9pt}\color{lossred}\lossBoxA\end{picture}} \\
\noalign{\vskip 1pt}
\raisebox{-.5\height}{\begin{picture}(512,512)\put(0,0){\includegraphics[width=512\unitlength]{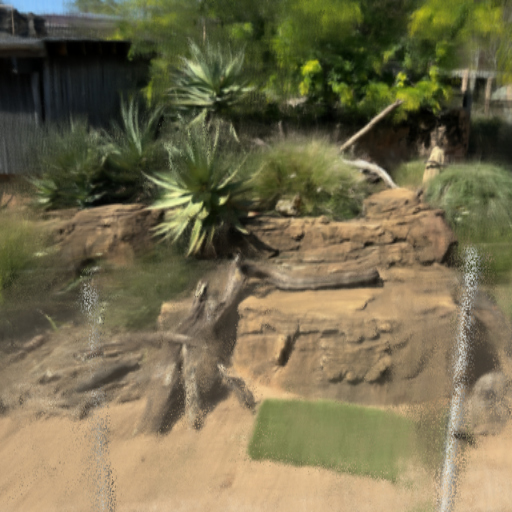}}\linethickness{0.9pt}\color{lossred}\lossBoxB\end{picture}}
& \raisebox{-.5\height}{\vbox{%
    \hbox{\includegraphics[width=\dimexpr256\unitlength-.75pt\relax]{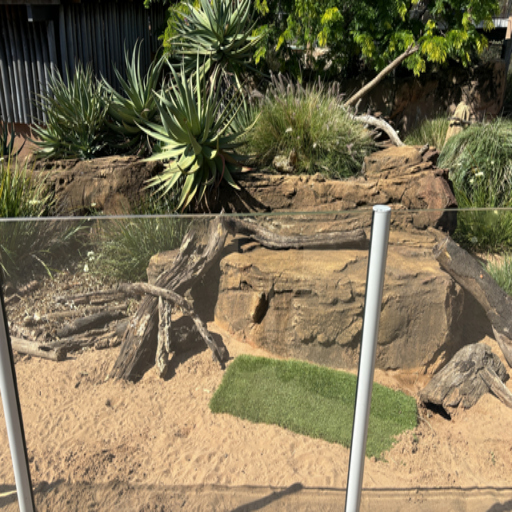}}\kern1.5pt%
    \hbox{\includegraphics[width=\dimexpr256\unitlength-.75pt\relax]{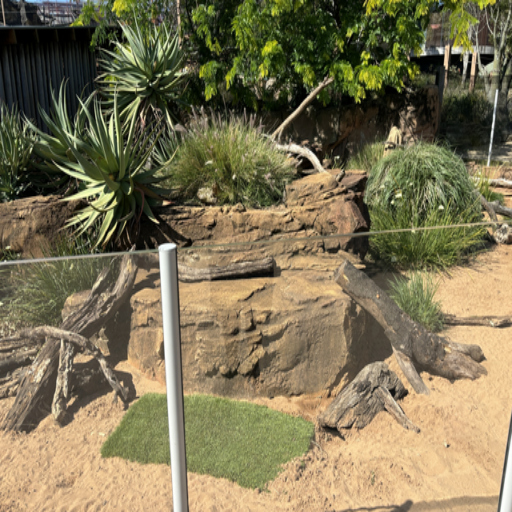}}}}
& \raisebox{-.5\height}{\begin{picture}(512,512)\put(0,0){\includegraphics[width=512\unitlength]{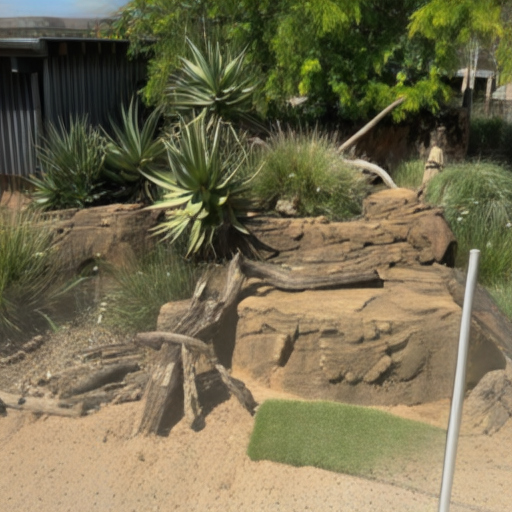}}\linethickness{0.9pt}\color{lossred}\lossBoxB\end{picture}}
& \raisebox{-.5\height}{\begin{picture}(512,512)\put(0,0){\includegraphics[width=512\unitlength]{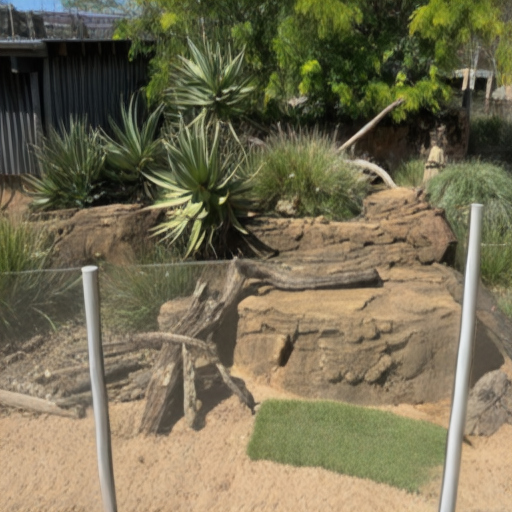}}\linethickness{0.9pt}\color{lossred}\lossBoxB\end{picture}}
& \raisebox{-.5\height}{\begin{picture}(512,512)\put(0,0){\includegraphics[width=512\unitlength]{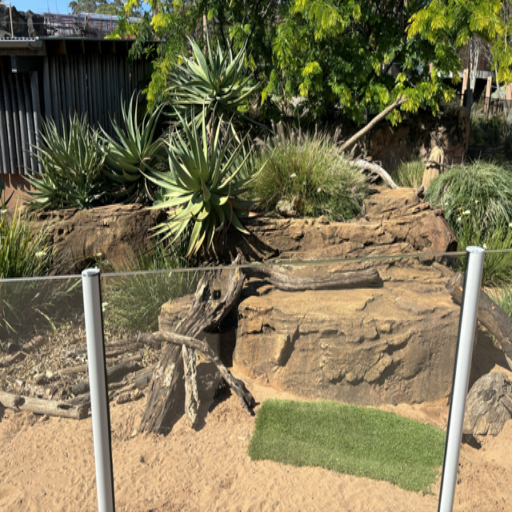}}\linethickness{0.9pt}\color{lossred}\lossBoxB\end{picture}} \\
\noalign{\vskip 1pt}
\raisebox{-.5\height}{\begin{picture}(512,512)\put(0,0){\includegraphics[width=512\unitlength]{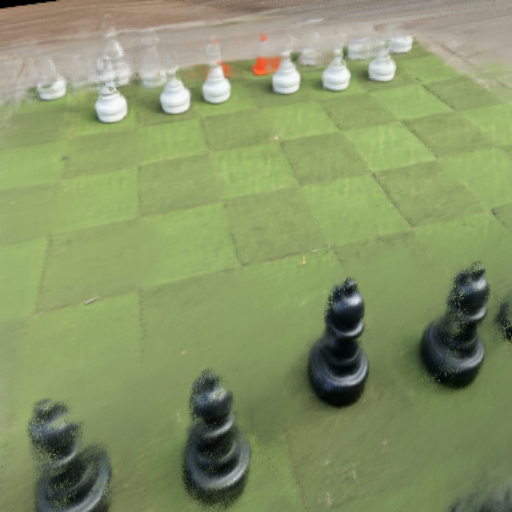}}\linethickness{0.9pt}\color{lossred}\lossBoxC\end{picture}}
& \raisebox{-.5\height}{\vbox{%
    \hbox{\includegraphics[width=\dimexpr256\unitlength-.75pt\relax]{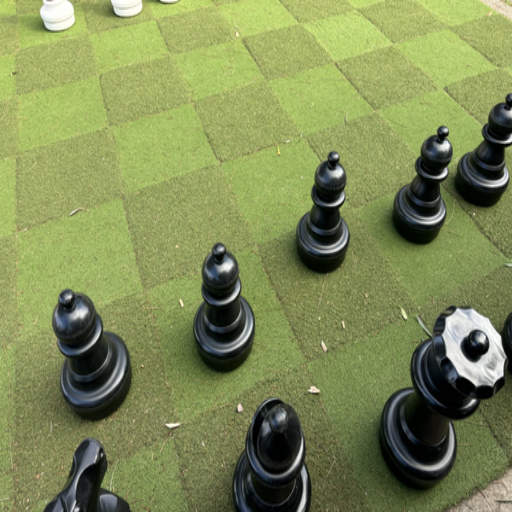}}\kern1.5pt%
    \hbox{\includegraphics[width=\dimexpr256\unitlength-.75pt\relax]{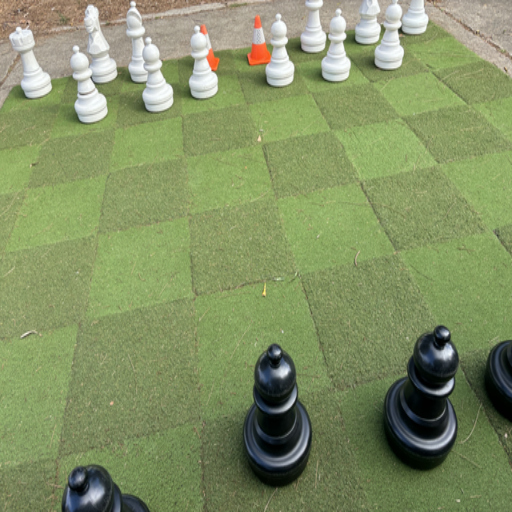}}}}
& \raisebox{-.5\height}{\begin{picture}(512,512)\put(0,0){\includegraphics[width=512\unitlength]{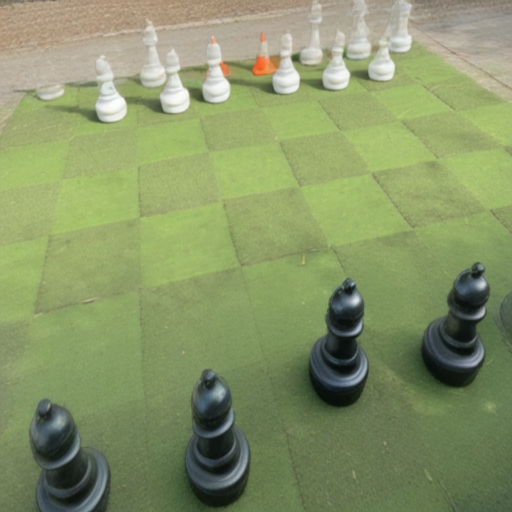}}\linethickness{0.9pt}\color{lossred}\lossBoxC\end{picture}}
& \raisebox{-.5\height}{\begin{picture}(512,512)\put(0,0){\includegraphics[width=512\unitlength]{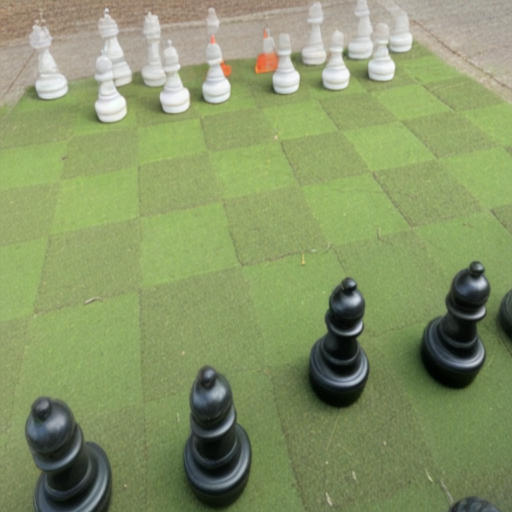}}\linethickness{0.9pt}\color{lossred}\lossBoxC\end{picture}}
& \raisebox{-.5\height}{\begin{picture}(512,512)\put(0,0){\includegraphics[width=512\unitlength]{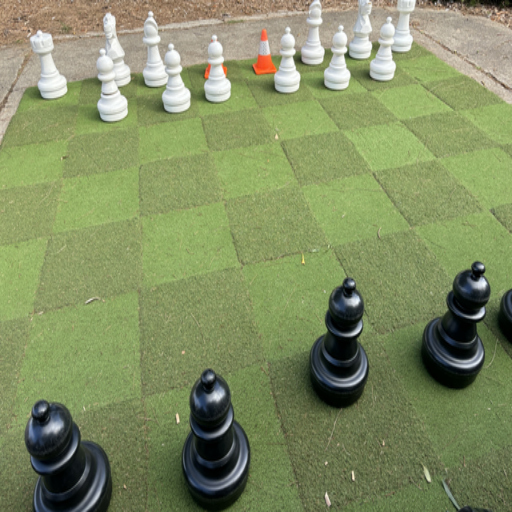}}\linethickness{0.9pt}\color{lossred}\lossBoxC\end{picture}} \\
\end{tabular}
\end{minipage}
\vspace{-4pt}
\caption{\textbf{Qualitative comparison with Loss Reweighting and Uncertainty Mixing on DF3DV dataset.} ``Ours'' denotes the restoration results obtained with Uncertainty Mixing.}
\label{fig:loss_reweighting}
\end{figure*}

\subsection{Effect of Uncertainty Conditioning}

A straightforward way to mitigate the impact of distractor-corrupted supervision is to spatially reweight the training loss according to rendering uncertainty, reducing the contribution of potentially corrupted regions to model optimization.
To investigate whether the performance gains stem solely from the additional information provided by uncertainty, we compare Uncertainty Mixing with this naive loss reweighting strategy.
With all other training settings unchanged, the latter directly assigns a weight of $1-\beta$ to the loss in Eq.~\ref{eq:8} at each spatial location.

As shown in Fig.~\ref{fig:loss_reweighting} and Tab.~\ref{tab:add_exps}, Uncertainty Mixing more faithfully recovers fine structures and consistently outperforms Naive Loss Reweighting across all metrics.
We attribute this advantage to the imperfect correspondence between rendering uncertainty and distractor distribution.
Direct loss reweighting may insufficiently suppress distractors or inadvertently weaken supervision for static structures, while downweighting highly uncertain regions also limits their contribution to distractor fitting.
In contrast, Uncertainty Mixing continuously modulates the diffusion input, enabling the model to exploit supervision across varying uncertainty levels and jointly learn static structure restoration and distractor fitting within a unified weakly supervised framework.

\begin{figure*}[t]
\centering
\begin{minipage}{\textwidth}
\centering
\setlength{\tabcolsep}{0pt}
\definecolor{qualred}{RGB}{230,27,27}
\setlength{\unitlength}{0.1093\linewidth}
\divide\unitlength by 512
\newcommand{\gateBoxB}{\put(284,144){\framebox(152,150){}}}
\newcommand{\gateBoxC}{\put(290,238){\framebox(143,180){}}}
\newcommand{\gateBoxD}{\put(4,279){\framebox(222,205){}}}
\begin{tabular}{@{}*{8}{c@{\hspace{0.002\linewidth}}}c@{}}
\makebox[512\unitlength][c]{\fontsize{9}{10.5}\selectfont Rendered} & \makebox[512\unitlength][c]{\fontsize{9}{10.5}\selectfont $\alpha=0.01$} & \makebox[512\unitlength][c]{\fontsize{9}{10.5}\selectfont $\alpha=0.1$} &
\makebox[512\unitlength][c]{\fontsize{9}{10.5}\selectfont $\alpha=0.3$} & \makebox[512\unitlength][c]{\fontsize{9}{10.5}\selectfont $\alpha=0.5$} & \makebox[512\unitlength][c]{\fontsize{9}{10.5}\selectfont $\alpha=0.7$} &
\makebox[512\unitlength][c]{\fontsize{9}{10.5}\selectfont $\alpha=0.9$} & \makebox[512\unitlength][c]{\fontsize{9}{10.5}\selectfont $\alpha=1.0$} & \makebox[512\unitlength][c]{\fontsize{9}{10.5}\selectfont GT} \\[-1pt]
\begin{picture}(512,512)\put(0,0){\includegraphics[width=512\unitlength]{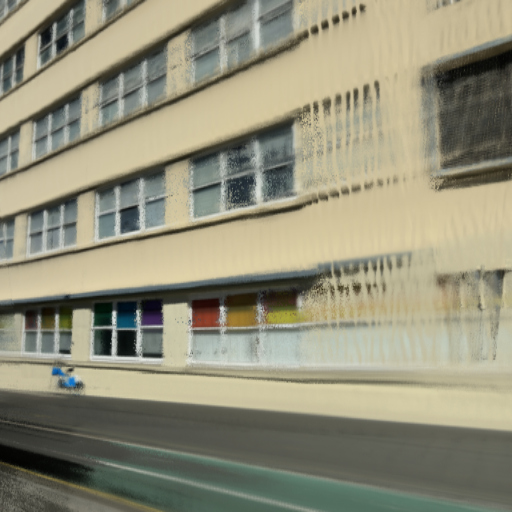}}\linethickness{0.9pt}\color{qualred}\gateBoxB\end{picture} &
    \begin{picture}(512,512)\put(0,0){\includegraphics[width=512\unitlength]{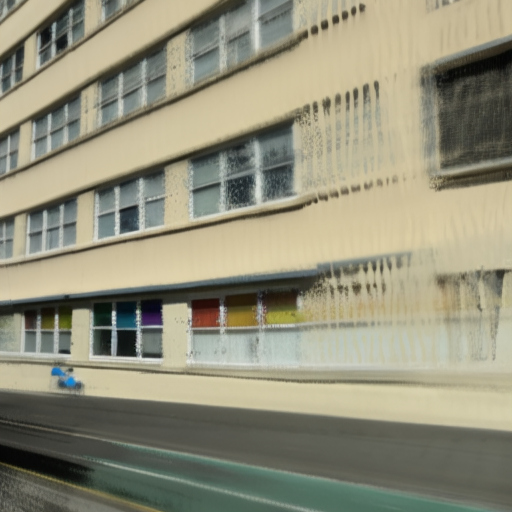}}\linethickness{0.9pt}\color{qualred}\gateBoxB\end{picture} &
    \begin{picture}(512,512)\put(0,0){\includegraphics[width=512\unitlength]{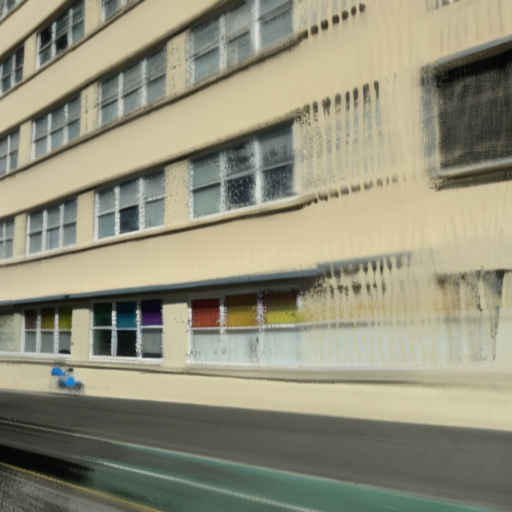}}\linethickness{0.9pt}\color{qualred}\gateBoxB\end{picture} &
    \begin{picture}(512,512)\put(0,0){\includegraphics[width=512\unitlength]{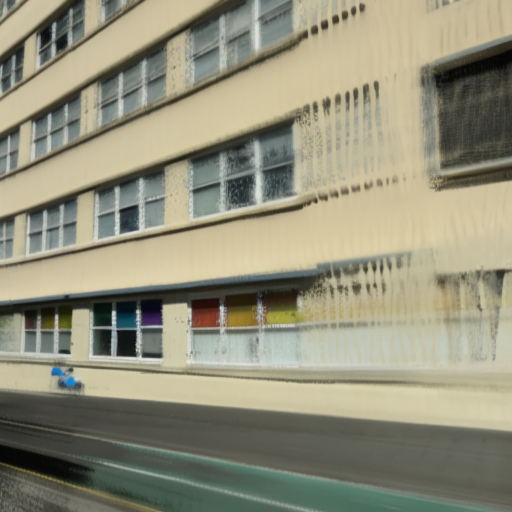}}\linethickness{0.9pt}\color{qualred}\gateBoxB\end{picture} &
    \begin{picture}(512,512)\put(0,0){\includegraphics[width=512\unitlength]{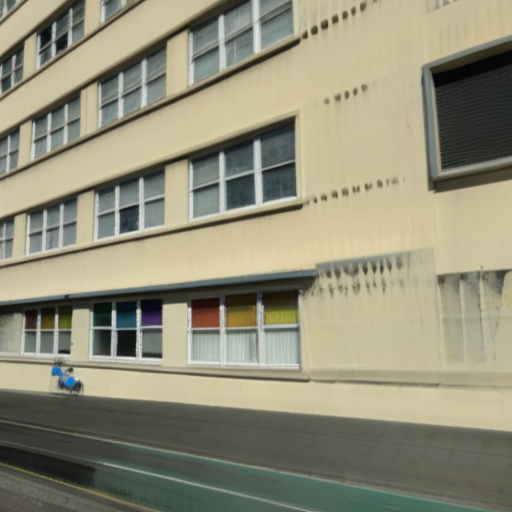}}\linethickness{0.9pt}\color{qualred}\gateBoxB\end{picture} &
    \begin{picture}(512,512)\put(0,0){\includegraphics[width=512\unitlength]{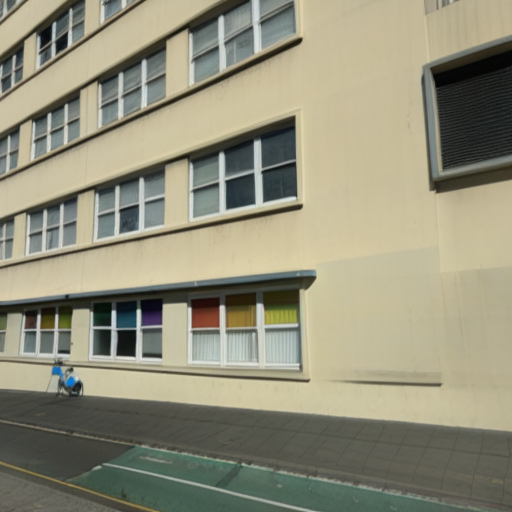}}\linethickness{0.9pt}\color{qualred}\gateBoxB\end{picture} &
    \begin{picture}(512,512)\put(0,0){\includegraphics[width=512\unitlength]{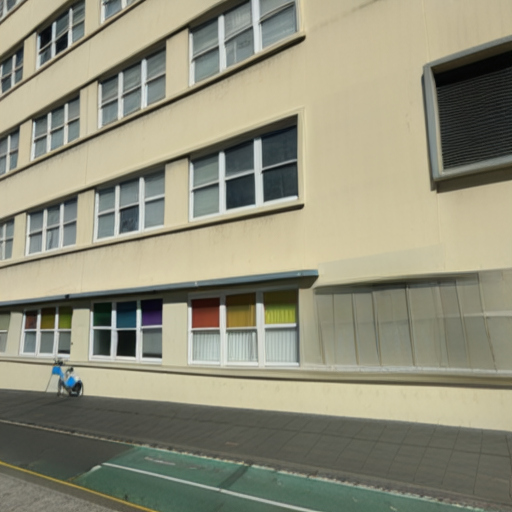}}\linethickness{0.9pt}\color{qualred}\gateBoxB\end{picture} &
    \begin{picture}(512,512)\put(0,0){\includegraphics[width=512\unitlength]{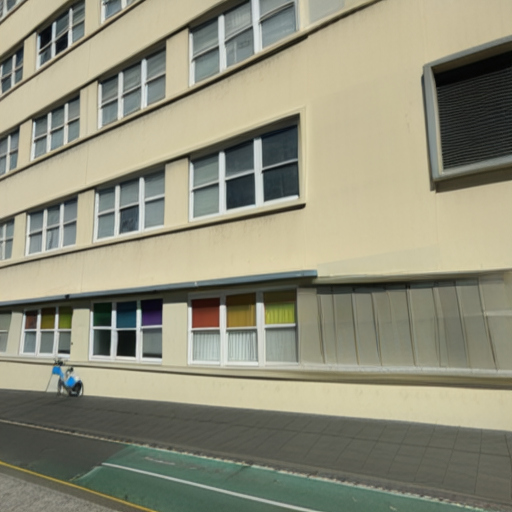}}\linethickness{0.9pt}\color{qualred}\gateBoxB\end{picture} &
    \begin{picture}(512,512)\put(0,0){\includegraphics[width=512\unitlength]{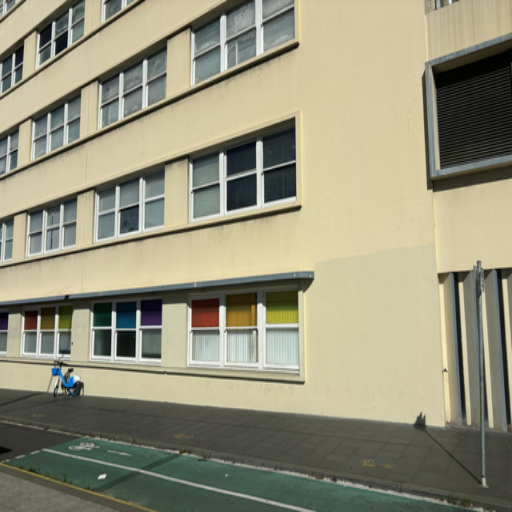}}\linethickness{0.9pt}\color{qualred}\gateBoxB\end{picture} \\[-1.5pt]
\begin{picture}(512,512)\put(0,0){\includegraphics[width=512\unitlength]{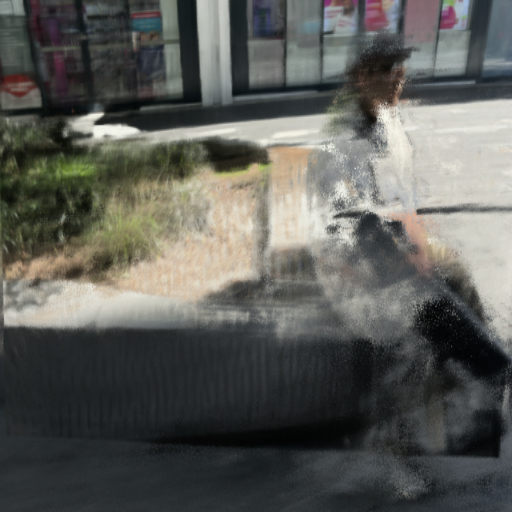}}\linethickness{0.9pt}\color{qualred}\gateBoxC\end{picture} &
    \begin{picture}(512,512)\put(0,0){\includegraphics[width=512\unitlength]{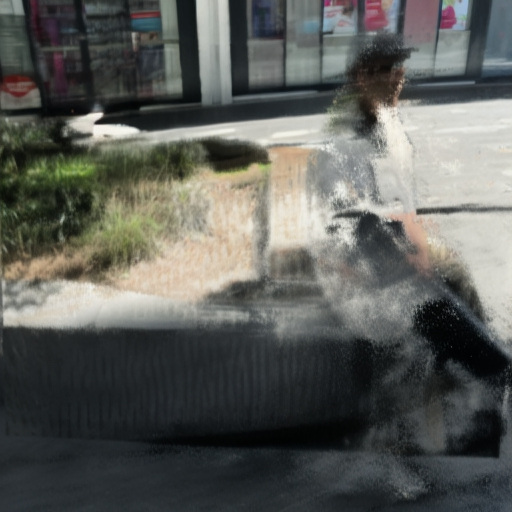}}\linethickness{0.9pt}\color{qualred}\gateBoxC\end{picture} &
    \begin{picture}(512,512)\put(0,0){\includegraphics[width=512\unitlength]{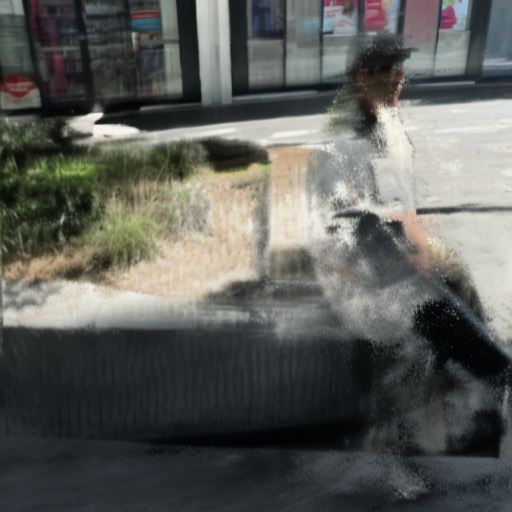}}\linethickness{0.9pt}\color{qualred}\gateBoxC\end{picture} &
    \begin{picture}(512,512)\put(0,0){\includegraphics[width=512\unitlength]{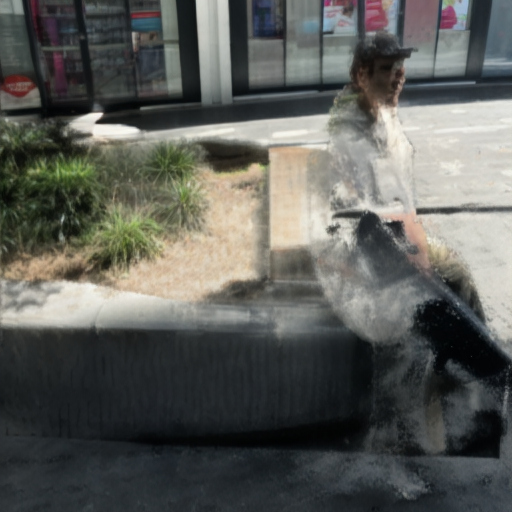}}\linethickness{0.9pt}\color{qualred}\gateBoxC\end{picture} &
    \begin{picture}(512,512)\put(0,0){\includegraphics[width=512\unitlength]{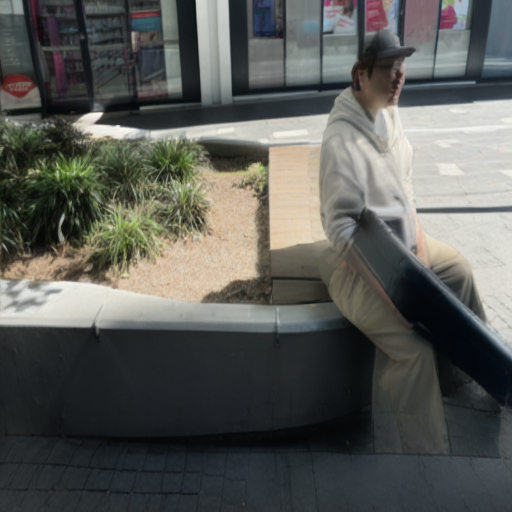}}\linethickness{0.9pt}\color{qualred}\gateBoxC\end{picture} &
    \begin{picture}(512,512)\put(0,0){\includegraphics[width=512\unitlength]{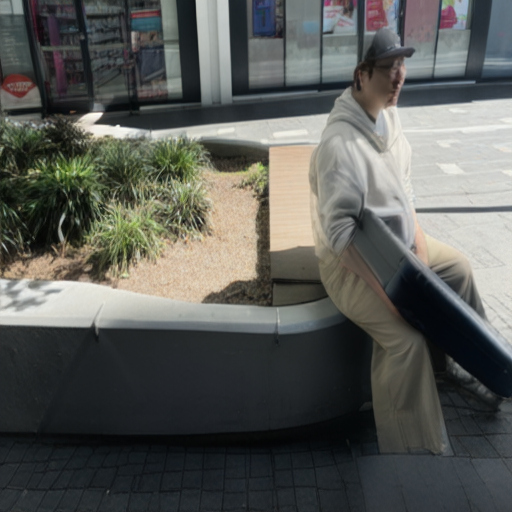}}\linethickness{0.9pt}\color{qualred}\gateBoxC\end{picture} &
    \begin{picture}(512,512)\put(0,0){\includegraphics[width=512\unitlength]{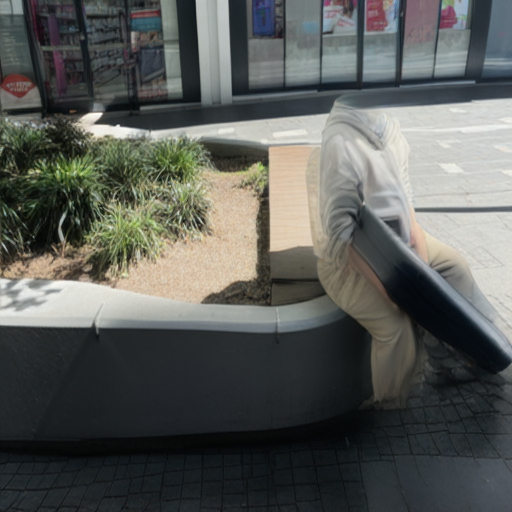}}\linethickness{0.9pt}\color{qualred}\gateBoxC\end{picture} &
    \begin{picture}(512,512)\put(0,0){\includegraphics[width=512\unitlength]{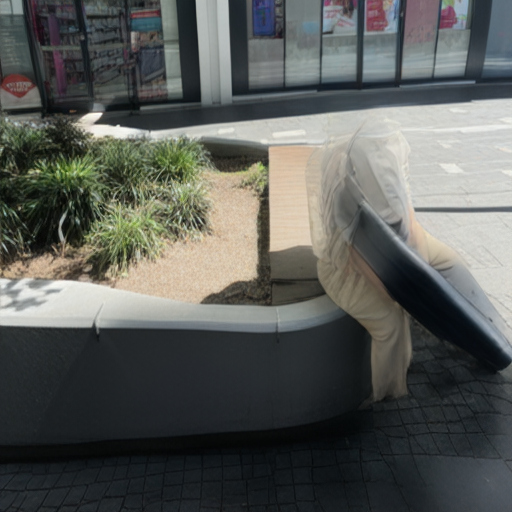}}\linethickness{0.9pt}\color{qualred}\gateBoxC\end{picture} &
    \begin{picture}(512,512)\put(0,0){\includegraphics[width=512\unitlength]{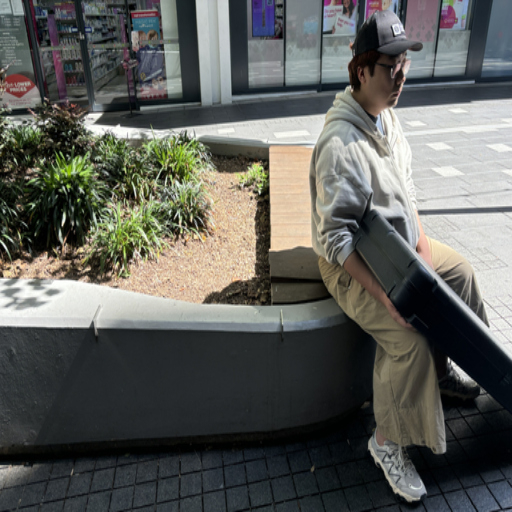}}\linethickness{0.9pt}\color{qualred}\gateBoxC\end{picture} \\[-1.5pt]
\begin{picture}(512,512)\put(0,0){\includegraphics[width=512\unitlength]{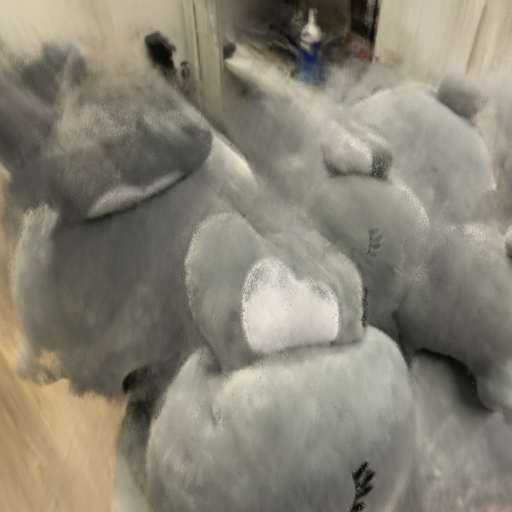}}\linethickness{0.9pt}\color{qualred}\gateBoxD\end{picture} &
    \begin{picture}(512,512)\put(0,0){\includegraphics[width=512\unitlength]{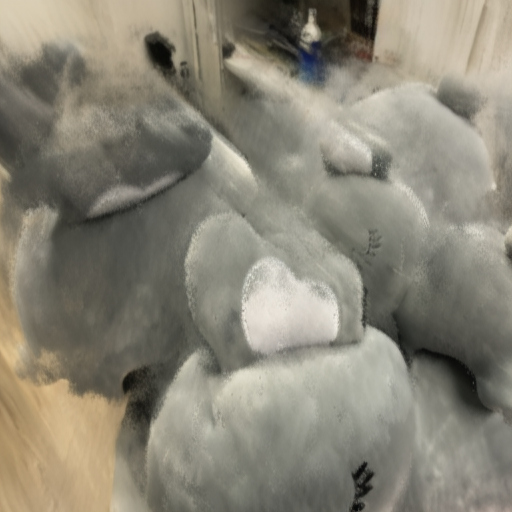}}\linethickness{0.9pt}\color{qualred}\gateBoxD\end{picture} &
    \begin{picture}(512,512)\put(0,0){\includegraphics[width=512\unitlength]{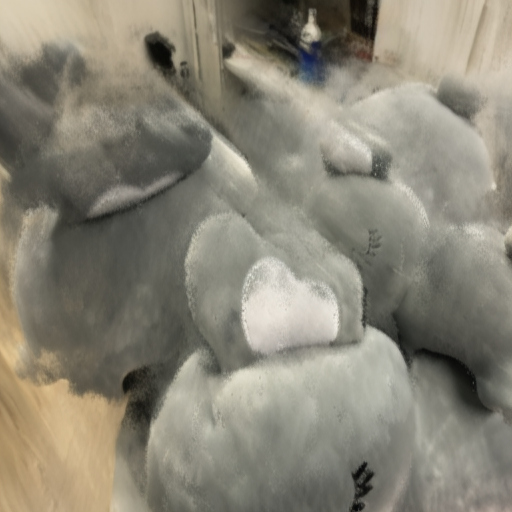}}\linethickness{0.9pt}\color{qualred}\gateBoxD\end{picture} &
    \begin{picture}(512,512)\put(0,0){\includegraphics[width=512\unitlength]{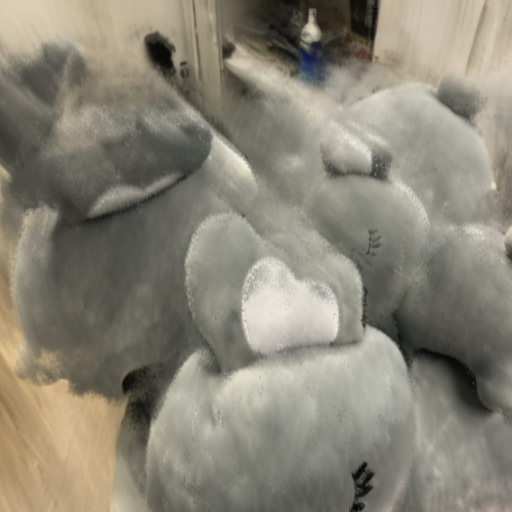}}\linethickness{0.9pt}\color{qualred}\gateBoxD\end{picture} &
    \begin{picture}(512,512)\put(0,0){\includegraphics[width=512\unitlength]{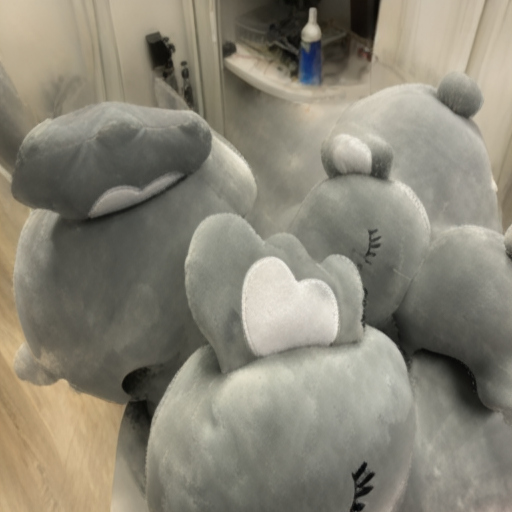}}\linethickness{0.9pt}\color{qualred}\gateBoxD\end{picture} &
    \begin{picture}(512,512)\put(0,0){\includegraphics[width=512\unitlength]{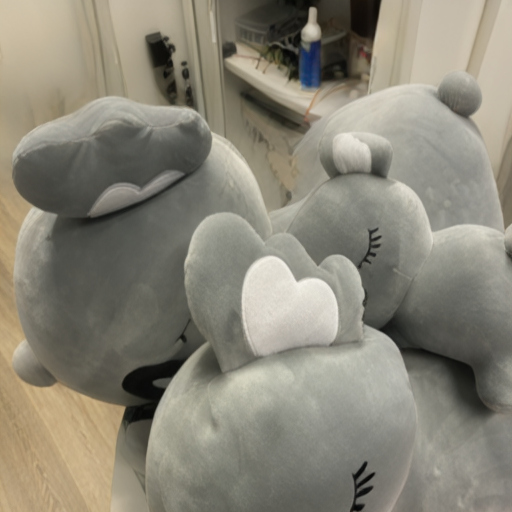}}\linethickness{0.9pt}\color{qualred}\gateBoxD\end{picture} &
    \begin{picture}(512,512)\put(0,0){\includegraphics[width=512\unitlength]{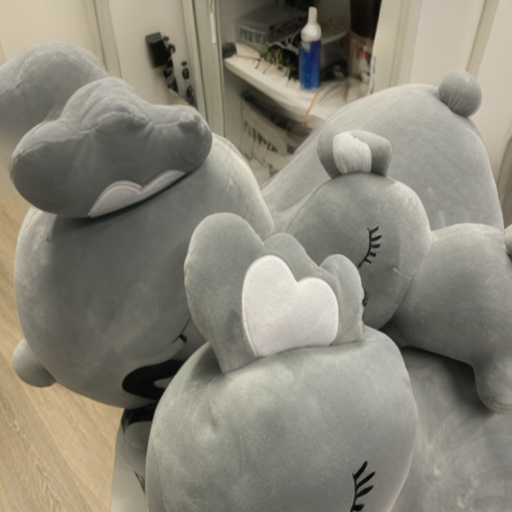}}\linethickness{0.9pt}\color{qualred}\gateBoxD\end{picture} &
    \begin{picture}(512,512)\put(0,0){\includegraphics[width=512\unitlength]{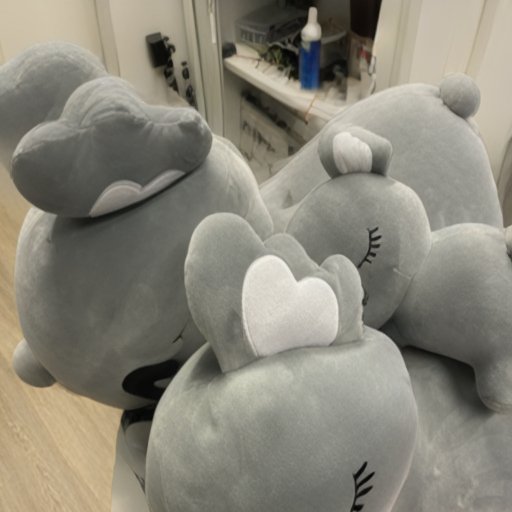}}\linethickness{0.9pt}\color{qualred}\gateBoxD\end{picture} &
    \begin{picture}(512,512)\put(0,0){\includegraphics[width=512\unitlength]{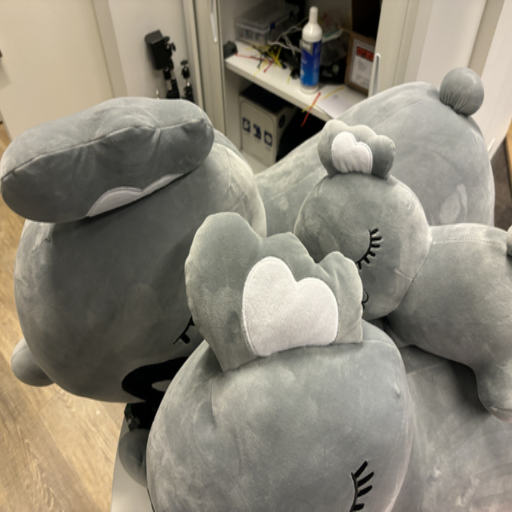}}\linethickness{0.9pt}\color{qualred}\gateBoxD\end{picture}
\end{tabular}
\end{minipage}
\vspace{-8pt}
\caption{\textbf{Sensitivity to the fusion weight $\alpha$ on DF3DV dataset.}}
\label{fig:gate_sensitivity}
\end{figure*}
\begin{table}[t]
    \centering
    \caption{\textbf{Sensitivity to the fusion weight $\alpha$ on DF3DV dataset.}}
    \label{tab:gate_sensitivity}
    \vspace{-4pt}
    \scalebox{1.00}{\begingroup
    \setlength{\tabcolsep}{4pt}
    \renewcommand{\arraystretch}{0.95}
    \setlength{\aboverulesep}{1.2pt}
    \setlength{\belowrulesep}{1.2pt}
    \begin{tabular}{@{}lcccc@{}}
        \toprule
        $\boldsymbol{\alpha}$
        & \textbf{PSNR}$\uparrow$
        & \textbf{SSIM}$\uparrow$
        & \textbf{LPIPS}$\downarrow$
        & \textbf{FID}$\downarrow$ \\
        \midrule

        0.01 & 20.41 & 0.669 & 0.399 & 66.56 \\
        0.1 & 20.42 & 0.670 & 0.396 & 65.12 \\
        0.3 & 20.54 & 0.674 & 0.379 & 58.33 \\
        0.5 & 21.26 & \underline{0.690} & 0.294 & 32.62 \\
        0.7 & \textbf{21.60} & \textbf{0.694} & \textbf{0.246} & \underline{24.77} \\
        0.9 & \underline{21.43} & 0.689 & \underline{0.247} & \textbf{24.58} \\
        1.0 & 21.28 & 0.686 & 0.252 & 25.48 \\
        \bottomrule
    \end{tabular}
    \endgroup
    }
    \vspace{-6pt}
\end{table}
\subsection{Parameter Sensitivity Analysis}
To investigate the effect of reference-view injection strength on rendering restoration, we conduct a sensitivity analysis of the fusion weight $\alpha$.
As shown in Tab.~~\ref{tab:gate_sensitivity}, as $\alpha$ increases, the model progressively leverages texture details and structural information from reference views, leading to consistent improvements in overall restoration performance, with the best overall performance achieved at $\alpha=0.7$.
However, further increasing $\alpha$ leads to performance degradation. Qualitative results in Fig.~\ref{fig:gate_sensitivity} show that excessive reliance on reference views may introduce content inconsistent with the target view, causing local structural distortions and missing geometry;
this is mainly due to viewpoint discrepancies and content inconsistencies between the reference and target views.
Therefore, we choose $\alpha=0.7$ as the default setting to balance reference information utilization and structural consistency with the target view.

\begin{figure*}[t]
\centering
\begingroup
\fontsize{9}{10.5}\selectfont
\newcommand{\holewidth}{\dimexpr(0.93\linewidth-14pt)/6\relax}
\begin{tabular}{@{}c@{\hspace{2pt}}c@{\hspace{2pt}}c@{\hspace{6pt}}c@{\hspace{2pt}}c@{\hspace{2pt}}c@{}}
Rendered & Restored & GT & Rendered & Restored & GT \\[0pt]
\includegraphics[width=\holewidth]{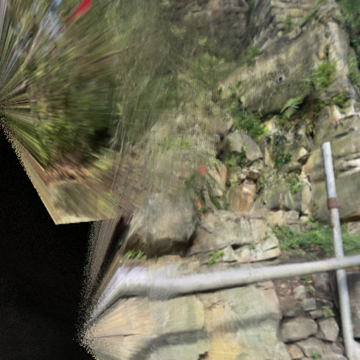} &
    \includegraphics[width=\holewidth]{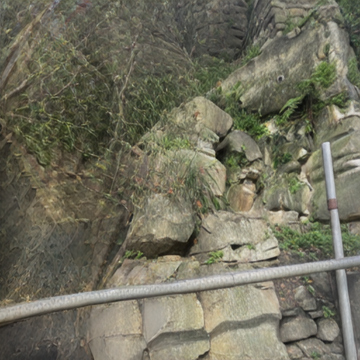} &
    \includegraphics[width=\holewidth]{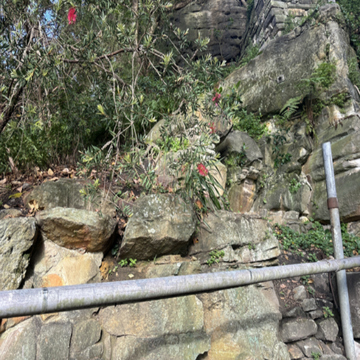} &
\includegraphics[width=\holewidth]{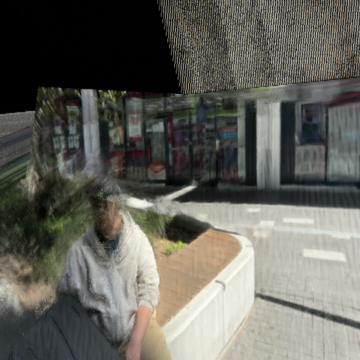} &
    \includegraphics[width=\holewidth]{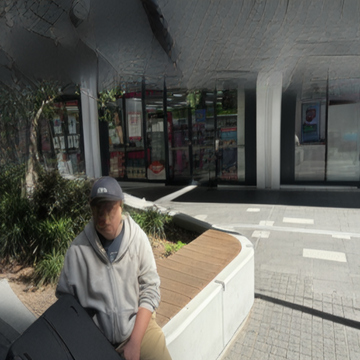} &
    \includegraphics[width=\holewidth]{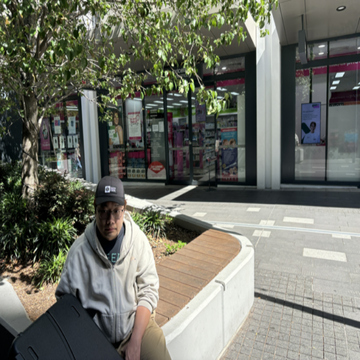}
\end{tabular}
\endgroup
\vspace{-4pt}
\caption{\textbf{Failure cases with large holes in the input rendering.} }
\label{fig:rendering_collapse}
\end{figure*}
\begin{figure*}[t]
\centering
\begin{minipage}{0.96\textwidth}
\centering
\begingroup
\setlength{\tabcolsep}{1.2pt}
\renewcommand{\arraystretch}{1.0}
\fontsize{9}{10.5}\selectfont

\begin{tabular}{@{}cccccc@{}}
Rendered & \makebox[.093\linewidth][c]{Random} & Restored & \makebox[.093\linewidth][c]{Selected} & Restored & GT \\
\noalign{\vskip -1pt}
\raisebox{-.5\height}{\includegraphics[width=.188\linewidth]{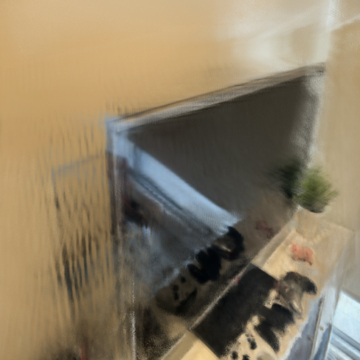}}
& \raisebox{-.5\height}{\vbox{\hbox{\includegraphics[width=.093\linewidth]{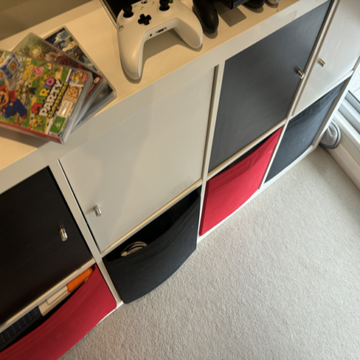}}\kern1.5pt\hbox{\includegraphics[width=.093\linewidth]{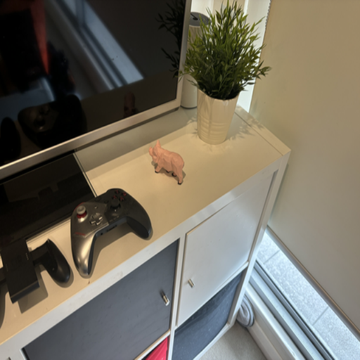}}}}
& \raisebox{-.5\height}{\includegraphics[width=.188\linewidth]{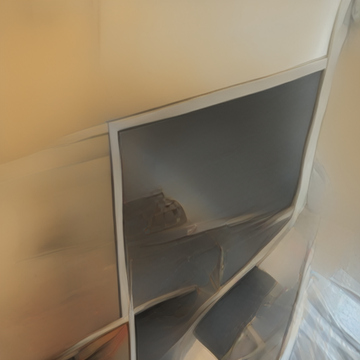}}
& \raisebox{-.5\height}{\vbox{\hbox{\includegraphics[width=.093\linewidth]{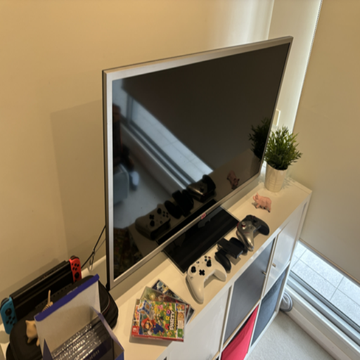}}\kern1.5pt\hbox{\includegraphics[width=.093\linewidth]{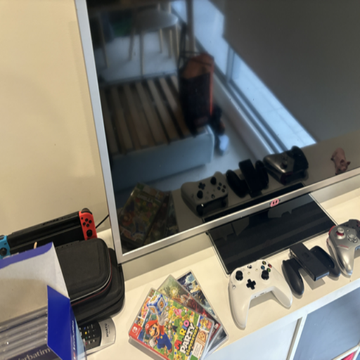}}}}
& \raisebox{-.5\height}{\includegraphics[width=.188\linewidth]{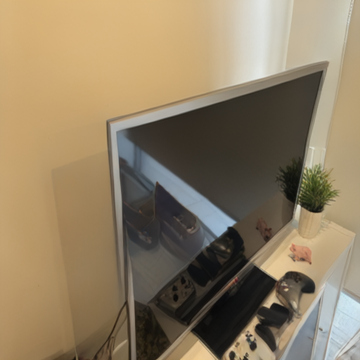}}
& \raisebox{-.5\height}{\includegraphics[width=.188\linewidth]{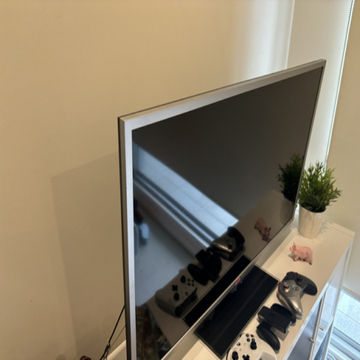}} \\
\noalign{\vskip 1.5pt}
\raisebox{-.5\height}{\includegraphics[width=.188\linewidth]{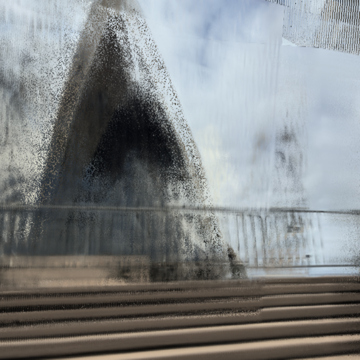}}
& \raisebox{-.5\height}{\vbox{\hbox{\includegraphics[width=.093\linewidth]{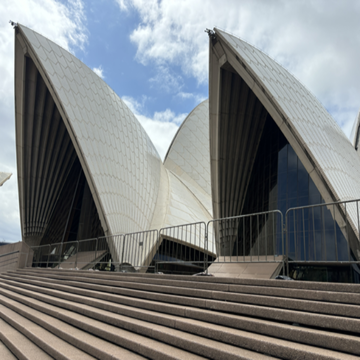}}\kern1.5pt\hbox{\includegraphics[width=.093\linewidth]{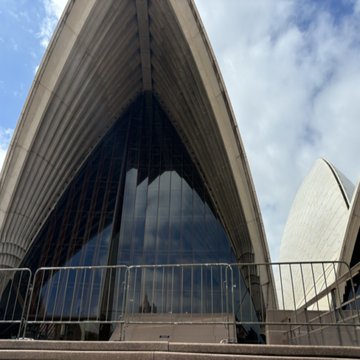}}}}
& \raisebox{-.5\height}{\includegraphics[width=.188\linewidth]{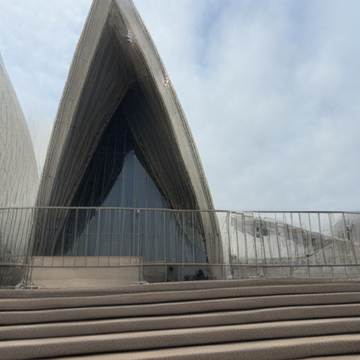}}
& \raisebox{-.5\height}{\vbox{\hbox{\includegraphics[width=.093\linewidth]{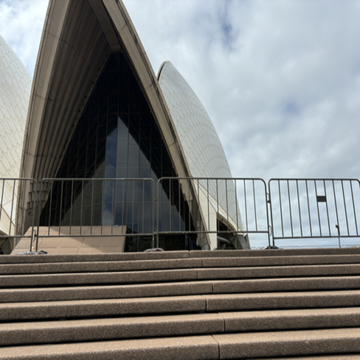}}\kern1.5pt\hbox{\includegraphics[width=.093\linewidth]{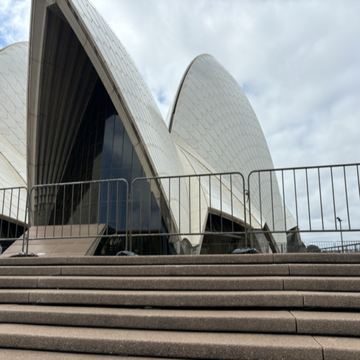}}}}
& \raisebox{-.5\height}{\includegraphics[width=.188\linewidth]{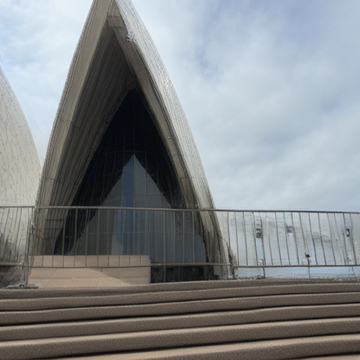}}
& \raisebox{-.5\height}{\includegraphics[width=.188\linewidth]{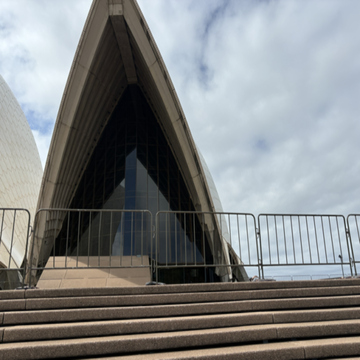}} \\
\end{tabular}
\endgroup
\end{minipage}
\vspace{-4pt}
\caption{\textbf{Sensitivity to reference view selection.}}
\vspace{-4pt}
\label{fig:unrelated_references}
\end{figure*}
\subsection{Limitations}
UG-Diff still has the following limitations:
\textbf{1)} Under large-scale rendering collapse, limited structural information may cause the model to over-rely on the generative prior, resulting in restorations that deviate from the real scene, as illustrated in Fig.~\ref{fig:rendering_collapse}.
\textbf{2)} When the viewpoint discrepancy between the rendered and reference views is too large or their co-visibility is insufficient, the model struggles to acquire sufficient cross-view complementary cues, thereby limiting its restoration performance. Fig.~\ref{fig:unrelated_references} illustrates this sensitivity by comparing randomly chosen references with selected references.

\end{document}